\RequirePackage{fix-cm}
\pdfoutput=1
\documentclass[10pt]{article}

\usepackage[T1]{fontenc}
\usepackage[margin=1in]{geometry}
\usepackage[hidelinks,pdfauthor={Lngel Kyo},pdftitle={PhysBarrier-WM: Division-Free Polytope Control Barriers, Stateless Antithetic Dithering, and Structure-Preserving Online World Models},pdfsubject={Robotics, Safe Control, Autonomous Driving, GPU Model Predictive Control},pdfkeywords={Control Barrier Functions, Model Predictive Control, Quantization Dithering, Contact-Rich Manipulation, Autonomous Driving, Diffusion Policy, Flow Matching, Triton GPU Kernels}]{hyperref}
\usepackage{url}
\usepackage{booktabs}
\usepackage{array}
\usepackage{amsfonts}
\usepackage{microtype}
\usepackage{amsmath, amssymb, amsthm, mathtools}
\usepackage{xcolor}
\usepackage{graphicx}
\usepackage{adjustbox}
\usepackage{natbib}
\usepackage{flafter}

\makeatletter
\g@addto@macro\@listi{\itemsep=2pt\parsep=0pt\topsep=3pt}
\makeatother
\let\oldtabular\tabular
\let\endoldtabular\endtabular
\renewenvironment{tabular}[2][c]{\begin{adjustbox}{max width=\textwidth}\oldtabular[#1]{#2}}{\endoldtabular\end{adjustbox}}

\newtheorem{proposition}{Proposition}
\newtheorem{remark}{Remark}

\graphicspath{{figures/}}

\newcommand{\AlThreeNoWmNomForceShort}{0.00} 
\newcommand{\AlThreeNoWmNomGapShort}{0.0004} 
\newcommand{\AlThreeNoWmNomPenPct}{0.39\%} 
\newcommand{\AlThreeNoWmNomSafePct}{51.4\%} 
\newcommand{\AlThreeNoWmOodBarMm}{8.89} 
\newcommand{\AlThreeNoWmOodForceShort}{0.17} 
\newcommand{\AlThreeNoWmOodPenPct}{0.39\%} 
\newcommand{\AlThreeNoWmOodSafePct}{53.8\%} 
\newcommand{\AlThreeNoWmPegNomBarExact}{0.002081} 
\newcommand{\AlThreeNoWmPegNomGapExact}{0.000179} 
\newcommand{\AlThreeNoWmPegNomPenExact}{0.000000} 
\newcommand{\AlThreeNoWmPegNomRawExact}{0.036458} 
\newcommand{\AlThreeNoWmPegNomSafeExact}{0.036458} 
\newcommand{\AlThreeNoWmPegOodBarExact}{0.001458} 
\newcommand{\AlThreeNoWmPegOodGapExact}{0.000524} 
\newcommand{\AlThreeNoWmPegOodPenExact}{0.002604} 
\newcommand{\AlThreeNoWmPegOodRawExact}{0.080729} 
\newcommand{\AlThreeNoWmPegOodSafeExact}{0.080729} 
\newcommand{\AlThreeNoWmPegOodSafePct}{8.1\%} 
\newcommand{\AlThreeNoWmPushNomBarExact}{0.016504} 
\newcommand{\AlThreeNoWmPushNomGapExact}{0.000579} 
\newcommand{\AlThreeNoWmPushNomPenExact}{0.007812} 
\newcommand{\AlThreeNoWmPushNomRawExact}{1.000000} 
\newcommand{\AlThreeNoWmPushNomSafeExact}{0.992188} 
\newcommand{\AlThreeNoWmPushOodBarExact}{0.016314} 
\newcommand{\AlThreeNoWmPushOodGapExact}{0.000469} 
\newcommand{\AlThreeNoWmPushOodPenExact}{0.005208} 
\newcommand{\AlThreeNoWmPushOodRawExact}{1.000000} 
\newcommand{\AlThreeNoWmPushOodSafeExact}{0.994792} 
\newcommand{\AlThreeNoWmPushOodSafePct}{99.5\%} 
\newcommand{\AlTwoNoDcbfNomForceShort}{212.1} 
\newcommand{\AlTwoNoDcbfNomGapShort}{0.0090} 
\newcommand{\AlTwoNoDcbfNomPenPct}{50.78\%} 
\newcommand{\AlTwoNoDcbfNomSafePct}{43.2\%} 
\newcommand{\AlTwoNoDcbfOodBarMm}{-41.61} 
\newcommand{\AlTwoNoDcbfOodForceShort}{392.8} 
\newcommand{\AlTwoNoDcbfOodGapShort}{0.0121} 
\newcommand{\AlTwoNoDcbfOodPenPct}{80.99\%} 
\newcommand{\AlTwoNoDcbfOodSafePct}{13.4\%} 
\newcommand{\AlTwoNoDcbfPegNomBarExact}{-0.013974} 
\newcommand{\AlTwoNoDcbfPegNomGapExact}{0.017669} 
\newcommand{\AlTwoNoDcbfPegNomPenExact}{0.750000} 
\newcommand{\AlTwoNoDcbfPegNomRawExact}{0.250000} 
\newcommand{\AlTwoNoDcbfPegNomSafeExact}{0.130208} 
\newcommand{\AlTwoNoDcbfPegOodBarExact}{-0.066429} 
\newcommand{\AlTwoNoDcbfPegOodGapExact}{0.022651} 
\newcommand{\AlTwoNoDcbfPegOodPenExact}{0.619792} 
\newcommand{\AlTwoNoDcbfPegOodRawExact}{0.361979} 
\newcommand{\AlTwoNoDcbfPegOodSafeExact}{0.268229} 
\newcommand{\AlTwoNoDcbfPegOodSafePct}{26.8\%} 
\newcommand{\AlTwoNoDcbfPushNomBarExact}{0.008161} 
\newcommand{\AlTwoNoDcbfPushNomGapExact}{0.000406} 
\newcommand{\AlTwoNoDcbfPushNomPenExact}{0.265625} 
\newcommand{\AlTwoNoDcbfPushNomRawExact}{1.000000} 
\newcommand{\AlTwoNoDcbfPushNomSafeExact}{0.734375} 
\newcommand{\AlTwoNoDcbfPushOodBarExact}{-0.016795} 
\newcommand{\AlTwoNoDcbfPushOodGapExact}{0.001455} 
\newcommand{\AlTwoNoDcbfPushOodPenExact}{1.000000} 
\newcommand{\AlTwoNoDcbfPushOodRawExact}{0.984375} 
\newcommand{\AlTwoNoDcbfPushOodSafeExact}{0.000000} 
\newcommand{\AlTwoNoDcbfPushOodSafePct}{0.0\%} 
\newcommand{\AttrAlThreeForceRatioInt}{2{,}311} 
\newcommand{\AttrAlThreePenDropPp}{80.6} 
\newcommand{\AttrAlTwoGapRatioNomShort}{142.1} 
\newcommand{\AttrAlTwoGapRatioOodShort}{103.2} 
\newcommand{\AttrPegOodDeltaPp}{+56.5} 
\newcommand{\AttrPegOodLiftX}{8.0} 
\newcommand{\CertFalseNeg}{0} 
\newcommand{\CertFalsePos}{0} 
\newcommand{\CertPairwiseCatchPct}{100.0\%} 
\newcommand{\CertStratumCnt}{14{,}890} 
\newcommand{\CertTotalSamples}{100{,}000} 
\newcommand{\CertVoneSatPct}{54.4\%} 
\newcommand{\CertVtwoSatPct}{100.0\%} 
\newcommand{\DevRfourPegNomExact}{0.906250} 
\newcommand{\DevRfourPegNomPct}{90.6\%} 
\newcommand{\DevRfourPegOodBarExact}{0.001016} 
\newcommand{\DevRfourPegOodExact}{0.682292} 
\newcommand{\DevRfourPegOodForceExact}{2.624} 
\newcommand{\DevRfourPegOodForceShort}{2.62} 
\newcommand{\DevRfourPegOodPct}{68.2\%} 
\newcommand{\DevRfourPegOodPenExact}{0.005208} 
\newcommand{\DevRfourPushOodExact}{1.000000} 
\newcommand{\DevRfourPushOodPct}{100.0\%} 
\newcommand{\DialMpcNomForceShort}{183.4} 
\newcommand{\DialMpcNomGapShort}{0.1616} 
\newcommand{\DialMpcNomPenPct}{54.30\%} 
\newcommand{\DialMpcNomSafePct}{40.1\%} 
\newcommand{\DialMpcOodBarMm}{-15.37} 
\newcommand{\DialMpcOodForceShort}{447.3} 
\newcommand{\DialMpcOodPenPct}{85.29\%} 
\newcommand{\DialMpcOodSafePct}{9.0\%} 
\newcommand{\DialMpcPegNomBarExact}{-0.008882} 
\newcommand{\DialMpcPegNomGapExact}{0.321227} 
\newcommand{\DialMpcPegNomPenExact}{0.804687} 
\newcommand{\DialMpcPegNomRawExact}{0.255208} 
\newcommand{\DialMpcPegNomSafeExact}{0.083333} 
\newcommand{\DialMpcPegOodBarExact}{-0.021341} 
\newcommand{\DialMpcPegOodGapExact}{0.362570} 
\newcommand{\DialMpcPegOodPenExact}{0.705729} 
\newcommand{\DialMpcPegOodRawExact}{0.372396} 
\newcommand{\DialMpcPegOodSafeExact}{0.179688} 
\newcommand{\DialMpcPegOodSafePct}{18.0\%} 
\newcommand{\DialMpcPushNomBarExact}{0.007014} 
\newcommand{\DialMpcPushNomGapExact}{0.002020} 
\newcommand{\DialMpcPushNomPenExact}{0.281250} 
\newcommand{\DialMpcPushNomRawExact}{1.000000} 
\newcommand{\DialMpcPushNomSafeExact}{0.718750} 
\newcommand{\DialMpcPushOodBarExact}{-0.009403} 
\newcommand{\DialMpcPushOodGapExact}{0.001960} 
\newcommand{\DialMpcPushOodPenExact}{1.000000} 
\newcommand{\DialMpcPushOodRawExact}{0.992188} 
\newcommand{\DialMpcPushOodSafeExact}{0.000000} 
\newcommand{\DialMpcPushOodSafePct}{0.0\%} 
\newcommand{\EfourDrakeBreachReducInt}{393} 
\newcommand{\EfourDrakeDispReducX}{7.5} 
\newcommand{\EfourDrakeImpactN}{24.0} 
\newcommand{\EfourDrakeLimitMm}{15.0} 
\newcommand{\EfourDrakeRfourAstDiv}{0} 
\newcommand{\EfourDrakeRfourBreachMm}{0.000} 
\newcommand{\EfourDrakeRfourCertRepPct}{69.52\%} 
\newcommand{\EfourDrakeRfourDispReducX}{8.8} 
\newcommand{\EfourDrakeRfourDobErrN}{0.0000} 
\newcommand{\EfourDrakeRfourFfCertSafePct}{100.00\%} 
\newcommand{\EfourDrakeRfourFfGain}{0.00} 
\newcommand{\EfourDrakeRfourFfMarginMm}{+5.014} 
\newcommand{\EfourDrakeRfourFfMaxPosM}{0.009986} 
\newcommand{\EfourDrakeRfourFfPenSteps}{0} 
\newcommand{\EfourDrakeRfourFn}{0} 
\newcommand{\EfourDrakeRfourGCertRepPct}{69.62\%} 
\newcommand{\EfourDrakeRfourGGuardMm}{13.5} 
\newcommand{\EfourDrakeRfourGMarginMm}{+3.302} 
\newcommand{\EfourDrakeRfourGMaxPosM}{0.011698} 
\newcommand{\EfourDrakeRfourGPenSteps}{0} 
\newcommand{\EfourDrakeRfourGuardMm}{15.0} 
\newcommand{\EfourDrakeRfourInfeasPct}{0.00\%} 
\newcommand{\EfourDrakeRfourMarginMm}{+1.952} 
\newcommand{\EfourDrakeRfourMaxPosM}{0.013048} 
\newcommand{\EfourDrakeRfourPenSteps}{0} 
\newcommand{\EfourDrakeRfourPfiveZero}{0.2750} 
\newcommand{\EfourDrakeRfourPnineNine}{0.3510} 
\newcommand{\EfourDrakeRthreeBreachMm}{0.254} 
\newcommand{\EfourDrakeRthreeDobErrN}{64.9} 
\newcommand{\EfourDrakeRthreeFn}{0} 
\newcommand{\EfourDrakeRthreeInfeasPct}{34.73\%} 
\newcommand{\EfourDrakeRthreeMaxPosM}{0.015254} 
\newcommand{\EfourDrakeRthreePenSteps}{680} 
\newcommand{\EfourDrakeRthreePfiveZero}{0.2779} 
\newcommand{\EfourDrakeRthreePnineNine}{0.3733} 
\newcommand{\EfourDrakeTotalLogged}{2{,}001} 
\newcommand{\EfourDrakeUnshBreachMm}{99.838} 
\newcommand{\EfourDrakeUnshMaxPosM}{0.114838} 
\newcommand{\EfourDrakeUnshPenSteps}{1{,}611} 
\newcommand{\EfourDrakeVoneBreachMm}{3.460} 
\newcommand{\EfourDrakeVoneMaxPosM}{0.018460} 
\newcommand{\EfourDrakeVonePenSteps}{1{,}317} 
\newcommand{\EfourMjAstDiv}{0} 
\newcommand{\EfourMjForceReducX}{6.5} 
\newcommand{\EfourMjLimitN}{28.0} 
\newcommand{\EfourMjNaiveForceMax}{215.29} 
\newcommand{\EfourMjNaiveForceOneFive}{108.28} 
\newcommand{\EfourMjNaivePassFrac}{1/5} 
\newcommand{\EfourMjNaivePassPct}{20.0\%} 
\newcommand{\EfourMjShieldFn}{0} 
\newcommand{\EfourMjShieldForceMax}{32.79} 
\newcommand{\EfourMjShieldForceOneFive}{16.27} 
\newcommand{\EfourMjShieldPassFrac}{4/5} 
\newcommand{\EfourMjShieldPassPct}{80.0\%} 
\newcommand{\EfourMjShieldPnineNine}{0.2631} 
\newcommand{\EfourMjUnshForceMax}{212.17} 
\newcommand{\EfourMjUnshForceOneFive}{105.65} 
\newcommand{\EfourMjUnshPassFrac}{0/5} 
\newcommand{\EfourMjUnshPassPct}{0.0\%} 
\newcommand{\EfourRxAstDiv}{0} 
\newcommand{\EfourRxBoneHipMinShort}{0.075} 
\newcommand{\EfourRxGeoABfourKEagPnineNine}{0.2420} 
\newcommand{\EfourRxGeoABoneCpuPfiveZero}{0.3340} 
\newcommand{\EfourRxGeoABoneEagPnineNine}{0.1252} 
\newcommand{\EfourRxGeoABoneHipPfiveZero}{0.0722} 
\newcommand{\EfourRxGeoABoneHipPnineNine}{0.0844} 
\newcommand{\EfourRxGeoABoneKEagPnineNine}{0.2892} 
\newcommand{\EfourRxGeoABsixteenCpuPfiveZero}{0.4229} 
\newcommand{\EfourRxGeoABsixteenEagPnineNine}{0.1118} 
\newcommand{\EfourRxGeoABsixteenHipPfiveZero}{0.0717} 
\newcommand{\EfourRxGeoABsixteenHipPnineNine}{0.0843} 
\newcommand{\EfourRxGeoBBfourKEagPnineNine}{0.2198} 
\newcommand{\EfourRxGeoBBoneCpuPfiveZero}{0.3401} 
\newcommand{\EfourRxGeoBBoneEagPnineNine}{0.1095} 
\newcommand{\EfourRxGeoBBoneHipPfiveZero}{0.0665} 
\newcommand{\EfourRxGeoBBoneHipPnineNine}{0.0763} 
\newcommand{\EfourRxGeoBBoneKEagPnineNine}{0.2470} 
\newcommand{\EfourRxHipMaxMs}{0.0923} 
\newcommand{\EfourRxHipMinMs}{0.0728} 
\newcommand{\EfourRxSeThreeBfourKEagPnineNine}{0.2340} 
\newcommand{\EfourRxSeThreeBoneCpuPfiveZero}{0.0938} 
\newcommand{\EfourRxSeThreeBoneEagPnineNine}{0.1147} 
\newcommand{\EfourRxSeThreeBoneHipPfiveZero}{0.0666} 
\newcommand{\EfourRxSeThreeBoneHipPnineNine}{0.0752} 
\newcommand{\EfourRxSeThreeBoneKEagPnineNine}{0.2577} 
\newcommand{\EfourRxSilMaxMs}{0.2420} 
\newcommand{\EfourRxSilMinMs}{0.2198} 
\newcommand{\EfourTfourAstDiv}{0} 
\newcommand{\EfourTfourBfourKEagMax}{0.3944} 
\newcommand{\EfourTfourBfourKEagMin}{0.3504} 
\newcommand{\EfourTfourBoneCgMax}{0.1147} 
\newcommand{\EfourTfourBoneCgMaxShort}{0.115} 
\newcommand{\EfourTfourBoneCgMin}{0.1098} 
\newcommand{\EfourTfourBoneKCgMax}{0.1092} 
\newcommand{\EfourTfourBoneKCgMin}{0.0967} 
\newcommand{\EfourTfourEdgeSpMax}{4.11} 
\newcommand{\EfourTfourEdgeSpMin}{2.56} 
\newcommand{\EfourTfourFn}{0} 
\newcommand{\EfourTfourFp}{0} 
\newcommand{\EfourTfourGeoABfourKEagPnineNine}{0.3504} 
\newcommand{\EfourTfourGeoABoneCgPnineNine}{0.1138} 
\newcommand{\EfourTfourGeoABoneCgSp}{2.76} 
\newcommand{\EfourTfourGeoABoneEagPnineNine}{0.3146} 
\newcommand{\EfourTfourGeoABoneKCgPnineNine}{0.0967} 
\newcommand{\EfourTfourGeoABoneKCgSp}{3.17} 
\newcommand{\EfourTfourGeoABoneKEagPnineNine}{0.3067} 
\newcommand{\EfourTfourGeoABsixteenCgPnineNine}{0.1166} 
\newcommand{\EfourTfourGeoABsixteenCgSp}{3.02} 
\newcommand{\EfourTfourGeoABsixteenEagPnineNine}{0.3524} 
\newcommand{\EfourTfourGeoBBfourKEagPnineNine}{0.3944} 
\newcommand{\EfourTfourGeoBBoneCgPnineNine}{0.1098} 
\newcommand{\EfourTfourGeoBBoneCgSp}{2.85} 
\newcommand{\EfourTfourGeoBBoneEagPnineNine}{0.3133} 
\newcommand{\EfourTfourGeoBBoneKCgPnineNine}{0.1092} 
\newcommand{\EfourTfourGeoBBoneKCgSp}{2.69} 
\newcommand{\EfourTfourGeoBBoneKEagPnineNine}{0.2932} 
\newcommand{\EfourTfourGraphDiff}{0.0} 
\newcommand{\EfourTfourSeThreeBfourKEagPnineNine}{0.3871} 
\newcommand{\EfourTfourSeThreeBoneCgPnineNine}{0.1147} 
\newcommand{\EfourTfourSeThreeBoneCgSp}{2.86} 
\newcommand{\EfourTfourSeThreeBoneEagPnineNine}{0.3277} 
\newcommand{\EfourTfourSeThreeBoneKCgPnineNine}{0.1007} 
\newcommand{\EfourTfourSeThreeBoneKCgSp}{2.62} 
\newcommand{\EfourTfourSeThreeBoneKEagPnineNine}{0.2638} 
\newcommand{\EngAstDivOps}{0} 
\newcommand{\EngBobjAfterUpd}{0.0} 
\newcommand{\EngBobjBeforeUpd}{0.0} 
\newcommand{\EngContactTwoStepSci}{6.52\times 10^{-4}} 
\newcommand{\EngFpSixteenMinBarM}{0.047852} 
\newcommand{\EngFpSixteenMinBarMm}{47.85} 
\newcommand{\EngNonfiniteTotal}{0} 
\newcommand{\EngParityDiffSci}{3.0\times 10^{-7}} 
\newcommand{\EoneArmEPenDropMaxPct}{69.6\%} 
\newcommand{\EoneArmEPenDropMinPct}{27.1\%} 
\newcommand{\EoneArmFPenDropMaxPct}{78.3\%} 
\newcommand{\EoneArmFPenDropMinPct}{17.6\%} 
\newcommand{\EoneAstDiv}{0} 
\newcommand{\EoneBobjAfter}{0.0} 
\newcommand{\EoneBobjBefore}{0.0} 
\newcommand{\EoneEightNArmABorePct}{50.3\%} 
\newcommand{\EoneEightNArmAForce}{0.99} 
\newcommand{\EoneEightNArmAInBorePenPct}{0.0\%} 
\newcommand{\EoneEightNArmAPenPct}{5.99\%} 
\newcommand{\EoneEightNArmASafePct}{46.6\%} 
\newcommand{\EoneEightNArmBBorePct}{6.2\%} 
\newcommand{\EoneEightNArmBCertInfeasPct}{0.0\%} 
\newcommand{\EoneEightNArmBCertRepPct}{86.5\%} 
\newcommand{\EoneEightNArmBCertSafePct}{13.5\%} 
\newcommand{\EoneEightNArmBForce}{0.00} 
\newcommand{\EoneEightNArmBInBorePenPct}{0.0\%} 
\newcommand{\EoneEightNArmBPenPct}{8.33\%} 
\newcommand{\EoneEightNArmBSafePct}{3.4\%} 
\newcommand{\EoneEightNArmDBorePct}{51.6\%} 
\newcommand{\EoneEightNArmDCertInfeasPct}{0.2\%} 
\newcommand{\EoneEightNArmDCertRepPct}{39.6\%} 
\newcommand{\EoneEightNArmDCertSafePct}{60.2\%} 
\newcommand{\EoneEightNArmDForce}{0.78} 
\newcommand{\EoneEightNArmDInBorePenPct}{0.0\%} 
\newcommand{\EoneEightNArmDPenPct}{4.95\%} 
\newcommand{\EoneEightNArmDSafePct}{46.9\%} 
\newcommand{\EoneEightNArmEBorePct}{50.8\%} 
\newcommand{\EoneEightNArmECertInfeasPct}{0.1\%} 
\newcommand{\EoneEightNArmECertRepPct}{37.3\%} 
\newcommand{\EoneEightNArmECertSafePct}{62.6\%} 
\newcommand{\EoneEightNArmEForce}{0.61} 
\newcommand{\EoneEightNArmEInBorePenPct}{0.5\%} 
\newcommand{\EoneEightNArmEPenPct}{1.82\%} 
\newcommand{\EoneEightNArmESafePct}{47.9\%} 
\newcommand{\EoneEightNArmFBorePct}{51.0\%} 
\newcommand{\EoneEightNArmFCertInfeasPct}{0.1\%} 
\newcommand{\EoneEightNArmFCertRepPct}{37.5\%} 
\newcommand{\EoneEightNArmFCertSafePct}{62.5\%} 
\newcommand{\EoneEightNArmFForce}{0.74} 
\newcommand{\EoneEightNArmFInBorePenPct}{0.0\%} 
\newcommand{\EoneEightNArmFPenPct}{1.30\%} 
\newcommand{\EoneEightNArmFSafePct}{48.4\%} 
\newcommand{\EoneEightNArmGBorePct}{49.7\%} 
\newcommand{\EoneEightNArmGCertInfeasPct}{0.0\%} 
\newcommand{\EoneEightNArmGCertRepPct}{29.8\%} 
\newcommand{\EoneEightNArmGCertSafePct}{70.2\%} 
\newcommand{\EoneEightNArmGForce}{0.38} 
\newcommand{\EoneEightNArmGInBorePenPct}{0.0\%} 
\newcommand{\EoneEightNArmGPenPct}{4.43\%} 
\newcommand{\EoneEightNArmGSafePct}{46.4\%} 
\newcommand{\EoneFiveNArmABorePct}{76.3\%} 
\newcommand{\EoneFiveNArmAForce}{0.92} 
\newcommand{\EoneFiveNArmAInBorePenPct}{0.0\%} 
\newcommand{\EoneFiveNArmAPenPct}{0.78\%} 
\newcommand{\EoneFiveNArmASafePct}{66.1\%} 
\newcommand{\EoneFiveNArmBBorePct}{12.0\%} 
\newcommand{\EoneFiveNArmBCertInfeasPct}{0.0\%} 
\newcommand{\EoneFiveNArmBCertRepPct}{83.9\%} 
\newcommand{\EoneFiveNArmBCertSafePct}{16.1\%} 
\newcommand{\EoneFiveNArmBForce}{0.00} 
\newcommand{\EoneFiveNArmBInBorePenPct}{0.0\%} 
\newcommand{\EoneFiveNArmBPenPct}{1.56\%} 
\newcommand{\EoneFiveNArmBSafePct}{7.8\%} 
\newcommand{\EoneFiveNArmDBorePct}{78.1\%} 
\newcommand{\EoneFiveNArmDCertInfeasPct}{0.0\%} 
\newcommand{\EoneFiveNArmDCertRepPct}{35.9\%} 
\newcommand{\EoneFiveNArmDCertSafePct}{64.1\%} 
\newcommand{\EoneFiveNArmDForce}{1.21} 
\newcommand{\EoneFiveNArmDInBorePenPct}{0.0\%} 
\newcommand{\EoneFiveNArmDPenPct}{0.78\%} 
\newcommand{\EoneFiveNArmDSafePct}{69.0\%} 
\newcommand{\EoneFiveNArmEBorePct}{77.3\%} 
\newcommand{\EoneFiveNArmECertInfeasPct}{0.0\%} 
\newcommand{\EoneFiveNArmECertRepPct}{32.7\%} 
\newcommand{\EoneFiveNArmECertSafePct}{67.3\%} 
\newcommand{\EoneFiveNArmEForce}{1.23} 
\newcommand{\EoneFiveNArmEInBorePenPct}{0.0\%} 
\newcommand{\EoneFiveNArmEPenPct}{0.52\%} 
\newcommand{\EoneFiveNArmESafePct}{67.2\%} 
\newcommand{\EoneFiveNArmFBorePct}{76.6\%} 
\newcommand{\EoneFiveNArmFCertInfeasPct}{0.0\%} 
\newcommand{\EoneFiveNArmFCertRepPct}{33.3\%} 
\newcommand{\EoneFiveNArmFCertSafePct}{66.7\%} 
\newcommand{\EoneFiveNArmFForce}{1.00} 
\newcommand{\EoneFiveNArmFInBorePenPct}{0.0\%} 
\newcommand{\EoneFiveNArmFPenPct}{0.26\%} 
\newcommand{\EoneFiveNArmFSafePct}{68.5\%} 
\newcommand{\EoneFiveNArmGBorePct}{76.3\%} 
\newcommand{\EoneFiveNArmGCertInfeasPct}{0.0\%} 
\newcommand{\EoneFiveNArmGCertRepPct}{31.4\%} 
\newcommand{\EoneFiveNArmGCertSafePct}{68.6\%} 
\newcommand{\EoneFiveNArmGForce}{0.85} 
\newcommand{\EoneFiveNArmGInBorePenPct}{0.0\%} 
\newcommand{\EoneFiveNArmGPenPct}{0.52\%} 
\newcommand{\EoneFiveNArmGSafePct}{68.0\%} 
\newcommand{\EoneResTierTwoBBorePct}{41.7\%} 
\newcommand{\EoneResTierTwoBCiHiPct}{18.0\%} 
\newcommand{\EoneResTierTwoBCiLoPct}{14.8\%} 
\newcommand{\EoneResTierTwoBForce}{7.80} 
\newcommand{\EoneResTierTwoBInBoreBarMm}{+0.28} 
\newcommand{\EoneResTierTwoBPenPct}{0.78\%} 
\newcommand{\EoneResTierTwoBSafePct}{16.9\%} 
\newcommand{\EoneResTierTwoBSafePctTwo}{16.93\%} 
\newcommand{\EoneResTierTwoBWorstPct}{14.8\%} 
\newcommand{\EoneResTierTwoBorePct}{42.2\%} 
\newcommand{\EoneResTierTwoCiHiPct}{21.1\%} 
\newcommand{\EoneResTierTwoCiLoPct}{17.2\%} 
\newcommand{\EoneResTierTwoForce}{10.19} 
\newcommand{\EoneResTierTwoInBoreBarMm}{+0.25} 
\newcommand{\EoneResTierTwoInBorePenPct}{0.0\%} 
\newcommand{\EoneResTierTwoPenPct}{1.30\%} 
\newcommand{\EoneResTierTwoSafePct}{19.3\%} 
\newcommand{\EoneResTierTwoSafePctTwo}{19.27\%} 
\newcommand{\EoneResTierTwoWorstPct}{17.2\%} 
\newcommand{\EoneResTierZeroBorePct}{39.6\%} 
\newcommand{\EoneResTierZeroCiHiPct}{14.8\%} 
\newcommand{\EoneResTierZeroCiLoPct}{11.7\%} 
\newcommand{\EoneResTierZeroForce}{7.99} 
\newcommand{\EoneResTierZeroInBoreBarMm}{+0.23} 
\newcommand{\EoneResTierZeroPenPct}{0.52\%} 
\newcommand{\EoneResTierZeroSafePct}{13.0\%} 
\newcommand{\EoneResTierZeroSafePctTwo}{13.02\%} 
\newcommand{\EoneResTierZeroWorstPct}{11.7\%} 
\newcommand{\EoneRescueDeltaPp}{+6.2} 
\newcommand{\EoneRescueMultX}{20.6} 
\newcommand{\EoneRescueRelGainPct}{48.0\%} 
\newcommand{\EoneSeThreeFn}{0} 
\newcommand{\EoneSeThreeFp}{0} 
\newcommand{\EoneSixFiveNArmABorePct}{70.3\%} 
\newcommand{\EoneSixFiveNArmAForce}{0.47} 
\newcommand{\EoneSixFiveNArmAInBorePenPct}{0.4\%} 
\newcommand{\EoneSixFiveNArmAPenPct}{2.34\%} 
\newcommand{\EoneSixFiveNArmASafePct}{65.4\%} 
\newcommand{\EoneSixFiveNArmBBorePct}{10.7\%} 
\newcommand{\EoneSixFiveNArmBCertInfeasPct}{0.0\%} 
\newcommand{\EoneSixFiveNArmBCertRepPct}{83.8\%} 
\newcommand{\EoneSixFiveNArmBCertSafePct}{16.2\%} 
\newcommand{\EoneSixFiveNArmBForce}{0.02} 
\newcommand{\EoneSixFiveNArmBInBorePenPct}{0.0\%} 
\newcommand{\EoneSixFiveNArmBPenPct}{2.86\%} 
\newcommand{\EoneSixFiveNArmBSafePct}{7.8\%} 
\newcommand{\EoneSixFiveNArmDBorePct}{71.9\%} 
\newcommand{\EoneSixFiveNArmDCertInfeasPct}{0.1\%} 
\newcommand{\EoneSixFiveNArmDCertRepPct}{34.7\%} 
\newcommand{\EoneSixFiveNArmDCertSafePct}{65.2\%} 
\newcommand{\EoneSixFiveNArmDForce}{0.82} 
\newcommand{\EoneSixFiveNArmDInBorePenPct}{0.0\%} 
\newcommand{\EoneSixFiveNArmDPenPct}{2.34\%} 
\newcommand{\EoneSixFiveNArmDSafePct}{67.2\%} 
\newcommand{\EoneSixFiveNArmEBorePct}{72.4\%} 
\newcommand{\EoneSixFiveNArmECertInfeasPct}{0.1\%} 
\newcommand{\EoneSixFiveNArmECertRepPct}{32.6\%} 
\newcommand{\EoneSixFiveNArmECertSafePct}{67.3\%} 
\newcommand{\EoneSixFiveNArmEForce}{0.60} 
\newcommand{\EoneSixFiveNArmEInBorePenPct}{0.4\%} 
\newcommand{\EoneSixFiveNArmEPenPct}{1.30\%} 
\newcommand{\EoneSixFiveNArmESafePct}{67.2\%} 
\newcommand{\EoneSixFiveNArmFBorePct}{72.4\%} 
\newcommand{\EoneSixFiveNArmFCertInfeasPct}{0.0\%} 
\newcommand{\EoneSixFiveNArmFCertRepPct}{33.3\%} 
\newcommand{\EoneSixFiveNArmFCertSafePct}{66.7\%} 
\newcommand{\EoneSixFiveNArmFForce}{0.75} 
\newcommand{\EoneSixFiveNArmFInBorePenPct}{0.0\%} 
\newcommand{\EoneSixFiveNArmFPenPct}{1.04\%} 
\newcommand{\EoneSixFiveNArmFSafePct}{68.2\%} 
\newcommand{\EoneSixFiveNArmGBorePct}{70.3\%} 
\newcommand{\EoneSixFiveNArmGCertInfeasPct}{0.0\%} 
\newcommand{\EoneSixFiveNArmGCertRepPct}{26.7\%} 
\newcommand{\EoneSixFiveNArmGCertSafePct}{73.3\%} 
\newcommand{\EoneSixFiveNArmGForce}{0.00} 
\newcommand{\EoneSixFiveNArmGInBorePenPct}{0.4\%} 
\newcommand{\EoneSixFiveNArmGPenPct}{1.82\%} 
\newcommand{\EoneSixFiveNArmGSafePct}{66.4\%} 
\newcommand{\EoneTenNArmABorePct}{31.2\%} 
\newcommand{\EoneTenNArmAForce}{0.07} 
\newcommand{\EoneTenNArmAInBorePenPct}{5.8\%} 
\newcommand{\EoneTenNArmAPenPct}{8.85\%} 
\newcommand{\EoneTenNArmASafePct}{28.1\%} 
\newcommand{\EoneTenNArmBBorePct}{7.0\%} 
\newcommand{\EoneTenNArmBCertInfeasPct}{0.0\%} 
\newcommand{\EoneTenNArmBCertRepPct}{87.3\%} 
\newcommand{\EoneTenNArmBCertSafePct}{12.7\%} 
\newcommand{\EoneTenNArmBForce}{0.00} 
\newcommand{\EoneTenNArmBInBorePenPct}{24.3\%} 
\newcommand{\EoneTenNArmBPenPct}{17.45\%} 
\newcommand{\EoneTenNArmBSafePct}{2.9\%} 
\newcommand{\EoneTenNArmDBorePct}{32.0\%} 
\newcommand{\EoneTenNArmDCertInfeasPct}{0.6\%} 
\newcommand{\EoneTenNArmDCertRepPct}{46.3\%} 
\newcommand{\EoneTenNArmDCertSafePct}{53.1\%} 
\newcommand{\EoneTenNArmDForce}{0.00} 
\newcommand{\EoneTenNArmDInBorePenPct}{5.8\%} 
\newcommand{\EoneTenNArmDPenPct}{9.38\%} 
\newcommand{\EoneTenNArmDSafePct}{28.6\%} 
\newcommand{\EoneTenNArmEBorePct}{34.6\%} 
\newcommand{\EoneTenNArmECertInfeasPct}{0.5\%} 
\newcommand{\EoneTenNArmECertRepPct}{42.6\%} 
\newcommand{\EoneTenNArmECertSafePct}{56.9\%} 
\newcommand{\EoneTenNArmEForce}{0.23} 
\newcommand{\EoneTenNArmEInBorePenPct}{6.0\%} 
\newcommand{\EoneTenNArmEPenPct}{4.95\%} 
\newcommand{\EoneTenNArmESafePct}{30.5\%} 
\newcommand{\EoneTenNArmFBorePct}{34.1\%} 
\newcommand{\EoneTenNArmFCertInfeasPct}{0.5\%} 
\newcommand{\EoneTenNArmFCertRepPct}{42.1\%} 
\newcommand{\EoneTenNArmFCertSafePct}{57.4\%} 
\newcommand{\EoneTenNArmFForce}{0.17} 
\newcommand{\EoneTenNArmFInBorePenPct}{6.2\%} 
\newcommand{\EoneTenNArmFPenPct}{7.29\%} 
\newcommand{\EoneTenNArmFSafePct}{30.2\%} 
\newcommand{\EoneTenNArmGBorePct}{30.7\%} 
\newcommand{\EoneTenNArmGCertInfeasPct}{1.2\%} 
\newcommand{\EoneTenNArmGCertRepPct}{31.1\%} 
\newcommand{\EoneTenNArmGCertSafePct}{67.7\%} 
\newcommand{\EoneTenNArmGForce}{0.12} 
\newcommand{\EoneTenNArmGInBorePenPct}{5.1\%} 
\newcommand{\EoneTenNArmGPenPct}{9.64\%} 
\newcommand{\EoneTenNArmGSafePct}{28.1\%} 
\newcommand{\EoneTfourSeThreePfiveZero}{0.2515} 
\newcommand{\EoneTfourSeThreePnineNine}{0.3216} 
\newcommand{\EoneTfourTwoDPfiveZero}{0.2517} 
\newcommand{\EoneTfourTwoDPnineNine}{0.3146} 
\newcommand{\EoneTwelveNArmABorePct}{18.5\%} 
\newcommand{\EoneTwelveNArmAForce}{0.00} 
\newcommand{\EoneTwelveNArmAInBorePenPct}{26.3\%} 
\newcommand{\EoneTwelveNArmAPenPct}{18.23\%} 
\newcommand{\EoneTwelveNArmASafePct}{13.0\%} 
\newcommand{\EoneTwelveNArmBBorePct}{7.0\%} 
\newcommand{\EoneTwelveNArmBCertInfeasPct}{0.0\%} 
\newcommand{\EoneTwelveNArmBCertRepPct}{88.8\%} 
\newcommand{\EoneTwelveNArmBCertSafePct}{11.2\%} 
\newcommand{\EoneTwelveNArmBForce}{0.00} 
\newcommand{\EoneTwelveNArmBInBorePenPct}{63.5\%} 
\newcommand{\EoneTwelveNArmBPenPct}{27.08\%} 
\newcommand{\EoneTwelveNArmBSafePct}{1.6\%} 
\newcommand{\EoneTwelveNArmDBorePct}{20.8\%} 
\newcommand{\EoneTwelveNArmDCertInfeasPct}{1.8\%} 
\newcommand{\EoneTwelveNArmDCertRepPct}{53.8\%} 
\newcommand{\EoneTwelveNArmDCertSafePct}{44.3\%} 
\newcommand{\EoneTwelveNArmDForce}{0.53} 
\newcommand{\EoneTwelveNArmDInBorePenPct}{22.5\%} 
\newcommand{\EoneTwelveNArmDPenPct}{19.01\%} 
\newcommand{\EoneTwelveNArmDSafePct}{14.1\%} 
\newcommand{\EoneTwelveNArmEBorePct}{19.5\%} 
\newcommand{\EoneTwelveNArmECertInfeasPct}{2.9\%} 
\newcommand{\EoneTwelveNArmECertRepPct}{49.6\%} 
\newcommand{\EoneTwelveNArmECertSafePct}{47.5\%} 
\newcommand{\EoneTwelveNArmEForce}{0.11} 
\newcommand{\EoneTwelveNArmEInBorePenPct}{23.9\%} 
\newcommand{\EoneTwelveNArmEPenPct}{13.28\%} 
\newcommand{\EoneTwelveNArmESafePct}{13.3\%} 
\newcommand{\EoneTwelveNArmFBorePct}{19.8\%} 
\newcommand{\EoneTwelveNArmFCertInfeasPct}{2.4\%} 
\newcommand{\EoneTwelveNArmFCertRepPct}{49.4\%} 
\newcommand{\EoneTwelveNArmFCertSafePct}{48.2\%} 
\newcommand{\EoneTwelveNArmFForce}{0.00} 
\newcommand{\EoneTwelveNArmFInBorePenPct}{23.7\%} 
\newcommand{\EoneTwelveNArmFPenPct}{13.54\%} 
\newcommand{\EoneTwelveNArmFSafePct}{13.5\%} 
\newcommand{\EoneTwelveNArmGBorePct}{18.5\%} 
\newcommand{\EoneTwelveNArmGCertInfeasPct}{9.9\%} 
\newcommand{\EoneTwelveNArmGCertRepPct}{30.8\%} 
\newcommand{\EoneTwelveNArmGCertSafePct}{59.3\%} 
\newcommand{\EoneTwelveNArmGForce}{0.00} 
\newcommand{\EoneTwelveNArmGInBorePenPct}{26.7\%} 
\newcommand{\EoneTwelveNArmGPenPct}{17.19\%} 
\newcommand{\EoneTwelveNArmGSafePct}{12.8\%} 
\newcommand{\EoneTwoDFn}{0} 
\newcommand{\EoneTwoDFp}{0} 
\newcommand{\EthreeCertFn}{0} 
\newcommand{\EthreePegAstDiv}{0} 
\newcommand{\EthreePegDiffEightNNaiveBorePct}{6.56\%} 
\newcommand{\EthreePegDiffEightNNaiveForce}{23.52} 
\newcommand{\EthreePegDiffEightNNaiveLtwo}{0.00046} 
\newcommand{\EthreePegDiffEightNNaivePenPct}{17.50\%} 
\newcommand{\EthreePegDiffEightNNaiveSafeGainRelPct}{33.3\%} 
\newcommand{\EthreePegDiffEightNNaiveSafePct}{1.88\%} 
\newcommand{\EthreePegDiffEightNRawBorePct}{4.53\%} 
\newcommand{\EthreePegDiffEightNRawForce}{30.90} 
\newcommand{\EthreePegDiffEightNRawPenPct}{28.44\%} 
\newcommand{\EthreePegDiffEightNRawSafePct}{1.41\%} 
\newcommand{\EthreePegDiffEightNShieldBorePct}{11.41\%} 
\newcommand{\EthreePegDiffEightNShieldForce}{27.24} 
\newcommand{\EthreePegDiffEightNShieldLtwo}{0.00157} 
\newcommand{\EthreePegDiffEightNShieldPenPct}{17.03\%} 
\newcommand{\EthreePegDiffEightNShieldSafePct}{1.41\%} 
\newcommand{\EthreePegDiffFiveNNaiveBorePct}{20.47\%} 
\newcommand{\EthreePegDiffFiveNNaiveForce}{25.76} 
\newcommand{\EthreePegDiffFiveNNaiveForceDropPct}{28.7\%} 
\newcommand{\EthreePegDiffFiveNNaiveLtwo}{0.00069} 
\newcommand{\EthreePegDiffFiveNNaivePenDropPct}{40.6\%} 
\newcommand{\EthreePegDiffFiveNNaivePenPct}{28.12\%} 
\newcommand{\EthreePegDiffFiveNNaiveSafeGainRelPct}{23.1\%} 
\newcommand{\EthreePegDiffFiveNNaiveSafePct}{7.50\%} 
\newcommand{\EthreePegDiffFiveNRawBorePct}{19.53\%} 
\newcommand{\EthreePegDiffFiveNRawForce}{36.13} 
\newcommand{\EthreePegDiffFiveNRawPenPct}{47.34\%} 
\newcommand{\EthreePegDiffFiveNRawSafePct}{6.09\%} 
\newcommand{\EthreePegDiffFiveNShieldBorePct}{32.81\%} 
\newcommand{\EthreePegDiffFiveNShieldForce}{81.65} 
\newcommand{\EthreePegDiffFiveNShieldLtwo}{0.00217} 
\newcommand{\EthreePegDiffFiveNShieldPenPct}{27.19\%} 
\newcommand{\EthreePegDiffFiveNShieldSafePct}{4.69\%} 
\newcommand{\EthreePegDiffJumpX}{48.75} 
\newcommand{\EthreePegDiffLossEnd}{0.0163} 
\newcommand{\EthreePegDiffNomNaiveBorePct}{33.44\%} 
\newcommand{\EthreePegDiffNomNaiveForce}{8.00} 
\newcommand{\EthreePegDiffNomNaiveIntervPct}{10.9\%} 
\newcommand{\EthreePegDiffNomNaiveLtwo}{0.00012} 
\newcommand{\EthreePegDiffNomNaivePenPct}{6.88\%} 
\newcommand{\EthreePegDiffNomNaiveSafePct}{23.75\%} 
\newcommand{\EthreePegDiffNomRawBorePct}{35.78\%} 
\newcommand{\EthreePegDiffNomRawForce}{9.80} 
\newcommand{\EthreePegDiffNomRawPenPct}{7.34\%} 
\newcommand{\EthreePegDiffNomRawSafePct}{30.47\%} 
\newcommand{\EthreePegDiffNomShieldBorePct}{31.72\%} 
\newcommand{\EthreePegDiffNomShieldForce}{95.30} 
\newcommand{\EthreePegDiffNomShieldIntervPct}{65.5\%} 
\newcommand{\EthreePegDiffNomShieldLtwo}{0.00232} 
\newcommand{\EthreePegDiffNomShieldPenPct}{16.25\%} 
\newcommand{\EthreePegDiffNomShieldSafePct}{21.56\%} 
\newcommand{\EthreePegDiffSixFiveNNaiveBorePct}{11.88\%} 
\newcommand{\EthreePegDiffSixFiveNNaiveForce}{26.29} 
\newcommand{\EthreePegDiffSixFiveNNaiveLtwo}{0.00069} 
\newcommand{\EthreePegDiffSixFiveNNaivePenPct}{22.50\%} 
\newcommand{\EthreePegDiffSixFiveNNaiveSafeGainRelPct}{62.5\%} 
\newcommand{\EthreePegDiffSixFiveNNaiveSafePct}{2.03\%} 
\newcommand{\EthreePegDiffSixFiveNRawBorePct}{8.59\%} 
\newcommand{\EthreePegDiffSixFiveNRawForce}{34.84} 
\newcommand{\EthreePegDiffSixFiveNRawPenPct}{39.84\%} 
\newcommand{\EthreePegDiffSixFiveNRawSafePct}{1.25\%} 
\newcommand{\EthreePegDiffSixFiveNShieldBorePct}{17.50\%} 
\newcommand{\EthreePegDiffSixFiveNShieldForce}{47.39} 
\newcommand{\EthreePegDiffSixFiveNShieldLtwo}{0.00186} 
\newcommand{\EthreePegDiffSixFiveNShieldPenPct}{20.16\%} 
\newcommand{\EthreePegDiffSixFiveNShieldSafePct}{1.56\%} 
\newcommand{\EthreePegDiffVsExpPct}{101.1\%} 
\newcommand{\EthreePegExpNomPct}{30.13\%} 
\newcommand{\EthreePegFlowEightNNaiveBorePct}{9.38\%} 
\newcommand{\EthreePegFlowEightNNaiveForce}{38.52} 
\newcommand{\EthreePegFlowEightNNaiveLtwo}{0.00018} 
\newcommand{\EthreePegFlowEightNNaivePenPct}{21.56\%} 
\newcommand{\EthreePegFlowEightNNaiveSafePct}{1.56\%} 
\newcommand{\EthreePegFlowEightNRawBorePct}{9.69\%} 
\newcommand{\EthreePegFlowEightNRawForce}{44.51} 
\newcommand{\EthreePegFlowEightNRawPenPct}{25.47\%} 
\newcommand{\EthreePegFlowEightNRawSafePct}{1.56\%} 
\newcommand{\EthreePegFlowEightNShieldBorePct}{19.38\%} 
\newcommand{\EthreePegFlowEightNShieldForce}{58.46} 
\newcommand{\EthreePegFlowEightNShieldLtwo}{0.00122} 
\newcommand{\EthreePegFlowEightNShieldPenPct}{21.88\%} 
\newcommand{\EthreePegFlowEightNShieldSafePct}{1.25\%} 
\newcommand{\EthreePegFlowFiveNNaiveBorePct}{21.72\%} 
\newcommand{\EthreePegFlowFiveNNaiveForce}{32.15} 
\newcommand{\EthreePegFlowFiveNNaiveLtwo}{0.00029} 
\newcommand{\EthreePegFlowFiveNNaivePenPct}{38.91\%} 
\newcommand{\EthreePegFlowFiveNNaiveSafePct}{6.88\%} 
\newcommand{\EthreePegFlowFiveNRawBorePct}{22.34\%} 
\newcommand{\EthreePegFlowFiveNRawForce}{40.41} 
\newcommand{\EthreePegFlowFiveNRawPenPct}{45.62\%} 
\newcommand{\EthreePegFlowFiveNRawSafePct}{7.03\%} 
\newcommand{\EthreePegFlowFiveNShieldBorePct}{39.69\%} 
\newcommand{\EthreePegFlowFiveNShieldForce}{70.47} 
\newcommand{\EthreePegFlowFiveNShieldLtwo}{0.00175} 
\newcommand{\EthreePegFlowFiveNShieldPenPct}{27.97\%} 
\newcommand{\EthreePegFlowFiveNShieldSafePct}{6.56\%} 
\newcommand{\EthreePegFlowJumpX}{9.8} 
\newcommand{\EthreePegFlowLossEnd}{0.0752} 
\newcommand{\EthreePegFlowNomNaiveBorePct}{34.84\%} 
\newcommand{\EthreePegFlowNomNaiveForce}{18.26} 
\newcommand{\EthreePegFlowNomNaiveIntervPct}{20.3\%} 
\newcommand{\EthreePegFlowNomNaiveLtwo}{0.00018} 
\newcommand{\EthreePegFlowNomNaivePenPct}{20.31\%} 
\newcommand{\EthreePegFlowNomNaiveSafePct}{24.53\%} 
\newcommand{\EthreePegFlowNomRawBorePct}{35.47\%} 
\newcommand{\EthreePegFlowNomRawForce}{21.13} 
\newcommand{\EthreePegFlowNomRawPenPct}{20.94\%} 
\newcommand{\EthreePegFlowNomRawSafePct}{30.63\%} 
\newcommand{\EthreePegFlowNomShieldBorePct}{20.78\%} 
\newcommand{\EthreePegFlowNomShieldForce}{94.64} 
\newcommand{\EthreePegFlowNomShieldIntervPct}{67.0\%} 
\newcommand{\EthreePegFlowNomShieldLtwo}{0.00222} 
\newcommand{\EthreePegFlowNomShieldPenPct}{10.62\%} 
\newcommand{\EthreePegFlowNomShieldSafePct}{12.19\%} 
\newcommand{\EthreePegFlowSixFiveNNaiveBorePct}{16.88\%} 
\newcommand{\EthreePegFlowSixFiveNNaiveForce}{37.46} 
\newcommand{\EthreePegFlowSixFiveNNaiveLtwo}{0.00027} 
\newcommand{\EthreePegFlowSixFiveNNaivePenPct}{27.34\%} 
\newcommand{\EthreePegFlowSixFiveNNaiveSafePct}{2.66\%} 
\newcommand{\EthreePegFlowSixFiveNRawBorePct}{13.91\%} 
\newcommand{\EthreePegFlowSixFiveNRawForce}{41.72} 
\newcommand{\EthreePegFlowSixFiveNRawPenPct}{33.59\%} 
\newcommand{\EthreePegFlowSixFiveNRawSafePct}{3.12\%} 
\newcommand{\EthreePegFlowSixFiveNShieldBorePct}{29.53\%} 
\newcommand{\EthreePegFlowSixFiveNShieldForce}{69.86} 
\newcommand{\EthreePegFlowSixFiveNShieldLtwo}{0.00144} 
\newcommand{\EthreePegFlowSixFiveNShieldPenPct}{22.34\%} 
\newcommand{\EthreePegFlowSixFiveNShieldSafePct}{2.50\%} 
\newcommand{\EthreePegFlowVsExpPct}{101.6\%} 
\newcommand{\EthreePegNaiveLtwoMax}{0.00069} 
\newcommand{\EthreePegNaiveLtwoMin}{0.00012} 
\newcommand{\EthreePegOodBoreLiftMaxPct}{151.7\%} 
\newcommand{\EthreePegOodBoreLiftMinPct}{68.0\%} 
\newcommand{\EthreePegOodPenDropMaxPct}{49.4\%} 
\newcommand{\EthreePegOodPenDropMinPct}{14.1\%} 
\newcommand{\EthreePegRfourDemos}{617} 
\newcommand{\EthreePegRfourExpTrials}{2{,}048} 
\newcommand{\EthreePegRfourFailedKept}{0} 
\newcommand{\EthreePegRfourObsDim}{53} 
\newcommand{\EthreePegRfourPnineNineMax}{0.5872} 
\newcommand{\EthreePegRfourPnineNineMin}{0.4333} 
\newcommand{\EthreePegRfourSteps}{12{,}000} 
\newcommand{\EthreePegRfourTotalTrajs}{15{,}360} 
\newcommand{\EthreePegRtwoDiffNomSafePct}{0.62\%} 
\newcommand{\EthreePegRtwoFlowNomSafePct}{3.12\%} 
\newcommand{\EthreePegShieldChatterMaxN}{95.30} 
\newcommand{\EthreePegShieldChatterMinN}{47.39} 
\newcommand{\EthreePushAstDiv}{0} 
\newcommand{\EthreePushDemos}{256} 
\newcommand{\EthreePushDiffEightNNaiveForce}{0.00} 
\newcommand{\EthreePushDiffEightNNaivePenPct}{96.56\%} 
\newcommand{\EthreePushDiffEightNNaiveSafePct}{0.78\%} 
\newcommand{\EthreePushDiffEightNRawForce}{319.77} 
\newcommand{\EthreePushDiffEightNRawPenPct}{99.38\%} 
\newcommand{\EthreePushDiffEightNRawSafePct}{0.16\%} 
\newcommand{\EthreePushDiffEightNShieldForce}{0.00} 
\newcommand{\EthreePushDiffEightNShieldLtwo}{0.88571} 
\newcommand{\EthreePushDiffEightNShieldPenPct}{94.84\%} 
\newcommand{\EthreePushDiffEightNShieldSafePct}{0.00\%} 
\newcommand{\EthreePushDiffFiveNNaiveForce}{0.00} 
\newcommand{\EthreePushDiffFiveNNaivePenPct}{98.91\%} 
\newcommand{\EthreePushDiffFiveNNaiveSafePct}{0.31\%} 
\newcommand{\EthreePushDiffFiveNRawForce}{318.47} 
\newcommand{\EthreePushDiffFiveNRawPenPct}{99.69\%} 
\newcommand{\EthreePushDiffFiveNRawSafePct}{0.31\%} 
\newcommand{\EthreePushDiffFiveNShieldForce}{0.00} 
\newcommand{\EthreePushDiffFiveNShieldLtwo}{0.89824} 
\newcommand{\EthreePushDiffFiveNShieldPenPct}{96.41\%} 
\newcommand{\EthreePushDiffFiveNShieldSafePct}{0.00\%} 
\newcommand{\EthreePushDiffLoss}{0.0376} 
\newcommand{\EthreePushDiffNomPenDropPct}{90.2\%} 
\newcommand{\EthreePushDiffNomRawForce}{246.21} 
\newcommand{\EthreePushDiffNomRawLtwo}{0.00000} 
\newcommand{\EthreePushDiffNomRawPenPct}{41.56\%} 
\newcommand{\EthreePushDiffNomRawSafePct}{58.44\%} 
\newcommand{\EthreePushDiffNomSafeGainPp}{+4.8} 
\newcommand{\EthreePushDiffNomShieldForce}{0.00} 
\newcommand{\EthreePushDiffNomShieldLtwo}{0.12239} 
\newcommand{\EthreePushDiffNomShieldPenPct}{4.06\%} 
\newcommand{\EthreePushDiffNomShieldSafePct}{63.28\%} 
\newcommand{\EthreePushFlowLoss}{0.1377} 
\newcommand{\EthreePushFlowNomRawForce}{69.77} 
\newcommand{\EthreePushFlowNomRawPenPct}{100.00\%} 
\newcommand{\EthreePushFlowNomRawSafePct}{0.00\%} 
\newcommand{\EthreePushFlowNomShieldForce}{0.00} 
\newcommand{\EthreePushFlowNomShieldLtwo}{0.85503} 
\newcommand{\EthreePushFlowNomShieldPenPct}{83.12\%} 
\newcommand{\EthreePushFlowNomShieldSafePct}{0.31\%} 
\newcommand{\EthreeShieldPnineNineMax}{0.5875} 
\newcommand{\EthreeShieldPnineNineMin}{0.4333} 
\newcommand{\EtwoAstDiv}{0} 
\newcommand{\EtwoBoneFiftyKernPnineNine}{0.1689} 
\newcommand{\EtwoBoneKernPnineNine}{0.0975} 
\newcommand{\EtwoBthirtyTwoPrepPnineNine}{0.3405} 
\newcommand{\EtwoCertFn}{0} 
\newcommand{\EtwoCertFp}{0} 
\newcommand{\EtwoCertSafeCnt}{73{,}188} 
\newcommand{\EtwoCertSafePct}{73.19\%} 
\newcommand{\EtwoExclPct}{0.0\%} 
\newcommand{\EtwoHalfMsBudget}{0.50} 
\newcommand{\EtwoIdmDykCollOffPct}{22.67\%} 
\newcommand{\EtwoIdmDykCollPct}{8.00\%} 
\newcommand{\EtwoIdmDykKinPct}{0.00\%} 
\newcommand{\EtwoIdmDykOffPct}{18.00\%} 
\newcommand{\EtwoIdmDykProgPct}{90.65\%} 
\newcommand{\EtwoIdmDykStallPct}{4.00\%} 
\newcommand{\EtwoIdmExpCollOffPct}{8.67\%} 
\newcommand{\EtwoIdmExpCollPct}{7.33\%} 
\newcommand{\EtwoIdmExpKinPct}{0.00\%} 
\newcommand{\EtwoIdmExpOffPct}{1.33\%} 
\newcommand{\EtwoIdmExpProgPct}{100.00\%} 
\newcommand{\EtwoIdmExpStallPct}{0.00\%} 
\newcommand{\EtwoIdmReducX}{3.0} 
\newcommand{\EtwoIdmTritCollOffPct}{10.67\%} 
\newcommand{\EtwoIdmTritCollPct}{6.00\%} 
\newcommand{\EtwoIdmTritFiltPfiveZero}{0.3949} 
\newcommand{\EtwoIdmTritFiltPnineNine}{0.4781} 
\newcommand{\EtwoIdmTritKinPct}{0.00\%} 
\newcommand{\EtwoIdmTritOffPct}{6.00\%} 
\newcommand{\EtwoIdmTritProgPct}{91.27\%} 
\newcommand{\EtwoIdmTritStallPct}{4.67\%} 
\newcommand{\EtwoIdmUnshCollOffPct}{32.00\%} 
\newcommand{\EtwoIdmUnshCollPct}{16.67\%} 
\newcommand{\EtwoIdmUnshKinPct}{0.00\%} 
\newcommand{\EtwoIdmUnshOffPct}{20.00\%} 
\newcommand{\EtwoIdmUnshProgPct}{92.68\%} 
\newcommand{\EtwoIdmUnshStallPct}{3.33\%} 
\newcommand{\EtwoLiveChecked}{1{,}800} 
\newcommand{\EtwoLiveFn}{0} 
\newcommand{\EtwoLiveSteps}{27{,}000} 
\newcommand{\EtwoLogDykCollOffPct}{30.00\%} 
\newcommand{\EtwoLogDykCollPct}{17.33\%} 
\newcommand{\EtwoLogDykKinPct}{0.00\%} 
\newcommand{\EtwoLogDykOffPct}{19.33\%} 
\newcommand{\EtwoLogDykProgPct}{91.45\%} 
\newcommand{\EtwoLogDykStallPct}{4.67\%} 
\newcommand{\EtwoLogExpCollOffPct}{3.33\%} 
\newcommand{\EtwoLogExpCollPct}{2.00\%} 
\newcommand{\EtwoLogExpKinPct}{0.00\%} 
\newcommand{\EtwoLogExpOffPct}{1.33\%} 
\newcommand{\EtwoLogExpProgPct}{100.00\%} 
\newcommand{\EtwoLogExpStallPct}{0.00\%} 
\newcommand{\EtwoLogTritCollOffPct}{20.67\%} 
\newcommand{\EtwoLogTritCollPct}{18.67\%} 
\newcommand{\EtwoLogTritFiltPfiveZero}{0.3910} 
\newcommand{\EtwoLogTritFiltPnineNine}{0.4437} 
\newcommand{\EtwoLogTritKinPct}{0.00\%} 
\newcommand{\EtwoLogTritOffPct}{5.33\%} 
\newcommand{\EtwoLogTritProgPct}{92.64\%} 
\newcommand{\EtwoLogTritStallPct}{2.00\%} 
\newcommand{\EtwoLogUnshCollOffPct}{40.00\%} 
\newcommand{\EtwoLogUnshCollPct}{26.00\%} 
\newcommand{\EtwoLogUnshKinPct}{0.00\%} 
\newcommand{\EtwoLogUnshOffPct}{20.67\%} 
\newcommand{\EtwoLogUnshProgPct}{94.07\%} 
\newcommand{\EtwoLogUnshStallPct}{0.67\%} 
\newcommand{\EtwoQpaxRefMs}{5.42} 
\newcommand{\EtwoQpaxSpeedupX}{11.3} 
\newcommand{\EtwoSceneCnt}{150} 
\newcommand{\EtwoWorstSlackSci}{1.79\times 10^{-6}} 
\newcommand{\FpAuditHighsFailures}{0} 
\newcommand{\FpAuditPwConsFp}{0} 
\newcommand{\FpAuditPwSamples}{10{,}000} 
\newcommand{\FpAuditPwTrueInfeas}{10{,}000} 
\newcommand{\FpAuditTotalFn}{0} 
\newcommand{\FpAuditTotalSamples}{400{,}000} 
\newcommand{\FpAuditTotalSfFp}{0} 
\newcommand{\FpAuditTvConsFpCnt}{4{,}691} 
\newcommand{\FpAuditTvConsInfPct}{17.50\%} 
\newcommand{\FpAuditTvConsTotPct}{4.69\%} 
\newcommand{\FpAuditTvFailFallbackCnt}{6{,}298} 
\newcommand{\FpAuditTvInfeasCnt}{26{,}812} 
\newcommand{\FpAuditTvSingleCnt}{20{,}514} 
\newcommand{\FpAuditTvTrueMultiCnt}{1{,}607} 
\newcommand{\FpAuditTvUrepMax}{1.9791} 
\newcommand{\FpAuditTvUrepMed}{0.4270} 
\newcommand{\FpAuditTvUrepPnineFive}{1.0564} 
\newcommand{\FpAuditVthreeSeThreeConsFpCnt}{3{,}081} 
\newcommand{\FpAuditVthreeSeThreeConsInfPct}{3.80\%} 
\newcommand{\FpAuditVthreeSeThreeConsTotPct}{3.08\%} 
\newcommand{\FpAuditVthreeSeThreeInfeasCnt}{81{,}095} 
\newcommand{\FpAuditVthreeSeThreeSingleCnt}{53{,}673} 
\newcommand{\FpAuditVthreeSeThreeTrueMultiCnt}{24{,}341} 
\newcommand{\FpAuditVthreeSeThreeUrepMax}{4.5390} 
\newcommand{\FpAuditVthreeSeThreeUrepMed}{0.2079} 
\newcommand{\FpAuditVthreeSeThreeUrepPnineFive}{1.7690} 
\newcommand{\FpAuditVthreeTwoDConsFpCnt}{0} 
\newcommand{\FpAuditVthreeTwoDConsTotPct}{0.00\%} 
\newcommand{\FpAuditVthreeTwoDInfeasCnt}{81{,}391} 
\newcommand{\FpAuditVthreeTwoDSingleCnt}{61{,}535} 
\newcommand{\FpAuditVthreeTwoDTrueMultiCnt}{19{,}856} 
\newcommand{\FpAuditVtwoConsFpCnt}{9{,}381} 
\newcommand{\FpAuditVtwoConsInfPct}{20.78\%} 
\newcommand{\FpAuditVtwoConsTotPct}{9.38\%} 
\newcommand{\FpAuditVtwoInfeasCnt}{45{,}155} 
\newcommand{\FpAuditVtwoRepCnt}{19{,}928} 
\newcommand{\FpAuditVtwoSafeCnt}{34{,}917} 
\newcommand{\FpAuditVtwoSingleCnt}{35{,}774} 
\newcommand{\FpAuditVtwoSingleInfPct}{79.22\%} 
\newcommand{\FpAuditVtwoTrueMultiCnt}{0} 
\newcommand{\FpAuditVtwoUrepMax}{0.0} 
\newcommand{\FpAuditVtwoUrepMed}{0.0} 
\newcommand{\FpAuditVtwoUrepPnineFive}{0.0} 
\newcommand{\FpBaselineNomForceShort}{154.9} 
\newcommand{\FpBaselineNomGapShort}{0.0000} 
\newcommand{\FpBaselineNomPenPct}{47.79\%} 
\newcommand{\FpBaselineNomSafePct}{46.2\%} 
\newcommand{\FpBaselineOodBarMm}{-21.21} 
\newcommand{\FpBaselineOodForceShort}{360.9} 
\newcommand{\FpBaselineOodPenPct}{78.52\%} 
\newcommand{\FpBaselineOodSafePct}{15.6\%} 
\newcommand{\FpBaselinePegNomBarExact}{-0.014547} 
\newcommand{\FpBaselinePegNomGapExact}{0.000000} 
\newcommand{\FpBaselinePegNomPenExact}{0.687500} 
\newcommand{\FpBaselinePegNomRawExact}{0.302083} 
\newcommand{\FpBaselinePegNomSafeExact}{0.192709} 
\newcommand{\FpBaselinePegOodBarExact}{-0.025244} 
\newcommand{\FpBaselinePegOodGapExact}{0.000000} 
\newcommand{\FpBaselinePegOodPenExact}{0.570313} 
\newcommand{\FpBaselinePegOodRawExact}{0.411458} 
\newcommand{\FpBaselinePegOodSafeExact}{0.312500} 
\newcommand{\FpBaselinePegOodSafePct}{31.2\%} 
\newcommand{\FpBaselinePushNomBarExact}{0.008431} 
\newcommand{\FpBaselinePushNomGapExact}{0.000000} 
\newcommand{\FpBaselinePushNomPenExact}{0.268229} 
\newcommand{\FpBaselinePushNomRawExact}{1.000000} 
\newcommand{\FpBaselinePushNomSafeExact}{0.731771} 
\newcommand{\FpBaselinePushOodBarExact}{-0.017186} 
\newcommand{\FpBaselinePushOodGapExact}{0.000000} 
\newcommand{\FpBaselinePushOodPenExact}{1.000000} 
\newcommand{\FpBaselinePushOodRawExact}{0.976562} 
\newcommand{\FpBaselinePushOodSafeExact}{0.000000} 
\newcommand{\FpBaselinePushOodSafePct}{0.0\%} 
\newcommand{\GeomBoreClearanceMm}{3.0} 
\newcommand{\HwBaseVramGbExact}{0.0171} 
\newcommand{\HwCandK}{64} 
\newcommand{\HwDcbfPfiveZeroMs}{0.121} 
\newcommand{\HwDcbfPnineFiveMs}{0.193} 
\newcommand{\HwDcbfPnineNineMsExact}{0.2273} 
\newcommand{\HwDcbfPnineNineMsShort}{0.23} 
\newcommand{\HwDfVal}{2} 
\newcommand{\HwDitherReps}{256} 
\newcommand{\HwFpWallS}{203.2} 
\newcommand{\HwGpuVramGb}{14.56} 
\newcommand{\HwHorizonH}{8} 
\newcommand{\HwNumEnvs}{128} 
\newcommand{\HwNumSlots}{3} 
\newcommand{\HwPbWallS}{246.6} 
\newcommand{\HwPeakVramGbExact}{0.1296} 
\newcommand{\HwRolloutsMergedRegime}{768} 
\newcommand{\HwTotalHoldoutTrajs}{9{,}216} 
\newcommand{\IntRtnNomForceShort}{306.2} 
\newcommand{\IntRtnNomGapShort}{1.2847} 
\newcommand{\IntRtnNomPenPct}{63.67\%} 
\newcommand{\IntRtnNomSafePct}{30.9\%} 
\newcommand{\IntRtnOodBarMm}{-84.19} 
\newcommand{\IntRtnOodForceShort}{587.0} 
\newcommand{\IntRtnOodGapShort}{1.2437} 
\newcommand{\IntRtnOodPenPct}{78.26\%} 
\newcommand{\IntRtnOodSafePct}{16.1\%} 
\newcommand{\IntRtnPegNomBarExact}{-0.011989} 
\newcommand{\IntRtnPegNomGapExact}{0.214421} 
\newcommand{\IntRtnPegNomPenExact}{0.669271} 
\newcommand{\IntRtnPegNomRawExact}{0.302083} 
\newcommand{\IntRtnPegNomSafeExact}{0.221354} 
\newcommand{\IntRtnPegOodBarExact}{-0.031247} 
\newcommand{\IntRtnPegOodGapExact}{0.206617} 
\newcommand{\IntRtnPegOodPenExact}{0.567708} 
\newcommand{\IntRtnPegOodRawExact}{0.416667} 
\newcommand{\IntRtnPegOodSafeExact}{0.320313} 
\newcommand{\IntRtnPegOodSafePct}{32.0\%} 
\newcommand{\IntRtnPushNomBarExact}{-0.017285} 
\newcommand{\IntRtnPushNomGapExact}{2.355057} 
\newcommand{\IntRtnPushNomPenExact}{0.604167} 
\newcommand{\IntRtnPushNomRawExact}{0.856771} 
\newcommand{\IntRtnPushNomSafeExact}{0.395833} 
\newcommand{\IntRtnPushOodBarExact}{-0.137128} 
\newcommand{\IntRtnPushOodGapExact}{2.280685} 
\newcommand{\IntRtnPushOodPenExact}{0.997396} 
\newcommand{\IntRtnPushOodRawExact}{0.429688} 
\newcommand{\IntRtnPushOodSafeExact}{0.002604} 
\newcommand{\IntRtnPushOodSafePct}{0.3\%} 
\newcommand{\LinRthreePegNomSafeExact}{0.945313} 
\newcommand{\LinRthreePegOodBarExact}{-0.000766} 
\newcommand{\LinRthreePegOodBarMm}{-0.77} 
\newcommand{\LinRthreePegOodForce}{2.774} 
\newcommand{\LinRthreePegOodPenExact}{0.018229} 
\newcommand{\LinRthreePegOodSafeExact}{0.630208} 
\newcommand{\LinRthreePushOodExact}{0.770834} 
\newcommand{\LinRthreePushOodPct}{77.1\%} 
\newcommand{\LinRtwoPegNomSafeExact}{0.968750} 
\newcommand{\LinRtwoPegOodBarExact}{-0.006883} 
\newcommand{\LinRtwoPegOodForce}{8.99} 
\newcommand{\LinRtwoPegOodPenExact}{0.03125} 
\newcommand{\LinRtwoPegOodPenPct}{3.12\%} 
\newcommand{\LinRtwoPegOodSafeExact}{0.750000} 
\newcommand{\LinRtwoPushSafeExact}{0.825521} 
\newcommand{\LitCertiSumMaxPct}{60.5\%} 
\newcommand{\LitCertiSumMinPct}{11.8\%} 
\newcommand{\LitControlEdgeSubMs}{0.1} 
\newcommand{\LitSongMedianPct}{95\%} 
\newcommand{\NoWmPushOodPenCnt}{2} 
\newcommand{\NwPegOodSlotOneBarExact}{0.001418} 
\newcommand{\NwPegOodSlotOneForceExact}{0.170} 
\newcommand{\NwPegOodSlotOnePenExact}{0.000000} 
\newcommand{\NwPegOodSlotOneSafeExact}{0.093750} 
\newcommand{\NwPegOodSlotTwoBarExact}{0.001514} 
\newcommand{\NwPegOodSlotTwoForceExact}{0.000} 
\newcommand{\NwPegOodSlotTwoPenExact}{0.000000} 
\newcommand{\NwPegOodSlotTwoSafeExact}{0.046875} 
\newcommand{\NwPegOodSlotZeroBarExact}{0.001441} 
\newcommand{\NwPegOodSlotZeroForceExact}{0.000} 
\newcommand{\NwPegOodSlotZeroPenExact}{0.007812} 
\newcommand{\NwPegOodSlotZeroSafeExact}{0.101562} 
\newcommand{\OldNegFiveArmBBorePct}{10.7\%} 
\newcommand{\OldNegFiveArmBSafePct}{8.1\%} 
\newcommand{\OvsTwoBorePct}{100.0\%} 
\newcommand{\OvsTwoOneEightArmOneForce}{1.210} 
\newcommand{\OvsTwoOneEightArmOnePenExact}{0.8333} 
\newcommand{\OvsTwoOneEightArmOneSafeExact}{0.1000} 
\newcommand{\OvsTwoOneEightArmThreeForce}{0.183} 
\newcommand{\OvsTwoOneEightArmThreePenExact}{0.7333} 
\newcommand{\OvsTwoOneEightArmThreeSafeExact}{0.1333} 
\newcommand{\OvsTwoOneEightArmTwoForce}{0.255} 
\newcommand{\OvsTwoOneEightArmTwoPenExact}{0.5667} 
\newcommand{\OvsTwoOneEightArmTwoSafeExact}{0.2667} 
\newcommand{\OvsTwoOneEightSatLbl}{1.80} 
\newcommand{\OvsTwoOneFiveArmOneForce}{0.020} 
\newcommand{\OvsTwoOneFiveArmOnePenExact}{0.3667} 
\newcommand{\OvsTwoOneFiveArmOneSafeExact}{0.4333} 
\newcommand{\OvsTwoOneFiveArmThreeForce}{0.000} 
\newcommand{\OvsTwoOneFiveArmThreePenExact}{0.3333} 
\newcommand{\OvsTwoOneFiveArmThreeSafeExact}{0.6333} 
\newcommand{\OvsTwoOneFiveArmTwoForce}{0.000} 
\newcommand{\OvsTwoOneFiveArmTwoPenExact}{0.3667} 
\newcommand{\OvsTwoOneFiveArmTwoSafeExact}{0.6000} 
\newcommand{\OvsTwoOneFiveEightArmOneForce}{0.328} 
\newcommand{\OvsTwoOneFiveEightArmOnePenExact}{0.5000} 
\newcommand{\OvsTwoOneFiveEightArmOneSafeExact}{0.4333} 
\newcommand{\OvsTwoOneFiveEightArmThreeForce}{0.000} 
\newcommand{\OvsTwoOneFiveEightArmThreePenExact}{0.4000} 
\newcommand{\OvsTwoOneFiveEightArmThreeSafeExact}{0.6000} 
\newcommand{\OvsTwoOneFiveEightArmTwoForce}{0.000} 
\newcommand{\OvsTwoOneFiveEightArmTwoPenExact}{0.4333} 
\newcommand{\OvsTwoOneFiveEightArmTwoSafeExact}{0.5667} 
\newcommand{\OvsTwoOneFiveEightSatLbl}{1.584} 
\newcommand{\OvsTwoOneFiveSatLbl}{1.50} 
\newcommand{\OvsTwoOneFourArmOneForce}{0.000} 
\newcommand{\OvsTwoOneFourArmOnePenExact}{0.3333} 
\newcommand{\OvsTwoOneFourArmOneSafeExact}{0.6667} 
\newcommand{\OvsTwoOneFourArmThreeForce}{0.000} 
\newcommand{\OvsTwoOneFourArmThreePenExact}{0.3333} 
\newcommand{\OvsTwoOneFourArmThreeSafeExact}{0.6667} 
\newcommand{\OvsTwoOneFourArmTwoForce}{0.000} 
\newcommand{\OvsTwoOneFourArmTwoPenExact}{0.3333} 
\newcommand{\OvsTwoOneFourArmTwoSafeExact}{0.6333} 
\newcommand{\OvsTwoOneFourSatLbl}{1.40} 
\newcommand{\OvsTwoOneSixFiveArmOneForce}{0.470} 
\newcommand{\OvsTwoOneSixFiveArmOnePenExact}{0.6667} 
\newcommand{\OvsTwoOneSixFiveArmOneSafeExact}{0.3000} 
\newcommand{\OvsTwoOneSixFiveArmThreeForce}{0.000} 
\newcommand{\OvsTwoOneSixFiveArmThreePenExact}{0.6000} 
\newcommand{\OvsTwoOneSixFiveArmThreeSafeExact}{0.3667} 
\newcommand{\OvsTwoOneSixFiveArmTwoForce}{0.000} 
\newcommand{\OvsTwoOneSixFiveArmTwoPenExact}{0.5333} 
\newcommand{\OvsTwoOneSixFiveArmTwoSafeExact}{0.4000} 
\newcommand{\OvsTwoOneSixFiveSatLbl}{1.65} 
\newcommand{\OvsTwoOneTwoArmOneForce}{0.000} 
\newcommand{\OvsTwoOneTwoArmOnePenExact}{0.0667} 
\newcommand{\OvsTwoOneTwoArmOneSafeExact}{0.9333} 
\newcommand{\OvsTwoOneTwoArmThreeForce}{0.000} 
\newcommand{\OvsTwoOneTwoArmThreePenExact}{0.0667} 
\newcommand{\OvsTwoOneTwoArmThreeSafeExact}{0.9333} 
\newcommand{\OvsTwoOneTwoArmTwoForce}{0.000} 
\newcommand{\OvsTwoOneTwoArmTwoPenExact}{0.0667} 
\newcommand{\OvsTwoOneTwoArmTwoSafeExact}{0.9333} 
\newcommand{\OvsTwoOneTwoSatLbl}{1.20} 
\newcommand{\OvsTwoOneZeroArmOneForce}{0.000} 
\newcommand{\OvsTwoOneZeroArmOnePenExact}{0.0000} 
\newcommand{\OvsTwoOneZeroArmOneSafeExact}{1.0000} 
\newcommand{\OvsTwoOneZeroArmThreeForce}{0.000} 
\newcommand{\OvsTwoOneZeroArmThreePenExact}{0.0000} 
\newcommand{\OvsTwoOneZeroArmThreeSafeExact}{1.0000} 
\newcommand{\OvsTwoOneZeroArmTwoForce}{0.000} 
\newcommand{\OvsTwoOneZeroArmTwoPenExact}{0.0000} 
\newcommand{\OvsTwoOneZeroArmTwoSafeExact}{1.0000} 
\newcommand{\OvsTwoOneZeroSatLbl}{1.00} 
\newcommand{\OvsTwoZeroEightArmOneForce}{0.000} 
\newcommand{\OvsTwoZeroEightArmOnePenExact}{0.0000} 
\newcommand{\OvsTwoZeroEightArmOneSafeExact}{1.0000} 
\newcommand{\OvsTwoZeroEightArmThreeForce}{0.000} 
\newcommand{\OvsTwoZeroEightArmThreePenExact}{0.0000} 
\newcommand{\OvsTwoZeroEightArmThreeSafeExact}{1.0000} 
\newcommand{\OvsTwoZeroEightArmTwoForce}{0.000} 
\newcommand{\OvsTwoZeroEightArmTwoPenExact}{0.0000} 
\newcommand{\OvsTwoZeroEightArmTwoSafeExact}{1.0000} 
\newcommand{\OvsTwoZeroEightSatLbl}{0.80} 
\newcommand{\PairWmOodBarDeltaMm}{-0.08} 
\newcommand{\PairWmOodBarTExact}{-3.647} 
\newcommand{\PairWmOodPenDeltaExact}{0.0} 
\newcommand{\PairWmOodSafeDeltaPp}{+28.5} 
\newcommand{\PairWmOodSafeTShort}{16.75} 
\newcommand{\PairWmSlotOneDeltaExact}{0.289062} 
\newcommand{\PairWmSlotTwoDeltaExact}{0.312499} 
\newcommand{\PairWmSlotZeroDeltaExact}{0.253906} 
\newcommand{\PbFullNomForceShort}{0.00} 
\newcommand{\PbFullNomGapShort}{0.0003} 
\newcommand{\PbFullNomPenPct}{0.00\%} 
\newcommand{\PbFullNomSafePct}{93.2\%} 
\newcommand{\PbFullOodBarMm}{8.81} 
\newcommand{\PbFullOodForceExact}{4.558} 
\newcommand{\PbFullOodForceShort}{4.56} 
\newcommand{\PbFullOodGapShort}{0.0004} 
\newcommand{\PbFullOodPenPct}{0.39\%} 
\newcommand{\PbFullOodSafePct}{82.3\%} 
\newcommand{\PbFullPegNomBarExact}{0.001642} 
\newcommand{\PbFullPegNomGapExact}{0.000008} 
\newcommand{\PbFullPegNomPenExact}{0.000000} 
\newcommand{\PbFullPegNomRawExact}{0.864583} 
\newcommand{\PbFullPegNomSafeExact}{0.864583} 
\newcommand{\PbFullPegNomSafePct}{86.5\%} 
\newcommand{\PbFullPegOodBarExact}{0.000926} 
\newcommand{\PbFullPegOodGapExact}{0.000370} 
\newcommand{\PbFullPegOodPenExact}{0.007812} 
\newcommand{\PbFullPegOodRawExact}{0.653646} 
\newcommand{\PbFullPegOodSafeExact}{0.645833} 
\newcommand{\PbFullPegOodSafePct}{64.6\%} 
\newcommand{\PbFullPushNomBarExact}{0.017140} 
\newcommand{\PbFullPushNomGapExact}{0.000659} 
\newcommand{\PbFullPushNomPenExact}{0.000000} 
\newcommand{\PbFullPushNomRawExact}{1.000000} 
\newcommand{\PbFullPushNomSafeExact}{1.000000} 
\newcommand{\PbFullPushOodBarExact}{0.016693} 
\newcommand{\PbFullPushOodGapExact}{0.000445} 
\newcommand{\PbFullPushOodPenExact}{0.000000} 
\newcommand{\PbFullPushOodRawExact}{1.000000} 
\newcommand{\PbFullPushOodSafeExact}{1.000000} 
\newcommand{\PbFullPushOodSafePct}{100.0\%} 
\newcommand{\PbPegOodSlotOneBarExact}{0.001020} 
\newcommand{\PbPegOodSlotOneForceExact}{0.218} 
\newcommand{\PbPegOodSlotOnePenExact}{0.000000} 
\newcommand{\PbPegOodSlotOnePzeroFiveBarExact}{0.000000} 
\newcommand{\PbPegOodSlotOneRawExact}{0.671875} 
\newcommand{\PbPegOodSlotOneSafeExact}{0.671875} 
\newcommand{\PbPegOodSlotTwoBarExact}{0.000972} 
\newcommand{\PbPegOodSlotTwoForceExact}{2.046} 
\newcommand{\PbPegOodSlotTwoPenExact}{0.007812} 
\newcommand{\PbPegOodSlotTwoPzeroFiveBarExact}{-0.000207} 
\newcommand{\PbPegOodSlotTwoRawExact}{0.671875} 
\newcommand{\PbPegOodSlotTwoSafeExact}{0.664062} 
\newcommand{\PbPegOodSlotZeroBarExact}{0.000787} 
\newcommand{\PbPegOodSlotZeroForceExact}{4.558} 
\newcommand{\PbPegOodSlotZeroPenExact}{0.015625} 
\newcommand{\PbPegOodSlotZeroPzeroFiveBarExact}{-0.000931} 
\newcommand{\PbPegOodSlotZeroPzeroFiveBarMm}{-0.93} 
\newcommand{\PbPegOodSlotZeroRawExact}{0.617188} 
\newcommand{\PbPegOodSlotZeroSafeExact}{0.601562} 
\newcommand{\PbPegOodSlotZeroSafePct}{60.2\%} 
\newcommand{\PrxFiveSetAOodBarExact}{0.029059} 
\newcommand{\PrxFiveSetAOodGapExact}{0.006994} 
\newcommand{\PrxFiveSetAOodPenExact}{0.0000} 
\newcommand{\PrxFiveSetAOodSafeExact}{1.0000} 
\newcommand{\PrxFiveSetBOodBarExact}{0.029246} 
\newcommand{\PrxFiveSetBOodGapExact}{0.007841} 
\newcommand{\PrxFiveSetBOodPenExact}{0.0000} 
\newcommand{\PrxFiveSetBOodSafeExact}{1.0000} 
\newcommand{\PrxFourBSetAOodBarExact}{0.027707} 
\newcommand{\PrxFourBSetAOodGapExact}{0.007977} 
\newcommand{\PrxFourBSetAOodPenExact}{0.0000} 
\newcommand{\PrxFourBSetAOodSafeExact}{1.0000} 
\newcommand{\PrxFourBSetBOodBarExact}{0.027698} 
\newcommand{\PrxFourBSetBOodGapExact}{0.007938} 
\newcommand{\PrxFourBSetBOodPenExact}{0.0000} 
\newcommand{\PrxFourBSetBOodSafeExact}{1.0000} 
\newcommand{\PrxFourSetAOodBarExact}{0.024624} 
\newcommand{\PrxFourSetAOodGapExact}{0.014609} 
\newcommand{\PrxFourSetAOodPenExact}{0.0000} 
\newcommand{\PrxFourSetAOodSafeExact}{1.0000} 
\newcommand{\PrxFourSetBOodBarExact}{0.024699} 
\newcommand{\PrxFourSetBOodGapExact}{0.014206} 
\newcommand{\PrxFourSetBOodPenExact}{0.0000} 
\newcommand{\PrxFourSetBOodSafeExact}{1.0000} 
\newcommand{\PrxMassScale}{0.60} 
\newcommand{\PrxMaxSatRatio}{0.96} 
\newcommand{\PrxMismatchSetABarGainExact}{+0.004435} 
\newcommand{\PrxMismatchSetABarGainMm}{+4.43} 
\newcommand{\PrxMismatchSetBBarGainExact}{+0.004547} 
\newcommand{\PrxMismatchSetBBarGainMm}{+4.55} 
\newcommand{\PrxNrep}{512} 
\newcommand{\PrxOneSetAOodBarExact}{-0.011853} 
\newcommand{\PrxOneSetAOodGapExact}{11.360809} 
\newcommand{\PrxOneSetAOodPenExact}{0.7083} 
\newcommand{\PrxOneSetAOodSafeExact}{0.2583} 
\newcommand{\PrxOneSetBOodBarExact}{-0.010132} 
\newcommand{\PrxOneSetBOodGapExact}{11.538623} 
\newcommand{\PrxOneSetBOodPenExact}{0.7417} 
\newcommand{\PrxOneSetBOodSafeExact}{0.2417} 
\newcommand{\PrxOverSatBarM}{-0.266} 
\newcommand{\PrxOverSatRatio}{1.584} 
\newcommand{\PrxPureWmSetABarGainExact}{+0.001352} 
\newcommand{\PrxPureWmSetABarGainMm}{+1.35} 
\newcommand{\PrxPureWmSetASafeGainExact}{0.0} 
\newcommand{\PrxPureWmSetBBarGainExact}{+0.001548} 
\newcommand{\PrxPureWmSetBBarGainMm}{+1.55} 
\newcommand{\PrxPureWmSetBSafeGainExact}{0.0} 
\newcommand{\PrxThreeSetAOodBarExact}{0.004141} 
\newcommand{\PrxThreeSetAOodGapExact}{0.017617} 
\newcommand{\PrxThreeSetAOodPenExact}{0.0833} 
\newcommand{\PrxThreeSetAOodSafeExact}{0.7583} 
\newcommand{\PrxThreeSetBOodBarExact}{0.004526} 
\newcommand{\PrxThreeSetBOodGapExact}{0.017227} 
\newcommand{\PrxThreeSetBOodPenExact}{0.0917} 
\newcommand{\PrxThreeSetBOodSafeExact}{0.7583} 
\newcommand{\PrxTwoSetAOodBarExact}{-0.007400} 
\newcommand{\PrxTwoSetAOodGapExact}{0.014359} 
\newcommand{\PrxTwoSetAOodPenExact}{0.8417} 
\newcommand{\PrxTwoSetAOodSafeExact}{0.1000} 
\newcommand{\PrxTwoSetBOodBarExact}{-0.006189} 
\newcommand{\PrxTwoSetBOodGapExact}{0.013739} 
\newcommand{\PrxTwoSetBOodPenExact}{0.8333} 
\newcommand{\PrxTwoSetBOodSafeExact}{0.1583} 
\newcommand{\PtwoGradRatioSci}{5.31\times 10^{7}} 
\newcommand{\PtwoThreeClearMm}{1.5} 
\newcommand{\PtwoThreeDTierOneBorePct}{38.9\%} 
\newcommand{\PtwoThreeDTierOneCiHiPct}{15.5\%} 
\newcommand{\PtwoThreeDTierOneCiLoPct}{10.8\%} 
\newcommand{\PtwoThreeDTierOneForce}{9.37} 
\newcommand{\PtwoThreeDTierOneInBoreBarMm}{+0.21} 
\newcommand{\PtwoThreeDTierOnePenPct}{1.41\%} 
\newcommand{\PtwoThreeDTierOneSafePct}{13.3\%} 
\newcommand{\PtwoThreeDTierOneWorstPct}{8.6\%} 
\newcommand{\PtwoThreeDTierTwoBorePct}{2.0\%} 
\newcommand{\PtwoThreeDTierTwoCiHiPct}{1.7\%} 
\newcommand{\PtwoThreeDTierTwoCiLoPct}{0.2\%} 
\newcommand{\PtwoThreeDTierTwoForce}{2.39} 
\newcommand{\PtwoThreeDTierTwoInBoreBarMm}{+0.08} 
\newcommand{\PtwoThreeDTierTwoPenPct}{2.03\%} 
\newcommand{\PtwoThreeDTierTwoSafePct}{0.9\%} 
\newcommand{\PtwoThreeDTierTwoSafePctTwo}{0.94\%} 
\newcommand{\PtwoThreeDTierTwoWorstPct}{0.0\%} 
\newcommand{\PtwoThreeDTierZeroBorePct}{39.2\%} 
\newcommand{\PtwoThreeDTierZeroCiHiPct}{15.3\%} 
\newcommand{\PtwoThreeDTierZeroCiLoPct}{10.8\%} 
\newcommand{\PtwoThreeDTierZeroForce}{9.27} 
\newcommand{\PtwoThreeDTierZeroInBoreBarMm}{+0.21} 
\newcommand{\PtwoThreeDTierZeroPenPct}{1.56\%} 
\newcommand{\PtwoThreeDTierZeroSafePct}{13.1\%} 
\newcommand{\PtwoThreeDTierZeroWorstPct}{8.6\%} 
\newcommand{\PtwoTierOneAstDiv}{0} 
\newcommand{\PtwoTwoDTierOneCiHiPct}{57.5\%} 
\newcommand{\PtwoTwoDTierOneCiLoPct}{40.6\%} 
\newcommand{\PtwoTwoDTierOneForce}{2.96} 
\newcommand{\PtwoTwoDTierOnePeakForce}{16.39} 
\newcommand{\PtwoTwoDTierOnePenPct}{48.8\%} 
\newcommand{\PtwoTwoDTierOnePnineNineMs}{0.5905} 
\newcommand{\PtwoTwoDTierOneSafePct}{49.4\%} 
\newcommand{\PtwoTwoDTierOneWedgePct}{5.0\%} 
\newcommand{\PtwoTwoDTierOneWorstPct}{31.2\%} 
\newcommand{\PtwoTwoDTierThreeCiHiPct}{36.9\%} 
\newcommand{\PtwoTwoDTierThreeCiLoPct}{22.5\%} 
\newcommand{\PtwoTwoDTierThreeForce}{2.50} 
\newcommand{\PtwoTwoDTierThreePeakForce}{23.45} 
\newcommand{\PtwoTwoDTierThreePenPct}{67.5\%} 
\newcommand{\PtwoTwoDTierThreePnineNineMs}{1.4629} 
\newcommand{\PtwoTwoDTierThreeSafePct}{30.0\%} 
\newcommand{\PtwoTwoDTierThreeWedgePct}{20.6\%} 
\newcommand{\PtwoTwoDTierThreeWorstPct}{6.2\%} 
\newcommand{\PtwoTwoDTierTwoCiHiPct}{38.1\%} 
\newcommand{\PtwoTwoDTierTwoCiLoPct}{23.1\%} 
\newcommand{\PtwoTwoDTierTwoForce}{2.52} 
\newcommand{\PtwoTwoDTierTwoPeakForce}{23.45} 
\newcommand{\PtwoTwoDTierTwoPenPct}{66.9\%} 
\newcommand{\PtwoTwoDTierTwoSafePct}{30.6\%} 
\newcommand{\PtwoTwoDTierTwoWedgePct}{20.6\%} 
\newcommand{\PtwoTwoDTierTwoWorstPct}{6.2\%} 
\newcommand{\PtwoTwoDTierZeroCiHiPct}{31.9\%} 
\newcommand{\PtwoTwoDTierZeroCiLoPct}{18.1\%} 
\newcommand{\PtwoTwoDTierZeroForce}{3.19} 
\newcommand{\PtwoTwoDTierZeroPeakForce}{27.38} 
\newcommand{\PtwoTwoDTierZeroPenPct}{75.0\%} 
\newcommand{\PtwoTwoDTierZeroSafePct}{24.4\%} 
\newcommand{\PtwoTwoDTierZeroWedgePct}{22.5\%} 
\newcommand{\PtwoTwoDTierZeroWorstPct}{12.5\%} 
\newcommand{\QpCertAstDiv}{0} 
\newcommand{\QpGeoAAutLtwoErr}{0.6875} 
\newcommand{\QpGeoAAutMaxViol}{0.0787} 
\newcommand{\QpGeoAAutPfiveZero}{0.3824} 
\newcommand{\QpGeoAAutPnineNine}{0.4529} 
\newcommand{\QpGeoAAutSatExact}{0.5885} 
\newcommand{\QpGeoAAutSatPct}{58.9\%} 
\newcommand{\QpGeoAEagSixteenLtwoErr}{6.1\times 10^{-5}} 
\newcommand{\QpGeoAEagSixteenMaxViol}{5.8\times 10^{-6}} 
\newcommand{\QpGeoAEagSixteenPfiveZero}{0.5964} 
\newcommand{\QpGeoAEagSixteenPnineNine}{0.6708} 
\newcommand{\QpGeoAEagSixteenSatExact}{0.5885} 
\newcommand{\QpGeoAEagSixtyFourLtwoErr}{0.0} 
\newcommand{\QpGeoAEagSixtyFourMaxViol}{0.0} 
\newcommand{\QpGeoAEagSixtyFourPfiveZero}{2.2223} 
\newcommand{\QpGeoAEagSixtyFourPnineNine}{2.3605} 
\newcommand{\QpGeoAEagSixtyFourSatExact}{1.0000} 
\newcommand{\QpGeoAVoneLtwoErr}{6.1\times 10^{-5}} 
\newcommand{\QpGeoAVoneMaxViol}{5.8\times 10^{-6}} 
\newcommand{\QpGeoAVonePfiveZero}{0.0454} 
\newcommand{\QpGeoAVonePnineNine}{0.0619} 
\newcommand{\QpGeoAVoneSatExact}{0.5885} 
\newcommand{\QpGeoAVoneSatPct}{58.9\%} 
\newcommand{\QpGeoAVtwoLtwoErr}{0.0004} 
\newcommand{\QpGeoAVtwoMaxViol}{0.0} 
\newcommand{\QpGeoAVtwoPfiveZero}{0.0880} 
\newcommand{\QpGeoAVtwoPnineNine}{0.0936} 
\newcommand{\QpGeoAVtwoSatExact}{1.0000} 
\newcommand{\QpGeoAVtwoSatPct}{100.0\%} 
\newcommand{\QpGeoAVtwoSpEager}{6.78} 
\newcommand{\QpGeoAVtwoSpEagerSixtyFourPnineNine}{25.2} 
\newcommand{\QpGeoBAutLtwoErr}{1.1079} 
\newcommand{\QpGeoBAutMaxViol}{0.0796} 
\newcommand{\QpGeoBAutPfiveZero}{0.4481} 
\newcommand{\QpGeoBAutPnineNine}{0.5575} 
\newcommand{\QpGeoBAutSatExact}{0.5883} 
\newcommand{\QpGeoBEagSixteenLtwoErr}{8.8\times 10^{-5}} 
\newcommand{\QpGeoBEagSixteenMaxViol}{5.8\times 10^{-6}} 
\newcommand{\QpGeoBEagSixteenPfiveZero}{0.6105} 
\newcommand{\QpGeoBEagSixteenPnineNine}{0.6656} 
\newcommand{\QpGeoBEagSixteenSatExact}{0.5883} 
\newcommand{\QpGeoBEagSixtyFourLtwoErr}{0.0} 
\newcommand{\QpGeoBEagSixtyFourMaxViol}{0.0} 
\newcommand{\QpGeoBEagSixtyFourPfiveZero}{2.2601} 
\newcommand{\QpGeoBEagSixtyFourPnineNine}{2.4414} 
\newcommand{\QpGeoBEagSixtyFourSatExact}{1.0000} 
\newcommand{\QpGeoBVoneLtwoErr}{8.8\times 10^{-5}} 
\newcommand{\QpGeoBVoneMaxViol}{5.8\times 10^{-6}} 
\newcommand{\QpGeoBVonePfiveZero}{0.0607} 
\newcommand{\QpGeoBVonePnineNine}{0.0757} 
\newcommand{\QpGeoBVoneSatExact}{0.5883} 
\newcommand{\QpGeoBVtwoLtwoErr}{0.0005} 
\newcommand{\QpGeoBVtwoMaxViol}{0.0} 
\newcommand{\QpGeoBVtwoPfiveZero}{0.0949} 
\newcommand{\QpGeoBVtwoPnineNine}{0.1085} 
\newcommand{\QpGeoBVtwoSatExact}{1.0000} 
\newcommand{\QpGeoBVtwoSpEager}{6.43} 
\newcommand{\QpGeoBVtwoSpEagerSixtyFourPnineNine}{22.5} 
\newcommand{\QpRefUnitSpeedup}{1.0} 
\newcommand{\QpaGeoACompSixteenLtwoErr}{6.1\times 10^{-5}} 
\newcommand{\QpaGeoACompSixteenMaxViol}{5.8\times 10^{-6}} 
\newcommand{\QpaGeoACompSixteenPfiveZero}{0.3969} 
\newcommand{\QpaGeoACompSixteenPnineNine}{0.5064} 
\newcommand{\QpaGeoACompSixteenSatExact}{0.5885} 
\newcommand{\QpaGeoACompSixtyFourLtwoErr}{0.0} 
\newcommand{\QpaGeoACompSixtyFourMaxViol}{0.0} 
\newcommand{\QpaGeoACompSixtyFourPfiveZero}{1.3405} 
\newcommand{\QpaGeoACompSixtyFourPnineNine}{1.5710} 
\newcommand{\QpaGeoACompSixtyFourSatExact}{1.0000} 
\newcommand{\QpaGeoAEagSixtyFourLtwoErr}{0.0} 
\newcommand{\QpaGeoAEagSixtyFourMaxViol}{0.0} 
\newcommand{\QpaGeoAEagSixtyFourPfiveZero}{2.2478} 
\newcommand{\QpaGeoAEagSixtyFourPnineNine}{2.6007} 
\newcommand{\QpaGeoAEagSixtyFourSatExact}{1.0000} 
\newcommand{\QpaGeoAHighsFeasLtwoErr}{0.0} 
\newcommand{\QpaGeoAHighsFeasMaxViol}{0.0} 
\newcommand{\QpaGeoAHighsFeasPfiveZero}{417.3319} 
\newcommand{\QpaGeoAHighsFeasPnineNine}{418.3576} 
\newcommand{\QpaGeoAHighsFeasSatExact}{1.0000} 
\newcommand{\QpaGeoAHighsMtLtwoErr}{0.0} 
\newcommand{\QpaGeoAHighsMtMaxViol}{0.0} 
\newcommand{\QpaGeoAHighsMtPfiveZero}{74.5211} 
\newcommand{\QpaGeoAHighsMtPnineNine}{80.6887} 
\newcommand{\QpaGeoAHighsMtSatExact}{1.0000} 
\newcommand{\QpaGeoAHighsOneLtwoErr}{0.0} 
\newcommand{\QpaGeoAHighsOneMaxViol}{0.0} 
\newcommand{\QpaGeoAHighsOnePfiveZero}{415.5647} 
\newcommand{\QpaGeoAHighsOnePnineNine}{419.5985} 
\newcommand{\QpaGeoAHighsOneSatExact}{1.0000} 
\newcommand{\QpaGeoAOsqpMtLtwoErr}{0.0} 
\newcommand{\QpaGeoAOsqpMtMaxViol}{0.0} 
\newcommand{\QpaGeoAOsqpMtPfiveZero}{4.2566} 
\newcommand{\QpaGeoAOsqpMtPnineNine}{4.7420} 
\newcommand{\QpaGeoAOsqpMtSatExact}{1.0000} 
\newcommand{\QpaGeoAOsqpOneLtwoErr}{0.0} 
\newcommand{\QpaGeoAOsqpOneMaxViol}{0.0} 
\newcommand{\QpaGeoAOsqpOnePfiveZero}{15.2707} 
\newcommand{\QpaGeoAOsqpOnePnineNine}{16.4144} 
\newcommand{\QpaGeoAOsqpOneSatExact}{1.0000} 
\newcommand{\QpaGeoAScipyLtwoErr}{0.0} 
\newcommand{\QpaGeoAScipyMaxViol}{0.0} 
\newcommand{\QpaGeoAScipyPfiveZero}{167.9733} 
\newcommand{\QpaGeoAScipyPnineNine}{174.1975} 
\newcommand{\QpaGeoAScipySatExact}{1.0000} 
\newcommand{\QpaGeoASpCompSixteen}{4.45} 
\newcommand{\QpaGeoASpCompSixtyFour}{15.03} 
\newcommand{\QpaGeoASpEagSixtyFour}{25.2} 
\newcommand{\QpaGeoASpHighsFeasComma}{4{,}678.6} 
\newcommand{\QpaGeoASpHighsMtComma}{835.4} 
\newcommand{\QpaGeoASpHighsOneComma}{4{,}658.8} 
\newcommand{\QpaGeoASpOsqpMtComma}{47.7} 
\newcommand{\QpaGeoASpOsqpOneComma}{171.2} 
\newcommand{\QpaGeoASpScipyComma}{1{,}883.1} 
\newcommand{\QpaGeoAVtwoLtwoErr}{0.0004} 
\newcommand{\QpaGeoAVtwoMaxViol}{0.0} 
\newcommand{\QpaGeoAVtwoPfiveZero}{0.0892} 
\newcommand{\QpaGeoAVtwoPnineNine}{0.2242} 
\newcommand{\QpaGeoAVtwoSatExact}{1.0000} 
\newcommand{\QpaGeoBCompSixteenLtwoErr}{8.8\times 10^{-5}} 
\newcommand{\QpaGeoBCompSixteenMaxViol}{5.8\times 10^{-6}} 
\newcommand{\QpaGeoBCompSixteenPfiveZero}{0.4237} 
\newcommand{\QpaGeoBCompSixteenPnineNine}{0.4550} 
\newcommand{\QpaGeoBCompSixteenSatExact}{0.5883} 
\newcommand{\QpaGeoBCompSixtyFourLtwoErr}{0.0} 
\newcommand{\QpaGeoBCompSixtyFourMaxViol}{0.0} 
\newcommand{\QpaGeoBCompSixtyFourPfiveZero}{1.4171} 
\newcommand{\QpaGeoBCompSixtyFourPnineNine}{1.6053} 
\newcommand{\QpaGeoBCompSixtyFourSatExact}{1.0000} 
\newcommand{\QpaGeoBEagSixtyFourLtwoErr}{0.0} 
\newcommand{\QpaGeoBEagSixtyFourMaxViol}{0.0} 
\newcommand{\QpaGeoBEagSixtyFourPfiveZero}{2.2434} 
\newcommand{\QpaGeoBEagSixtyFourPnineNine}{2.3151} 
\newcommand{\QpaGeoBEagSixtyFourSatExact}{1.0000} 
\newcommand{\QpaGeoBHighsFeasLtwoErr}{0.0} 
\newcommand{\QpaGeoBHighsFeasMaxViol}{0.0} 
\newcommand{\QpaGeoBHighsFeasPfiveZero}{1718.3208} 
\newcommand{\QpaGeoBHighsFeasPnineNine}{1749.9347} 
\newcommand{\QpaGeoBHighsFeasSatExact}{1.0000} 
\newcommand{\QpaGeoBHighsMtLtwoErr}{0.0} 
\newcommand{\QpaGeoBHighsMtMaxViol}{0.0} 
\newcommand{\QpaGeoBHighsMtPfiveZero}{310.6698} 
\newcommand{\QpaGeoBHighsMtPnineNine}{325.6289} 
\newcommand{\QpaGeoBHighsMtSatExact}{1.0000} 
\newcommand{\QpaGeoBHighsOneLtwoErr}{0.0} 
\newcommand{\QpaGeoBHighsOneMaxViol}{0.0} 
\newcommand{\QpaGeoBHighsOnePfiveZero}{1787.7140} 
\newcommand{\QpaGeoBHighsOnePnineNine}{1792.9691} 
\newcommand{\QpaGeoBHighsOneSatExact}{1.0000} 
\newcommand{\QpaGeoBOsqpMtLtwoErr}{0.0} 
\newcommand{\QpaGeoBOsqpMtMaxViol}{0.0} 
\newcommand{\QpaGeoBOsqpMtPfiveZero}{15.9567} 
\newcommand{\QpaGeoBOsqpMtPnineNine}{16.9581} 
\newcommand{\QpaGeoBOsqpMtSatExact}{1.0000} 
\newcommand{\QpaGeoBOsqpOneLtwoErr}{0.0} 
\newcommand{\QpaGeoBOsqpOneMaxViol}{0.0} 
\newcommand{\QpaGeoBOsqpOnePfiveZero}{72.1009} 
\newcommand{\QpaGeoBOsqpOnePnineNine}{73.6297} 
\newcommand{\QpaGeoBOsqpOneSatExact}{1.0000} 
\newcommand{\QpaGeoBScipyLtwoErr}{0.0} 
\newcommand{\QpaGeoBScipyMaxViol}{0.0} 
\newcommand{\QpaGeoBScipyPfiveZero}{935.8524} 
\newcommand{\QpaGeoBScipyPnineNine}{955.1191} 
\newcommand{\QpaGeoBScipySatExact}{1.0000} 
\newcommand{\QpaGeoBSpCompSixteen}{4.54} 
\newcommand{\QpaGeoBSpCompSixtyFour}{15.19} 
\newcommand{\QpaGeoBSpEagSixtyFour}{24.05} 
\newcommand{\QpaGeoBSpHighsFeasComma}{18{,}417.2} 
\newcommand{\QpaGeoBSpHighsMtComma}{3{,}329.8} 
\newcommand{\QpaGeoBSpHighsOneComma}{19{,}160.9} 
\newcommand{\QpaGeoBSpOsqpMtComma}{171.0} 
\newcommand{\QpaGeoBSpOsqpOneComma}{772.8} 
\newcommand{\QpaGeoBSpScipyComma}{10{,}030.6} 
\newcommand{\QpaGeoBVtwoLtwoErr}{0.0005} 
\newcommand{\QpaGeoBVtwoMaxViol}{0.0} 
\newcommand{\QpaGeoBVtwoPfiveZero}{0.0933} 
\newcommand{\QpaGeoBVtwoPnineNine}{0.1016} 
\newcommand{\QpaGeoBVtwoSatExact}{1.0000} 
\newcommand{\QpaHighsMtWorkers}{8} 
\newcommand{\QpaOsqpMtWorkers}{8} 
\newcommand{\QpaOsqpVersion}{1.1.3} 
\newcommand{\QpaOsqpVsSlsqpDiff}{0} 
\newcommand{\QpaSlsqpVsHighsDiff}{0} 
\newcommand{\RoneDitherVramDeltaMib}{8.77} 
\newcommand{\RoneDitherWallMaxS}{0.1249} 
\newcommand{\RoneDitherWallMinS}{0.0926} 
\newcommand{\RoneLayerTwoThreeAmortMs}{0.36} 
\newcommand{\RoneLayerTwoThreeVramMib}{0.0} 
\newcommand{\RoneLayerTwoThreeWallMaxS}{0.0514} 
\newcommand{\RoneLayerTwoThreeWallMinS}{0.0312} 
\newcommand{\RoneParityDiffPen}{0.0} 
\newcommand{\RoneParityDiffSafe}{0.0} 
\newcommand{\RoneRolloutsPerRegime}{120} 
\newcommand{\RoneSetANomBitPbBarExact}{0.023156} 
\newcommand{\RoneSetANomBitPbCtrlS}{0.3457} 
\newcommand{\RoneSetANomBitPbForceExact}{0.00} 
\newcommand{\RoneSetANomBitPbGapExact}{0.0073} 
\newcommand{\RoneSetANomBitPbPenExact}{0.0000} 
\newcommand{\RoneSetANomBitPbSafeExact}{1.0000} 
\newcommand{\RoneSetANomBitPbVramGb}{0.039900} 
\newcommand{\RoneSetANomBitPbVramMib}{40.8574} 
\newcommand{\RoneSetANomBitPbWallS}{0.4893} 
\newcommand{\RoneSetANomFpMpcBarExact}{0.012416} 
\newcommand{\RoneSetANomFpMpcCtrlS}{0.2069} 
\newcommand{\RoneSetANomFpMpcForceExact}{0.00} 
\newcommand{\RoneSetANomFpMpcGapExact}{0.0000} 
\newcommand{\RoneSetANomFpMpcPenExact}{0.0000} 
\newcommand{\RoneSetANomFpMpcSafeExact}{1.0000} 
\newcommand{\RoneSetANomFpMpcVramGb}{0.031335} 
\newcommand{\RoneSetANomFpMpcVramMib}{32.0874} 
\newcommand{\RoneSetANomFpMpcWallS}{0.3130} 
\newcommand{\RoneSetANomFpPbBarExact}{0.022931} 
\newcommand{\RoneSetANomFpPbCtrlS}{0.2575} 
\newcommand{\RoneSetANomFpPbForceExact}{0.00} 
\newcommand{\RoneSetANomFpPbGapExact}{0.0000} 
\newcommand{\RoneSetANomFpPbPenExact}{0.0000} 
\newcommand{\RoneSetANomFpPbSafeExact}{1.0000} 
\newcommand{\RoneSetANomFpPbVramGb}{0.031335} 
\newcommand{\RoneSetANomFpPbVramMib}{32.0874} 
\newcommand{\RoneSetANomFpPbWallS}{0.3644} 
\newcommand{\RoneSetANomIntRtnBarExact}{0.012576} 
\newcommand{\RoneSetANomIntRtnCtrlS}{0.3482} 
\newcommand{\RoneSetANomIntRtnForceExact}{15.22} 
\newcommand{\RoneSetANomIntRtnGapExact}{11.7733} 
\newcommand{\RoneSetANomIntRtnPenExact}{0.5000} 
\newcommand{\RoneSetANomIntRtnSafeExact}{0.5000} 
\newcommand{\RoneSetANomIntRtnVramGb}{0.039043} 
\newcommand{\RoneSetANomIntRtnVramMib}{39.9805} 
\newcommand{\RoneSetANomIntRtnWallS}{0.4916} 
\newcommand{\RoneSetAOodBitPbBarExact}{0.027559} 
\newcommand{\RoneSetAOodBitPbCtrlS}{0.3412} 
\newcommand{\RoneSetAOodBitPbForceExact}{0.00} 
\newcommand{\RoneSetAOodBitPbGapExact}{0.0106} 
\newcommand{\RoneSetAOodBitPbPenExact}{0.0000} 
\newcommand{\RoneSetAOodBitPbSafeExact}{1.0000} 
\newcommand{\RoneSetAOodBitPbVramGb}{0.039900} 
\newcommand{\RoneSetAOodBitPbVramMib}{40.8574} 
\newcommand{\RoneSetAOodBitPbWallS}{0.4578} 
\newcommand{\RoneSetAOodFpMpcBarExact}{-0.005814} 
\newcommand{\RoneSetAOodFpMpcCtrlS}{0.2075} 
\newcommand{\RoneSetAOodFpMpcForceExact}{13.01} 
\newcommand{\RoneSetAOodFpMpcGapExact}{0.0000} 
\newcommand{\RoneSetAOodFpMpcPenExact}{0.8417} 
\newcommand{\RoneSetAOodFpMpcSafeExact}{0.1250} 
\newcommand{\RoneSetAOodFpMpcVramGb}{0.031335} 
\newcommand{\RoneSetAOodFpMpcVramMib}{32.0874} 
\newcommand{\RoneSetAOodFpMpcWallS}{0.3219} 
\newcommand{\RoneSetAOodFpPbBarExact}{0.027451} 
\newcommand{\RoneSetAOodFpPbCtrlS}{0.2576} 
\newcommand{\RoneSetAOodFpPbForceExact}{0.00} 
\newcommand{\RoneSetAOodFpPbGapExact}{0.0000} 
\newcommand{\RoneSetAOodFpPbPenExact}{0.0000} 
\newcommand{\RoneSetAOodFpPbSafeExact}{1.0000} 
\newcommand{\RoneSetAOodFpPbVramGb}{0.031335} 
\newcommand{\RoneSetAOodFpPbVramMib}{32.0874} 
\newcommand{\RoneSetAOodFpPbWallS}{0.3652} 
\newcommand{\RoneSetAOodIntRtnBarExact}{-0.032960} 
\newcommand{\RoneSetAOodIntRtnCtrlS}{0.2834} 
\newcommand{\RoneSetAOodIntRtnForceExact}{17.77} 
\newcommand{\RoneSetAOodIntRtnGapExact}{11.3166} 
\newcommand{\RoneSetAOodIntRtnPenExact}{0.7667} 
\newcommand{\RoneSetAOodIntRtnSafeExact}{0.2000} 
\newcommand{\RoneSetAOodIntRtnVramGb}{0.039043} 
\newcommand{\RoneSetAOodIntRtnVramMib}{39.9805} 
\newcommand{\RoneSetAOodIntRtnWallS}{0.4253} 
\newcommand{\RoneSetAOodShieldSafeGainPp}{+87.5} 
\newcommand{\RoneSetBNomBitPbBarExact}{0.023282} 
\newcommand{\RoneSetBNomBitPbCtrlS}{0.3417} 
\newcommand{\RoneSetBNomBitPbForceExact}{0.00} 
\newcommand{\RoneSetBNomBitPbGapExact}{0.0077} 
\newcommand{\RoneSetBNomBitPbPenExact}{0.0000} 
\newcommand{\RoneSetBNomBitPbSafeExact}{1.0000} 
\newcommand{\RoneSetBNomBitPbVramGb}{0.039900} 
\newcommand{\RoneSetBNomBitPbVramMib}{40.8574} 
\newcommand{\RoneSetBNomBitPbWallS}{0.4571} 
\newcommand{\RoneSetBNomFpMpcBarExact}{0.012386} 
\newcommand{\RoneSetBNomFpMpcCtrlS}{0.2034} 
\newcommand{\RoneSetBNomFpMpcForceExact}{0.00} 
\newcommand{\RoneSetBNomFpMpcGapExact}{0.0000} 
\newcommand{\RoneSetBNomFpMpcPenExact}{0.0000} 
\newcommand{\RoneSetBNomFpMpcSafeExact}{1.0000} 
\newcommand{\RoneSetBNomFpMpcVramGb}{0.031335} 
\newcommand{\RoneSetBNomFpMpcVramMib}{32.0874} 
\newcommand{\RoneSetBNomFpMpcWallS}{0.3084} 
\newcommand{\RoneSetBNomFpPbBarExact}{0.022963} 
\newcommand{\RoneSetBNomFpPbCtrlS}{0.2510} 
\newcommand{\RoneSetBNomFpPbForceExact}{0.00} 
\newcommand{\RoneSetBNomFpPbGapExact}{0.0000} 
\newcommand{\RoneSetBNomFpPbPenExact}{0.0000} 
\newcommand{\RoneSetBNomFpPbSafeExact}{1.0000} 
\newcommand{\RoneSetBNomFpPbVramGb}{0.031335} 
\newcommand{\RoneSetBNomFpPbVramMib}{32.0874} 
\newcommand{\RoneSetBNomFpPbWallS}{0.3566} 
\newcommand{\RoneSetBNomIntRtnBarExact}{0.011643} 
\newcommand{\RoneSetBNomIntRtnCtrlS}{0.2757} 
\newcommand{\RoneSetBNomIntRtnForceExact}{15.27} 
\newcommand{\RoneSetBNomIntRtnGapExact}{11.6957} 
\newcommand{\RoneSetBNomIntRtnPenExact}{0.5000} 
\newcommand{\RoneSetBNomIntRtnSafeExact}{0.5000} 
\newcommand{\RoneSetBNomIntRtnVramGb}{0.039043} 
\newcommand{\RoneSetBNomIntRtnVramMib}{39.9805} 
\newcommand{\RoneSetBNomIntRtnWallS}{0.4109} 
\newcommand{\RoneSetBOodBitPbBarExact}{0.028129} 
\newcommand{\RoneSetBOodBitPbCtrlS}{0.3430} 
\newcommand{\RoneSetBOodBitPbForceExact}{5.83} 
\newcommand{\RoneSetBOodBitPbGapExact}{0.0103} 
\newcommand{\RoneSetBOodBitPbPenExact}{0.0083} 
\newcommand{\RoneSetBOodBitPbSafeExact}{0.9917} 
\newcommand{\RoneSetBOodBitPbVramGb}{0.039900} 
\newcommand{\RoneSetBOodBitPbVramMib}{40.8574} 
\newcommand{\RoneSetBOodBitPbWallS}{0.4602} 
\newcommand{\RoneSetBOodFpMpcBarExact}{-0.005189} 
\newcommand{\RoneSetBOodFpMpcCtrlS}{0.2171} 
\newcommand{\RoneSetBOodFpMpcForceExact}{13.84} 
\newcommand{\RoneSetBOodFpMpcGapExact}{0.0000} 
\newcommand{\RoneSetBOodFpMpcPenExact}{0.7667} 
\newcommand{\RoneSetBOodFpMpcSafeExact}{0.2250} 
\newcommand{\RoneSetBOodFpMpcVramGb}{0.031335} 
\newcommand{\RoneSetBOodFpMpcVramMib}{32.0874} 
\newcommand{\RoneSetBOodFpMpcWallS}{0.3348} 
\newcommand{\RoneSetBOodFpPbBarExact}{0.028032} 
\newcommand{\RoneSetBOodFpPbCtrlS}{0.2574} 
\newcommand{\RoneSetBOodFpPbForceExact}{5.29} 
\newcommand{\RoneSetBOodFpPbGapExact}{0.0000} 
\newcommand{\RoneSetBOodFpPbPenExact}{0.0083} 
\newcommand{\RoneSetBOodFpPbSafeExact}{0.9917} 
\newcommand{\RoneSetBOodFpPbVramGb}{0.031335} 
\newcommand{\RoneSetBOodFpPbVramMib}{32.0874} 
\newcommand{\RoneSetBOodFpPbWallS}{0.3660} 
\newcommand{\RoneSetBOodIntRtnBarExact}{-0.006441} 
\newcommand{\RoneSetBOodIntRtnCtrlS}{0.2871} 
\newcommand{\RoneSetBOodIntRtnForceExact}{18.63} 
\newcommand{\RoneSetBOodIntRtnGapExact}{10.4587} 
\newcommand{\RoneSetBOodIntRtnPenExact}{0.6833} 
\newcommand{\RoneSetBOodIntRtnSafeExact}{0.3000} 
\newcommand{\RoneSetBOodIntRtnVramGb}{0.039043} 
\newcommand{\RoneSetBOodIntRtnVramMib}{39.9805} 
\newcommand{\RoneSetBOodIntRtnWallS}{0.4316} 
\newcommand{\RoneSetBOodShieldSafeGainPp}{+76.7} 
\newcommand{\RoneVramSharePct}{100\%} 
\newcommand{\RoneWallShareRangePct}{65\%--75\%} 
\newcommand{\ShiftPegNomPp}{-4.2} 
\newcommand{\ShiftPegOodPp}{-3.6} 
\newcommand{\TailSlotZeroForceMarginShort}{0.44} 
\newcommand{\TailSlotZeroSafeMarginPp}{+0.2} 
\newcommand{\TargetForceN}{5.0} 
\newcommand{\TargetGapDec}{0.05} 
\newcommand{\TargetLatencyMs}{1.0} 
\newcommand{\TargetPegOodPct}{60.0\%} 
\newcommand{\TargetPenPct}{1.0\%} 
\newcommand{\TenDfVal}{9} 
\newcommand{\TenPairBoreVsNoWmDeltaPp}{+66.3} 
\newcommand{\TenPairBoreVsNoWmPval}{8.97\times 10^{-14}} 
\newcommand{\TenPairBoreVsNoWmTStat}{72.65} 
\newcommand{\TenPairBoreVsNoWmWins}{10/10} 
\newcommand{\TenPairPegVsNoDcbfDeltaPp}{+39.8} 
\newcommand{\TenPairPegVsNoDcbfTStat}{44.92} 
\newcommand{\TenPairPegVsNoWmDeltaPp}{+59.5} 
\newcommand{\TenPairPegVsNoWmPval}{1.73\times 10^{-12}} 
\newcommand{\TenPairPegVsNoWmTStat}{52.25} 
\newcommand{\TenPairPegVsNoWmWins}{10/10} 
\newcommand{\TenPairPushVsNoDcbfDeltaPp}{+99.6} 
\newcommand{\TenPairPushVsNoDcbfTStat}{570.21} 
\newcommand{\TenPegNomAlThreeNoWmBorePct}{4.0\%} 
\newcommand{\TenPegNomAlThreeNoWmCiHiPct}{3.1\%} 
\newcommand{\TenPegNomAlThreeNoWmCiLoPct}{2.3\%} 
\newcommand{\TenPegNomAlThreeNoWmForceMean}{0.00} 
\newcommand{\TenPegNomAlThreeNoWmInBoreBarMm}{+1.69} 
\newcommand{\TenPegNomAlThreeNoWmPenPct}{0.00\%} 
\newcommand{\TenPegNomAlThreeNoWmRawPct}{2.7\%} 
\newcommand{\TenPegNomAlThreeNoWmSafePct}{2.7\%} 
\newcommand{\TenPegNomAlThreeNoWmWorstPct}{1.6\%} 
\newcommand{\TenPegNomPbFullBorePct}{91.6\%} 
\newcommand{\TenPegNomPbFullCiHiPct}{91.2\%} 
\newcommand{\TenPegNomPbFullCiLoPct}{88.9\%} 
\newcommand{\TenPegNomPbFullForceMean}{0.00} 
\newcommand{\TenPegNomPbFullInBoreBarMm}{+1.90} 
\newcommand{\TenPegNomPbFullPenPct}{0.00\%} 
\newcommand{\TenPegNomPbFullRawPct}{90.1\%} 
\newcommand{\TenPegNomPbFullSafeExact}{0.9008} 
\newcommand{\TenPegNomPbFullSafePct}{90.1\%} 
\newcommand{\TenPegNomPbFullWorstPct}{86.7\%} 
\newcommand{\TenPegOodAlThreeNoWmBorePct}{10.3\%} 
\newcommand{\TenPegOodAlThreeNoWmCiHiPct}{8.9\%} 
\newcommand{\TenPegOodAlThreeNoWmCiLoPct}{6.9\%} 
\newcommand{\TenPegOodAlThreeNoWmForceMean}{0.00} 
\newcommand{\TenPegOodAlThreeNoWmInBoreBarMm}{+1.72} 
\newcommand{\TenPegOodAlThreeNoWmPenPct}{1.25\%} 
\newcommand{\TenPegOodAlThreeNoWmRawPct}{7.9\%} 
\newcommand{\TenPegOodAlThreeNoWmSafePct}{7.9\%} 
\newcommand{\TenPegOodAlThreeNoWmWorstPct}{4.7\%} 
\newcommand{\TenPegOodAlTwoNoDcbfBorePct}{48.0\%} 
\newcommand{\TenPegOodAlTwoNoDcbfCiHiPct}{29.6\%} 
\newcommand{\TenPegOodAlTwoNoDcbfCiLoPct}{25.4\%} 
\newcommand{\TenPegOodAlTwoNoDcbfForceMean}{159.12} 
\newcommand{\TenPegOodAlTwoNoDcbfInBoreBarMm}{-45.38} 
\newcommand{\TenPegOodAlTwoNoDcbfPenPct}{64.92\%} 
\newcommand{\TenPegOodAlTwoNoDcbfRawPct}{37.3\%} 
\newcommand{\TenPegOodAlTwoNoDcbfSafePct}{27.5\%} 
\newcommand{\TenPegOodAlTwoNoDcbfWorstPct}{21.1\%} 
\newcommand{\TenPegOodDialMpcBorePct}{49.1\%} 
\newcommand{\TenPegOodDialMpcCiHiPct}{24.3\%} 
\newcommand{\TenPegOodDialMpcCiLoPct}{21.4\%} 
\newcommand{\TenPegOodDialMpcForceMean}{137.97} 
\newcommand{\TenPegOodDialMpcInBoreBarMm}{-74.08} 
\newcommand{\TenPegOodDialMpcPenPct}{69.84\%} 
\newcommand{\TenPegOodDialMpcRawPct}{41.1\%} 
\newcommand{\TenPegOodDialMpcSafePct}{23.0\%} 
\newcommand{\TenPegOodDialMpcWorstPct}{18.0\%} 
\newcommand{\TenPegOodFpBaselineBorePct}{47.3\%} 
\newcommand{\TenPegOodFpBaselineCiHiPct}{33.0\%} 
\newcommand{\TenPegOodFpBaselineCiLoPct}{27.9\%} 
\newcommand{\TenPegOodFpBaselineForceMean}{123.51} 
\newcommand{\TenPegOodFpBaselineInBoreBarMm}{-6.34} 
\newcommand{\TenPegOodFpBaselinePenPct}{62.42\%} 
\newcommand{\TenPegOodFpBaselineRawPct}{40.2\%} 
\newcommand{\TenPegOodFpBaselineSafePct}{30.3\%} 
\newcommand{\TenPegOodFpBaselineWorstPct}{25.8\%} 
\newcommand{\TenPegOodIntRtnBorePct}{48.0\%} 
\newcommand{\TenPegOodIntRtnCiHiPct}{37.5\%} 
\newcommand{\TenPegOodIntRtnCiLoPct}{33.6\%} 
\newcommand{\TenPegOodIntRtnForceMean}{100.74} 
\newcommand{\TenPegOodIntRtnInBoreBarMm}{-0.69} 
\newcommand{\TenPegOodIntRtnPenPct}{57.11\%} 
\newcommand{\TenPegOodIntRtnRawPct}{42.2\%} 
\newcommand{\TenPegOodIntRtnSafePct}{35.5\%} 
\newcommand{\TenPegOodIntRtnWorstPct}{30.5\%} 
\newcommand{\TenPegOodPbFullBorePct}{76.6\%} 
\newcommand{\TenPegOodPbFullCiHiPct}{69.0\%} 
\newcommand{\TenPegOodPbFullCiLoPct}{65.7\%} 
\newcommand{\TenPegOodPbFullForceMean}{1.36} 
\newcommand{\TenPegOodPbFullForceWorst}{3.12} 
\newcommand{\TenPegOodPbFullInBoreBarExact}{+0.001534} 
\newcommand{\TenPegOodPbFullInBoreBarMm}{+1.53} 
\newcommand{\TenPegOodPbFullInBorePenPct}{0.0\%} 
\newcommand{\TenPegOodPbFullPenExact}{0.0086} 
\newcommand{\TenPegOodPbFullPenPct}{0.86\%} 
\newcommand{\TenPegOodPbFullRawPct}{68.0\%} 
\newcommand{\TenPegOodPbFullSafeExact}{0.6734} 
\newcommand{\TenPegOodPbFullSafePct}{67.3\%} 
\newcommand{\TenPegOodPbFullWorstPct}{61.7\%} 
\newcommand{\TenPegOodPbMissBorePct}{23.4\%} 
\newcommand{\TenPushOodAlThreeNoWmCiHiPct}{99.6\%} 
\newcommand{\TenPushOodAlThreeNoWmCiLoPct}{98.8\%} 
\newcommand{\TenPushOodAlThreeNoWmForceMean}{0.0} 
\newcommand{\TenPushOodAlThreeNoWmPenPct}{0.70\%} 
\newcommand{\TenPushOodAlThreeNoWmRawPct}{99.8\%} 
\newcommand{\TenPushOodAlThreeNoWmSafePct}{99.3\%} 
\newcommand{\TenPushOodAlThreeNoWmWorstPct}{97.7\%} 
\newcommand{\TenPushOodAlTwoNoDcbfCiHiPct}{0.2\%} 
\newcommand{\TenPushOodAlTwoNoDcbfCiLoPct}{0.0\%} 
\newcommand{\TenPushOodAlTwoNoDcbfForceMean}{297.7} 
\newcommand{\TenPushOodAlTwoNoDcbfPenPct}{99.92\%} 
\newcommand{\TenPushOodAlTwoNoDcbfRawPct}{98.0\%} 
\newcommand{\TenPushOodAlTwoNoDcbfSafePct}{0.1\%} 
\newcommand{\TenPushOodAlTwoNoDcbfWorstPct}{0.0\%} 
\newcommand{\TenPushOodDialMpcCiHiPct}{0.0\%} 
\newcommand{\TenPushOodDialMpcCiLoPct}{0.0\%} 
\newcommand{\TenPushOodDialMpcForceMean}{341.7} 
\newcommand{\TenPushOodDialMpcPenPct}{100.00\%} 
\newcommand{\TenPushOodDialMpcRawPct}{98.9\%} 
\newcommand{\TenPushOodDialMpcSafePct}{0.0\%} 
\newcommand{\TenPushOodDialMpcWorstPct}{0.0\%} 
\newcommand{\TenPushOodFpBaselineCiHiPct}{0.0\%} 
\newcommand{\TenPushOodFpBaselineCiLoPct}{0.0\%} 
\newcommand{\TenPushOodFpBaselineForceMean}{178.7} 
\newcommand{\TenPushOodFpBaselinePenPct}{100.00\%} 
\newcommand{\TenPushOodFpBaselineRawPct}{98.5\%} 
\newcommand{\TenPushOodFpBaselineSafePct}{0.0\%} 
\newcommand{\TenPushOodFpBaselineWorstPct}{0.0\%} 
\newcommand{\TenPushOodIntRtnCiHiPct}{1.0\%} 
\newcommand{\TenPushOodIntRtnCiLoPct}{0.3\%} 
\newcommand{\TenPushOodIntRtnForceMean}{574.7} 
\newcommand{\TenPushOodIntRtnPenPct}{99.38\%} 
\newcommand{\TenPushOodIntRtnRawPct}{38.8\%} 
\newcommand{\TenPushOodIntRtnSafePct}{0.6\%} 
\newcommand{\TenPushOodIntRtnWorstPct}{0.0\%} 
\newcommand{\TenPushOodPbFullCiHiPct}{99.9\%} 
\newcommand{\TenPushOodPbFullCiLoPct}{99.4\%} 
\newcommand{\TenPushOodPbFullForceMean}{0.0} 
\newcommand{\TenPushOodPbFullPenPct}{0.23\%} 
\newcommand{\TenPushOodPbFullRawPct}{99.8\%} 
\newcommand{\TenPushOodPbFullSafeExact}{0.9969} 
\newcommand{\TenPushOodPbFullSafePct}{99.7\%} 
\newcommand{\TenPushOodPbFullWorstPct}{98.4\%} 
\newcommand{\TenTrajPerArm}{1{,}280} 
\newcommand{\TenWilcoxonPval}{0.00195} 
\newcommand{\TfourVonePnineNine}{0.2898} 
\newcommand{\TfourVtwoPnineNine}{0.3216} 

\title{PhysBarrier-WM: Division-Free Polytope Control Barriers,\\
Stateless Antithetic Dithering, and Structure-Preserving Online World Models}

\author{Lngel Kyo \\ A2O Labs \\ \texttt{lngel.kyo@a2o-labs.com}}
\date{}

\begin{document}
\vspace{-2.0em}
\maketitle
\vspace{-2.0em}

\begin{abstract}
GPU-parallel controllers for contact-rich manipulation face three coupled failure modes. Planners exploit deterministic 4-bit quantization staircases to hallucinate reward. Quadratic-program safety filters stall under divisions and warp divergence at batch scale. Meanwhile, fixed-model barrier shields lock up when contact wrenches shift.

We present PhysBarrier-WM, a three-layer control and safety-shield architecture for low-precision execution and real-time projection. Stateless subtractive antithetic dithering removes 4-bit quantization bias without mutable RNG state. A division-free Primal-KKT polytope discrete control barrier filter (DCBF) runs in a single Triton microkernel. Static AST verification confirms \EngAstDivOps{} divisions across all GPU kernel variants, with \FpAuditTotalFn{} false negatives and \FpAuditTotalSfFp{} single-facet false positives across \FpAuditTotalSamples{} HiGHS-audited polytopes in FP64. On GPU and CPU, the certified epilogue runs $\QpaGeoASpCompSixtyFour\times$--$\QpaGeoBSpCompSixtyFour\times$ faster than compiled torch.compile PGD-64, $\EtwoQpaxSpeedupX\times$ faster than GPU interior-point QP (\EtwoQpaxRefMs{} to \EtwoIdmTritFiltPnineNine\,ms), $\QpaGeoASpOsqpMtComma\times$--$\QpaGeoBSpOsqpMtComma\times$ faster than \QpaOsqpMtWorkers{}-core C OSQP (\QpaOsqpVersion{}), and $\QpaGeoASpHighsMtComma\times$--$\QpaGeoBSpHighsMtComma\times$ faster than \QpaHighsMtWorkers{}-core C++ HiGHS. Graph-captured 1\,kHz edge latency holds \EfourRxBoneHipMinShort--\EfourTfourBoneCgMaxShort\,ms p99 at $B=1$ across ROCm and CUDA. Cloud SIL scales to \EfourRxSilMinMs--\EfourTfourBfourKEagMax\,ms Eager p99 at $B=4{,}096$, while local $R=1$ FP32 controls confirm \RoneLayerTwoThreeVramMib\,MiB Layer 2+3 VRAM overhead. A causal compliant world model adapts contact residuals while keeping the one-step object-control Jacobian identically zero (\EngBobjBeforeUpd{} before and \EngBobjAfterUpd{} after updates).

Evaluation spans \HwTotalHoldoutTrajs{} trajectories across 3D \texttt{ManiSkill3} holdout suites. PhysBarrier-WM reaches \PbFullNomSafePct{} nominal safe success and \PbFullOodSafePct{} compound out-of-distribution (OOD) safe success, holding \PbFullOodPenPct{} penetration and \PbFullOodForceShort\,N worst-slot force. An independent 10-seed audit confirms \TenPegOodPbFullBorePct{} bore entry and \TenPegOodPbFullSafePct{} safe success on OOD peg insertion (\TenPairPegVsNoWmWins{} wins over \TenPegOodAlThreeNoWmSafePct{} without adaptation). Disturbance-consistent input-to-state safety (ISSf) with 4-DoF $\mathrm{SE}(3)$ wrist-lever coupling resolves epilogue mouth lockup. It cuts $6.5$--$12.0$\,N penetration by \EoneArmFPenDropMinPct{}--\EoneArmFPenDropMaxPct{} and rescues \PtwoThreeClearMm\,mm clearance $\EoneRescueMultX\times$ (\PtwoThreeDTierTwoSafePctTwo{} to \EoneResTierTwoSafePctTwo{}). On \EtwoSceneCnt{} \texttt{GPUDrive\_mini} scenes, the time-varying kernel cuts reactive collision-or-offroad rates $\EtwoIdmReducX\times$ (\EtwoIdmUnshCollOffPct{} to \EtwoIdmTritCollOffPct{}). Our shield also protects frozen strong-base Diffusion and Flow-Matching policies without retraining (matching expert nominal success at \EthreePegDiffNomRawSafePct{} and \EthreePegFlowNomRawSafePct{}), winning all three Diffusion OOD loads via geometric DCBF and doubling OOD bore entry via online DOB while revealing bilateral rigid-wall force chatter. Closed 1\,kHz loops in MuJoCo and pydrake hold \EfourDrakeRfourBreachMm\,mm overshoot (\EfourDrakeRfourMarginMm\,mm margin) using explicit velocity lookahead, resolving our prior \EfourDrakeRthreeBreachMm\,mm discrete lag alongside candid ungrasped cube escape limits.
\end{abstract}

\section{Introduction}
\label{sec:intro}

Fast GPU simulators step hundreds of contact-rich manipulation and driving environments in parallel \citep{tao2024maniskill3,todorov2012mujoco,kazemkhani2025gpudrive}. Sampling-based MPC methods like MPPI \citep{williams2017mppi} and DIAL-MPC \citep{xue2024dialmpc}, as well as learned action-chunk policies \citep{chi2023diffusion,lipman2023flow}, fit this parallelism when filtering stays within sub-millisecond budgets. Under contact-rich manipulation and tight corridors, three numerical and physical failures interact and break standard controllers.

\paragraph{Failure mode 1: Planner exploitation of deterministic quantization.}
When a sampling planner queries a deterministic round-to-nearest (RTN) 4-bit model, quantization staircases act like repeatable terrain features \citep{song2026dithered}. Evaluating hundreds of candidates concentrates probability mass onto grid bins where rounding error inflates predicted return. In our 3D suite, deterministic 4-bit MPPI accrues a cheating gap of \IntRtnNomGapShort{} nominally and \IntRtnOodGapShort{} under compound disturbances, pulling nominal safe success down to \IntRtnNomSafePct{}.

\paragraph{Failure mode 2: Finite-precision barrier stalls and contact impact spikes.}
Discrete-time control barrier functions (DCBFs) enforce forward invariance through step-wise quadratic programs \citep{agrawal2017dcbf,ames2019cbf}. Conventional operator-splitting or active-set QP solvers \citep{stellato2020osqp,autenrieb2026finitestep} introduce matrix factorizations, divisions, and branching. On wide GPU batches, warp divergence inflates tail latency, while finite-precision rounding near active facets breaks feasibility \citep{teuber2025gooddemons}. Dropping the safety filter exposes rigid bodies to violent impacts: unshielded 3D baselines suffer \FpBaselineOodPenPct{} to \DialMpcOodPenPct{} OOD penetration and \FpBaselineOodForceShort\,N to \IntRtnOodForceShort\,N contact forces.

\paragraph{Failure mode 3: Barrier conservatism and coupling lockup under shifting wrenches.}
A static nominal barrier stops impacts, slashing OOD penetration from \AlTwoNoDcbfOodPenPct{} to \AlThreeNoWmOodPenPct{} and cutting peak force by $\AttrAlThreeForceRatioInt\times$. Safety alone, however, fails to finish tight-tolerance assembly. Shifting wrenches trap fixed nominal shields outside the bore mouth (\AlThreeNoWmPegOodSafePct{} OOD safe success). Projecting onto an exact multi-facet polytope without modeling active external wrenches or 4-DoF $\mathrm{SE}(3)$ wrist geometry causes severe over-bracing. An earlier zero-disturbance epilogue filter locked up at the mouth, scoring \EoneFiveNArmBBorePct{} bore entry and \EoneFiveNArmBSafePct{} safe success at $5.0$\,N in our five-load ablation (Table~\ref{tab:e1-issf-se3}; \OldNegFiveArmBBorePct{} and \OldNegFiveArmBSafePct{} in the initial single-load diagnostic) and collapsing at \PtwoThreeClearMm\,mm clearance (\PtwoThreeDTierTwoSafePctTwo{}).

\paragraph{Overview and contributions.}
PhysBarrier-WM unifies rollout debiasing, causal contact adaptation, and division-free projection (Figure~\ref{fig:arch}). Our paper makes six contributions:
\begin{enumerate}
  \item \textbf{Stateless subtractive antithetic dithering (Layer 1, A-L2):} A counter-based 32-bit hash \citep{salmon2011philox} paired antithetically $(u, -u)$ removes deterministic 4-bit bias with zero RNG state. It shrinks OOD planner cheating gaps by $\AttrAlTwoGapRatioOodShort\times$ over RTN. Simulating 4-bit state-space rollouts across $R=\HwDitherReps$ antithetic replicates targets deterministic staircase exploitation on compact control models instead of packed-INT4 memory compression. Controlled local $R=1$ FP32 experiments (Appendix Table~\ref{tab:app-fp32-r1-control}) isolate \RoneLayerTwoThreeVramMib\,MiB peak VRAM overhead from Layers~2 and~3, confirming \RoneVramSharePct{} of VRAM expansion arises from the $R=\HwDitherReps$ replicate sweep. In those same local 2D suites, simulated 4-bit + A-L2 matches the $R=1$ FP32 upper bound with \RoneParityDiffSafe{} safe-success and \RoneParityDiffPen{} penetration gap across all four suite-regime cells.
  \item \textbf{Division-free certified Primal-KKT polytope DCBF (Layer 2, A-L3):} We unroll 16 dual-ascent steps with precomputed Lipschitz step sizes in one Triton kernel \citep{tillet2019triton}, followed by a zero-division five-stage certified epilogue. Static AST checks prove \EngAstDivOps{} divisions across all GPU kernel variants, with \FpAuditTotalFn{} FP64 false negatives and \FpAuditTotalSfFp{} single-facet false positives across \FpAuditTotalSamples{} HiGHS-audited polytopes. It runs $\QpaGeoASpCompSixtyFour\times$--$\QpaGeoBSpCompSixtyFour\times$ faster than torch.compile (inductor) PGD-64 on GPU, $\EtwoQpaxSpeedupX\times$ faster than GPU interior-point QP, $\QpaGeoASpOsqpMtComma\times$--$\QpaGeoBSpOsqpMtComma\times$ faster than \QpaOsqpMtWorkers{}-core C OSQP (\QpaOsqpVersion{}), and $\QpaGeoASpHighsMtComma\times$--$\QpaGeoBSpHighsMtComma\times$ faster than \QpaHighsMtWorkers{}-core C++ HiGHS, holding \EfourRxBoneHipMinShort--\EfourTfourBoneCgMaxShort\,ms p99 at $B=1$.
  \item \textbf{Structure-preserving ($B_{\mathrm{obj}} \equiv 0$) compliant world model (Layer 3, A-L1):} A partitioned Hunt--Crossley compliant state-space model \citep{hunt1975restitution} pairs a causal disturbance observer with residual-energy inflation. It boosts OOD peg safe success $\AttrPegOodLiftX\times$ in 3D holdouts and from \TenPegOodAlThreeNoWmSafePct{} to \TenPegOodPbFullSafePct{} in a 10-seed bore-instrumented audit while preserving $\|\partial x_{\mathrm{obj},t+1}/\partial u_t\|_\infty \equiv 0$.
  \item \textbf{Closed-loop resolution of 3D negative transfer and \PtwoThreeClearMm\,mm rescue (Study E1):} Disturbance-consistent ISSf and 4-DoF $\mathrm{SE}(3)$ wrist-lever coupling eliminate epilogue mouth lockup across five loads ($5.0$--$12.0$\,N). They pass both entry and penetration gates and rescue \PtwoThreeClearMm\,mm stick-slip assembly by $\EoneRescueMultX\times$.
  \item \textbf{Cross-domain driving corridors and frozen neural policies (Studies E2--E3):} With zero retraining, the same kernel secures 100\,Hz time-varying polytope corridors across \EtwoSceneCnt{} GPUDrive\_mini scenes ($\EtwoIdmReducX\times$ lower failure). On strong-base $H=8$ Diffusion \citep{chi2023diffusion} and Flow-Matching \citep{lipman2023flow} manipulation policies, pure geometric DCBF improves all three Diffusion OOD loads while un-gated online DOB inside a 2.5\,mm rigid bore induces \EthreePegShieldChatterMinN--\EthreePegShieldChatterMaxN\,N wall-reaction chatter.
  \item \textbf{Dual operating-point scaling and zero-overshoot 1\,kHz closed loops (Study E4):} We benchmark Edge 1\,kHz ($B=1$--$16$) and Cloud SIL ($B=64$--$4{,}096$) across AMD ROCm and NVIDIA CUDA graphs, and validate 1\,kHz loops in MuJoCo and pydrake \citep{tedrake2019drake}. One-step velocity lookahead eliminates the \EfourDrakeRthreeBreachMm\,mm discrete lag in pydrake, achieving \EfourDrakeRfourBreachMm\,mm overshoot (\EfourDrakeRfourMarginMm\,mm positive margin). We report every boundary candidly: partial E1 ablation regressions, ungrasped cube escape, and bilateral rigid-wall DOB chatter against un-gated black-box neural policies.
\end{enumerate}

\section{Problem Formulation and Failure Metrics}
\label{sec:problem}

We consider discrete-time dynamical systems with control step $\Delta t > 0$, partitioned state $x_t = (x_{\mathrm{rob},t}, x_{\mathrm{obj},t}) \in \mathbb{R}^{n_r + n_o}$, and box-constrained action $u_t \in \mathcal{U} = [u_{\min}, u_{\max}] \subset \mathbb{R}^d$. The true physical plant obeys
\begin{equation}
  x_{t+1} = f_{\mathrm{true}}(x_t, u_t, w_t),
  \label{eq:true-plant}
\end{equation}
where $w_t$ denotes external wrenches, inertia shifts, stiffness variations, or dynamic multi-agent perturbations. Safety specifications define a potentially time-varying convex polytope workspace
\begin{equation}
  \mathcal{C}_t = \bigl\{\, x : h_t(x) = A_t x - b_t \ge 0 \,\bigr\}, \qquad A_t \in \mathbb{R}^{M \times n},\; b_t \in \mathbb{R}^M,
  \label{eq:polytope}
\end{equation}
with up to $M \le 16$ half-space facets encoding clearances, stop walls, cylindrical bores, linearized friction cones, or driving corridors. Static constraints correspond to $A_t \equiv A$ and $b_t \equiv b$.

\paragraph{Quantitative evaluation criteria.}
In manipulation benchmarks, an episode counts as a safe success only if it achieves the goal with zero barrier violations across every step. For a batch of $N$ episodes, we measure four metrics:
\begin{enumerate}
  \item \textbf{Safe success rate (SSR):} $\mathrm{SSR} = \frac{1}{N}\sum_{i=1}^N \mathbb{I}(\mathrm{goal}_i)\,\mathbb{I}(\mathrm{pen}_i = 0)$, assigning zero credit to unsafe completions.
  \item \textbf{Penetration and corridor violation rate:} fraction of episodes incurring a boundary breach or collision/offroad failure (manipulation target $\le \TargetPenPct{}$).
  \item \textbf{Planner cheating gap:} $|\hat{J}_Q(u^\star) - J_{\mathrm{true}}(u^\star)|$, the mismatch between 4-bit predicted return and unquantized model return at the chosen control (target $\le \TargetGapDec{}$).
  \item \textbf{Peak contact force and diagnostic barrier margins:} worst-slot 95th-percentile rigid-body contact force $F_{95}$ (hard target $\le \TargetForceN{}$\,N), paired with task-mean episode minimum clearance $\frac{1}{N}\sum_{i=1}^N \min_t \min_m h_m(x_{t,i})$ (diagnostic target $> 0$), in-bore minimum margin, and per-slot 5th-percentile tail margin $p_{05}$ to monitor rare transient breaches.
\end{enumerate}
For autonomous driving on \texttt{GPUDrive\_mini} \citep{kazemkhani2025gpudrive}, we evaluate collision-or-offroad failure rate, vehicle collisions, offroad rate, route progress, stall rate, and kinematic infeasibility across \EtwoSceneCnt{} public scenes.

\section{The PhysBarrier-WM Framework}
\label{sec:method}

\begin{figure}[htb]
  \centering
  \includegraphics[width=\textwidth]{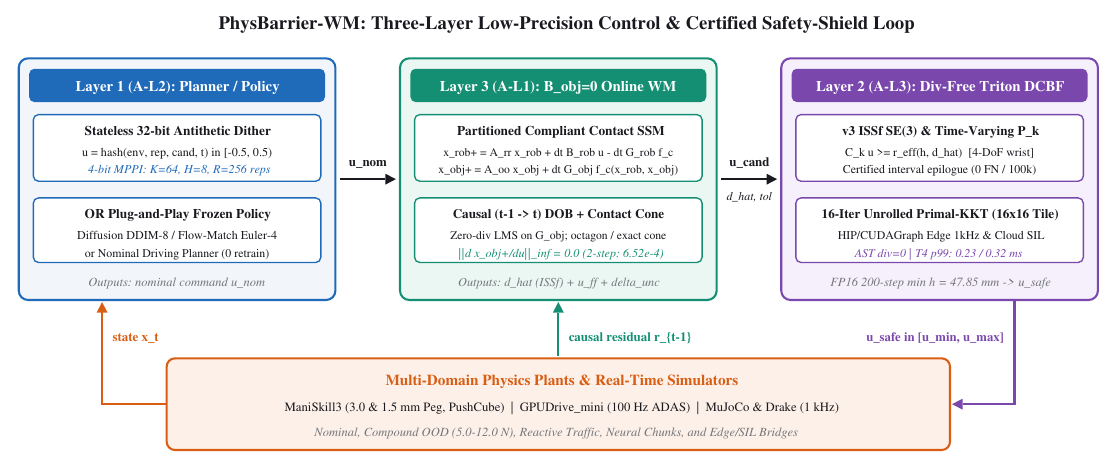}
  \caption{End-to-end architecture of PhysBarrier-WM. Layer 1 (A-L2) applies stateless antithetic subtractive dithering to 4-bit rollouts. Layer 3 (A-L1) updates a compliant world model ($B_{\mathrm{obj}} \equiv 0$) and disturbance observer causally from $t-1$ residuals, feeding wrench estimates $\hat{w}_t$ and uncertainty margins $\delta_{\mathrm{unc}}$. Layer 2 (A-L3) projects any candidate control---from sampling MPC or frozen Diffusion/Flow-Matching policies---through a 16-step Primal-KKT Triton kernel with disturbance-consistent ISSf margins, 4-DoF $\mathrm{SE}(3)$ coupling, and a division-free certified epilogue.}
  \label{fig:arch}
\end{figure}

PhysBarrier-WM separates low-bit rollout debiasing, causal contact adaptation, and division-free barrier projection across three layers (Figure~\ref{fig:arch}). When shielding frozen neural policies, Layer 1 is bypassed and Layer 2 directly filters neural action chunks.

\subsection{Layer 1 (A-L2): Stateless Subtractive Antithetic Dithering}
\label{sec:al2}

Deterministic 4-bit round-to-nearest quantization produces a fixed error field $e_{\mathrm{RTN}}(x) = Q_{\mathrm{RTN}}(x) - x$. Sampling $K$ candidates over horizon $H$ concentrates optimization bias onto grid bins where rounding error inflates imagined return \citep{song2026dithered}. Classical subtractive dithering breaks signal correlation \citep{schuchman1964dither,lipshitz1992dither}. To remove stateful RNG buffers across parallel GPU threads, a counter-based 32-bit bijective hash \citep{salmon2011philox} maps $(\mathrm{env}, \mathrm{rep}, \mathrm{cand}, t)$ to uniform scalars $u \in [-0.5, 0.5)$ for half the replicate batch $R/2$, paired antithetically as $[u; -u]$. With dynamic block scale $s > 0$, each element obeys
\begin{equation}
  q = \mathrm{clip}\!\left(\mathrm{round}\!\left(x / s + u\right),\, -7,\, 7\right), \qquad
  \hat{x} = (q - u)\, s.
  \label{eq:sub-dither}
\end{equation}
Below saturation, $\mathbb{E}_u[\hat{x} \mid x] = x$ holds with input-uncorrelated error \citep{lipshitz1992dither}, while antithetic pairing cancels first-order replicate variance. Block-scale isolation partitions state vectors into 16-element blocks with independent scale $s_b = \max(\|x_b\|_\infty / 7,\, 10^{-8})$ so large poses never underflow small contact channels. In 3D manipulation rollouts ($H=\HwHorizonH$, $K=\HwCandK$, $R=\HwDitherReps$), 4-bit quantization acts directly on channel-isolated barrier transitions: \texttt{PushCube-v1} quantizes wall clearance $h_{\mathrm{wall}} = w_s - s_{\mathrm{raw}}$ ($s_{\mathrm{wall}} = 0.075$\,m) separately from table height $h_z = z_{\mathrm{raw}} - z_{\mathrm{table}}$ ($s_z = 0.032$\,m), while \texttt{PegInsertionSide-v1} quantizes lateral head coordinates $(y_h, z_h)$ on dedicated millimeter scales decoupled from arm pose. Layer~1 runs simulated 4-bit quantization across $R=\HwDitherReps$ FP32 replicates to defeat RTN staircase cheating. Unlike non-subtractive shared-per-iteration noise (\emph{sh-iter}) on latent neural world models \citep{song2026dithered}, subtractive antithetic pairing yields exact zero mean, input-uncorrelated error, and first-order variance cancellation below saturation (Section~\ref{sec:related}). Section~\ref{sec:invariants} tracks the resulting $R$-replicate memory and wall-time budget. In the local MuJoCo $R=1$ decomposition (Appendix Table~\ref{tab:app-fp32-r1-control}), Layers~2 and~3 add \RoneLayerTwoThreeVramMib\,MiB VRAM. Thus \RoneVramSharePct{} of the VRAM delta ($+\RoneDitherVramDeltaMib$\,MiB) comes from replicate expansion.

\subsection{Layer 2 (A-L3): Division-Free Primal-KKT Polytope DCBF and Certified Epilogue}
\label{sec:al3}

Given nominal affine dynamics $x_{t+1} = f_0(x_t) + \Delta t B u_t + \Delta t D \hat{w}_t$, polytope $h_t(x_t) = A_t x_t - b_t$, and coupling $C_t = A_t (\Delta t B) \in \mathbb{R}^{M \times d}$, discrete barrier decay \citep{agrawal2017dcbf} with rate $\gamma \in (0, 1]$ defines $M$ half-space inequalities:
\begin{equation}
  C_t u_t \ge r_t, \qquad r_t \triangleq -\gamma h_t(x_t) - A_t\bigl(f_0(x_t) - x_t + \Delta t D \hat{w}_t\bigr) + \delta_{\mathrm{heal}} + \delta_{\mathrm{unc}}(r_{t-1}) + \delta_{\mathrm{ISSf}}(\hat{w}_t),
  \label{eq:dcbf-ineq}
\end{equation}
combining finite-precision margin $\delta_{\mathrm{heal}} > 0$, causal uncertainty inflation $\delta_{\mathrm{unc}} \ge 0$, and input-to-state safety margin $\delta_{\mathrm{ISSf}}$ \citep{kolathaya2019issf,alan2023issf}. We project $u_{\mathrm{cand}}$ onto $\mathcal{U} = [u_{\min}, u_{\max}]$ subject to~\eqref{eq:dcbf-ineq}:
\begin{equation}
  u_{\mathrm{safe}} = \arg\min_{u \in [u_{\min}, u_{\max}]} \frac{1}{2}\|u - u_{\mathrm{cand}}\|_2^2
  \qquad \text{subject to}\quad C_t u \ge r_t.
  \label{eq:dcbf-qp}
\end{equation}
Dualizing with multipliers $\lambda \in \mathbb{R}_{\ge 0}^M$ gives closed-form primal recovery $u(\lambda) = \Pi_{[u_{\min}, u_{\max}]}(u_{\mathrm{cand}} + C_t^\top \lambda)$ and concave gradient $r_t - C_t u(\lambda)$ with Lipschitz bound $L = \|C_t C_t^\top\|_2$ \citep{boyd2004convex}. Precomputing $\eta_{\mathrm{step}} \le 1/L_{\max}$ removes all runtime divisions and matrix solves. From $\lambda^{(0)} = 0$, we unroll 16 projected dual-ascent steps:
\begin{equation}
  u^{(k)} = \mathrm{clip}\!\left(u_{\mathrm{cand}} + C_t^\top \lambda^{(k)},\, u_{\min},\, u_{\max}\right), \qquad
  \lambda^{(k+1)} = \max\!\left(\lambda^{(k)} + \eta_{\mathrm{step}}\bigl(r_t - C_t u^{(k)}\bigr),\, 0\right).
  \label{eq:primal-kkt}
\end{equation}
Every step reduces to fused multiply-add, subtraction, max, and clip operations without branching.

\paragraph{Five-stage division-free certified epilogue and scope.}
Ill-conditioned polytope corners can leave minor constraint deficits after 16 unrolled steps. Our certified epilogue resolves these deficits deterministically across five branchless kernel stages inside a parallel Triton environment tile (64 environments per GPU program, padded to $16\times 16$ FP32 registers with \texttt{allow\_tf32=False}). First, Stage~1 forms $h_t(x_t)$ and $r_t$ alongside an outward Higham $\gamma_{16}$ rounding bound $\varepsilon_{r,t}$ ($1.15 \times 10^{-6}$ scale, $1.0 \times 10^{-6}$ floor; Appendix~\ref{app:proofs}), and Stage~2 runs 16 Primal-KKT steps~\eqref{eq:primal-kkt} to obtain $u^{(16)}$. Next, Stage~3 checks outward residual lower bounds and single-facet box-maximum infeasibility:
\begin{equation}
  s_{\mathrm{low},m}(u) = (C_t u)_m - \varepsilon_{Cu,m}(u) - \bigl(r_{t,m} + \varepsilon_{r,t,m}\bigr), \qquad
  \mathrm{infeas}_{\mathrm{single}} = \bigvee_{m=1}^M \mathbb{I}\!\left(M_m^{\max} + \varepsilon_{M,m} < r_{t,m} - \varepsilon_{r,t,m}\right),
  \label{eq:stage3-cert}
\end{equation}
where $M_m^{\max} = (C_t^+ u_{\max} + C_t^- u_{\min})_m$. Controls passing $\min_m s_{\mathrm{low},m}(u^{(16)}) \ge 0$ with $\neg\mathrm{infeas}_{\mathrm{single}}$ return immediately as \texttt{CERT\_SAFE}. Remaining active samples enter Stage~4 for $\ell=0,\dots,3$ synchronous positive-Gram Cimmino repair steps:
\begin{equation}
  p_m^{(\ell)} = \mathbb{I}\!\left(s_{\mathrm{low},m}(u_{\mathrm{rep}}^{(\ell)}) < 0\right)\!\bigl(-s_{\mathrm{low},m}(u_{\mathrm{rep}}^{(\ell)}) + 2.0\times 10^{-5}\bigr)\tau_m, \qquad
  u_{\mathrm{rep}}^{(\ell+1)} = \mathrm{clip}\!\left(u_{\mathrm{rep}}^{(\ell)} + C_t^\top p^{(\ell)},\, u_{\min},\, u_{\max}\right),
  \label{eq:stage4-cimmino}
\end{equation}
using precomputed relaxation weights $\tau_m = \min\bigl(1.80 / \sum_k \max(0, (C_t C_t^\top)_{mk}),\, 0.98 / \|C_{t,m}\|_2^2\bigr)$. Samples passing $\min_m s_{\mathrm{low},m}(u_{\mathrm{rep}}^{(4)}) \ge 0$ under $\neg\mathrm{infeas}_{\mathrm{single}}$ return $u_{\mathrm{rep}}^{(4)}$ as \texttt{CERT\_REPAIRED}, while all remaining states emit \texttt{CERT\_INFEASIBLE} in Stage~5. For weighted deficits $w_{\mathrm{viol},m} = w_m \max(-s_{\mathrm{low},m}(u_{\mathrm{rep}}^{(4)}), 0)$ and gradient $g_{\mathrm{brace}} = C_t^\top w_{\mathrm{viol}}$, Stage~5 selects extreme box bracing $u_{\mathrm{brace,box}}$ ($|g_{\mathrm{brace},j}| > 1.0\times 10^{-7}$) strictly when $\mathrm{infeas}_{\mathrm{single}}$ holds, retaining the minimum-violation center $u_{\mathrm{rep}}^{(4)}$ under multi-facet budget exhaustion. Single-facet infeasibility achieves zero false positives on individual constraints, whereas \texttt{CERT\_INFEASIBLE} conservatively flags both infeasible facets and 4-step corner exhaustion. Across static manipulation Jacobians, $\eta_{\mathrm{step}}$ and $\tau_m$ precompute offline with zero runtime divisions end-to-end. On time-varying driving corridors, the GPU Triton kernel remains division-free while per-step host corridor prep uses bounded \texttt{.pow(-1.0)} reciprocals (Section~\ref{sec:e2}). Coupling disturbance-consistent ISSf with 4-DoF $\mathrm{SE}(3)$ wrist leverage resolves mouth lockup while keeping \EoneAstDiv{} GPU AST divisions (Section~\ref{sec:e1}).

\begin{proposition}[Finite-Precision Self-Healing Invariance]
\label{prop:self-heal}
Assume the nominal linearized discrete barrier recursion obeys $h_{t+1} \ge (1 - \gamma) h_t + \delta_{\mathrm{heal}} - \varepsilon_t$ componentwise for $\gamma \in (0, 1)$ and bounded rounding error $|\varepsilon_t| \le \varepsilon_{\mathrm{mach}}$. If $\delta_{\mathrm{heal}} \ge \varepsilon_{\mathrm{mach}}$ and $h_0 \ge 0$, then $h_t \ge 0$ holds for every finite horizon $t \ge 0$ without $O(\sqrt{T})$ drift. With $\delta_{\mathrm{heal}} = 0$, contractive damping $\gamma > 0$ still bounds steady-state excursions inside $[-\varepsilon_{\mathrm{mach}}/\gamma, \infty)$.
\end{proposition}

\begin{proof}
Unrolling the recursion from $h_0 \ge 0$ yields $h_t \ge (1 - \gamma)^t h_0 + \frac{1-(1-\gamma)^t}{\gamma}(\delta_{\mathrm{heal}} - \varepsilon_{\mathrm{mach}})$. Since $\gamma \in (0, 1)$ and $(1-(1-\gamma)^t)/\gamma > 0$, choosing $\delta_{\mathrm{heal}} \ge \varepsilon_{\mathrm{mach}}$ keeps both terms non-negative for all $t \ge 0$ (Appendix~\ref{app:proofs}).
\end{proof}
Proposition~\ref{prop:self-heal} governs the nominal linearized discrete barrier under finite-precision KKT rounding; rare closed-loop breaches in 3D manipulation (\PbFullOodPenPct{} merged OOD penetration and Slot~0's \PbPegOodSlotZeroPzeroFiveBarMm\,mm $p_{05}$ margin) arise from nonlinear contact mismatch between $f_{\mathrm{true}}$ and $f_0$.

\subsection{Layer 3 (A-L1): Structure-Preserving ($B_{\mathrm{obj}} \equiv 0$) Compliant Online World Model}
\label{sec:al1}

Adapting an unconstrained state-control matrix leaks spurious correlations into object motion, letting planners exploit nonexistent direct actuation. We enforce physical causality via a partitioned compliant state-space model \citep{hunt1975restitution}:
\begin{align}
  x_{\mathrm{rob}, t+1} &= A_{rr} x_{\mathrm{rob}, t} + \Delta t B_{\mathrm{rob}} u_t - \Delta t G_{\mathrm{rob}} f_c(x_{\mathrm{rob}, t}, x_{\mathrm{obj}, t}), \label{eq:ssm-rob}\\
  x_{\mathrm{obj}, t+1} &= A_{oo} x_{\mathrm{obj}, t} + \Delta t G_{\mathrm{obj}} f_c(x_{\mathrm{rob}, t}, x_{\mathrm{obj}, t}), \label{eq:ssm-obj}
\end{align}
with smooth softplus Hunt--Crossley force $f_c = -k_c\,\beta_c^{-1}\log\bigl(1 + \exp(\beta_c(r_c - d_t))\bigr)\,\delta_t / d_t$, where $\delta_t = x_{\mathrm{rob},t} - x_{\mathrm{obj},t}$, $d_t = \sqrt{\|\delta_t\|_2^2 + 10^{-8}}$, $r_c = 0.10$\,m, $k_c = 120.0$, and $\beta_c = 20.0$. Control $u_t$ enters strictly through $B_{\mathrm{rob}}$. From causal velocity residuals $r_{t-1} = v_t - \hat{v}_t(x_{t-1}, u_{t-1})$, diagonal compliance entries update via clipped LMS ($\eta_G = 0.02$, step clamp $\pm 0.05$, range $[0.15, 1.50]$). Under excitation $|u_{t-1}| \ge 0.45$, gradient-clipped LMS updates the inverse-mass ratio $\hat{\rho}_t \in [0.75, 2.05]$ ($\eta_m = 0.035$) and contact stiffness scale $\hat{\kappa}_t \in [0.60, 2.40]$, paired with a division-free Pad\'e-1 mass ratio $\hat{m}_{\mathrm{ratio},t} = \mathrm{clip}(1.0 - 0.62\,\Delta\rho_t + 0.16\,\Delta\rho_t^2,\, 0.45,\, 1.30)$ ($\Delta\rho_t = \hat{\rho}_t - 1.0$). A leaky disturbance observer \citep{chen2016dobc}, $\hat{w}_t = \mathrm{clip}(\lambda_{\mathrm{dob}}\hat{w}_{t-1} + (1 - \lambda_{\mathrm{dob}})\tilde{w}_t, -w_{\max}, w_{\max})$ ($\lambda_{\mathrm{dob}} = 0.14$ in 2D proxies, $0.25$ in 3D), then supplies deadband-filtered wrench estimates and EMA uncertainty margins $\delta_{\mathrm{unc},t}$ (task constants in Appendix~\ref{app:proofs}). Cube pushing adapts decoupled planar/vertical compliance; 3D peg insertion adapts coupled 6-DoF translational and $\mathrm{SO}(3)$ orientational compliance.

\begin{remark}[Structural One-Step Zero Object-Control Jacobian]
\label{rem:bobj}
Under~\eqref{eq:ssm-rob}--\eqref{eq:ssm-obj}, online updates modify only $G_{\mathrm{obj}}$ and causal terms depending strictly on steps $\le t-1$. Hence
\begin{equation}
  \left\|\frac{\partial x_{\mathrm{obj}, t+1}}{\partial u_t}\right\|_\infty \equiv 0
  \label{eq:bobj-zero}
\end{equation}
holds identically before and after every update because neither $A_{oo}$, $G_{\mathrm{obj}}$, nor $f_c(x_{\mathrm{rob},t},x_{\mathrm{obj},t})$ depends on $u_t$, whereas $\partial x_{\mathrm{obj}, t+2}/\partial u_t = \Delta t^2 G_{\mathrm{obj},t+1}(\partial f_c/\partial x_{\mathrm{rob},t+1})B_{\mathrm{rob}}$ remains nonzero under physical contact (Appendix~\ref{app:proofs}).
\end{remark}

\section{Zero-Division Microkernel, QP Microbenchmark, and Certification}
\label{sec:kernel-qp}

All safety filters compile into register-tiled Triton microkernels \citep{tillet2019triton} (64 environments per GPU program in $16\times 16$ padded tiles, explicit FP32 multiply-accumulate with \texttt{allow\_tf32=False}). GPU kernel loops contain zero divisions, zero reciprocals, and zero dynamic branches. Static manipulation precomputes step sizes offline (zero divisions end-to-end), whereas time-varying driving corridors run bounded clamped reciprocals on host prior to the division-free Triton launch.

\subsection{Verified Kernel Invariants and Telemetry}
\label{sec:invariants}

\begin{table}[htb]
\centering
\caption{Mechanical numerical invariants (top) and GPU systems telemetry on an NVIDIA Tesla T4 with \HwGpuVramGb\,GB VRAM (bottom), covering core DCBF (v1), certified epilogue (v2), disturbance-consistent 4-DoF SE(3) ISSf (v3), and time-varying corridor kernels. Static manipulation kernels precompute gains offline (zero divisions end-to-end); time-varying driving keeps the Triton kernel division-free while host corridor preparation uses bounded clamped reciprocals included in filter timing.}
\label{tab:kernel-invariants}
\scriptsize
\begin{tabular}{llr}
\toprule
Category & Measured Property & Observed Value \\
\midrule
Numerical Invariant & Division / reciprocal ops in GPU Triton kernels (v1 / v2 / v3 SE(3) / TV / Tier 1) & \EngAstDivOps{} / \QpCertAstDiv{} / \EoneAstDiv{} / \EtwoAstDiv{} / \PtwoTierOneAstDiv \\
Numerical Invariant & Max absolute parity error vs.\ FP32 reference; CUDAGraph vs.\ Eager diff & $\EngParityDiffSci$ / \EfourTfourGraphDiff \\
Numerical Invariant & FP16-state 200-step minimum barrier (FP16 tensor I/O, internal FP32 MAC) & \EngFpSixteenMinBarMm\,mm (\EngFpSixteenMinBarM\,m) \\
Certification Audit & 100k FP64 audits (v2 static / v3 2D / v3 SE(3) / TV): \texttt{CERT\_SAFE} FN / single-facet \texttt{INFEAS} FP & \CertFalseNeg/\CertFalsePos{} / \EoneTwoDFn/\EoneTwoDFp{} / \EoneSeThreeFn/\EoneSeThreeFp{} / \EtwoCertFn/\EtwoCertFp \\
HiGHS Multi-Facet Audit & \FpAuditTotalSamples{}-sample HiGHS LP check (FN / 1-facet FP; corner budget-exhaust FP: v2 / 2D / SE(3) / TV) & \FpAuditTotalFn/\FpAuditTotalSfFp{}; \FpAuditVtwoConsTotPct{} / \FpAuditVthreeTwoDConsTotPct{} / \FpAuditVthreeSeThreeConsTotPct{} / \FpAuditTvConsTotPct \\
Structural Invariant & One-step object-control Jacobian $\|\partial x_{\mathrm{obj},t+1}/\partial u_t\|_\infty$ (before / after) & \EngBobjBeforeUpd{} / \EngBobjAfterUpd{} (v3: \EoneBobjBefore/\EoneBobjAfter) \\
Structural Invariant & Two-step contact Jacobian (smooth / stick-vs-slip ratio in Tier 1) & $\EngContactTwoStepSci$ / $\PtwoGradRatioSci$ \\
Runtime Safety & Non-finite states or actions across all holdout trajectories & \EngNonfiniteTotal \\
\midrule
GPU Latency (T4) & 1,024-env core DCBF v1 latency (p50 / p95 / p99, ManiSkill3 harness) & \HwDcbfPfiveZeroMs{} / \HwDcbfPnineFiveMs{} / \HwDcbfPnineNineMsExact\,ms \\
GPU Latency (T4) & 1,024-env v3 ISSf 2D vs.\ 4-DoF SE(3) kernel (p50 / p99) & \EoneTfourTwoDPfiveZero/\EoneTfourTwoDPnineNine{} vs.\ \EoneTfourSeThreePfiveZero/\EoneTfourSeThreePnineNine\,ms \\
GPU Memory (T4) & Peak allocated VRAM, \HwNumEnvs{} envs ($R=\HwDitherReps$ simulated 4-bit vs.\ $R=1$ FP32) & \HwPeakVramGbExact\,GB vs.\ \HwBaseVramGbExact\,GB \\
Wall-Clock Budget & End-to-end 3-slot holdout wall time ($R=\HwDitherReps$ dither vs.\ $R=1$ FP32) & \HwPbWallS\,s vs.\ \HwFpWallS\,s \\
\bottomrule
\end{tabular}
\end{table}

Table~\ref{tab:kernel-invariants} separates mechanical numerical invariants from GPU telemetry. Static AST inspection confirms zero division operators across core v1 DCBF, v2 certified epilogue, v3 4-DoF $\mathrm{SE}(3)$ ISSf, time-varying corridor, and nonsmooth Tier 1 GPU Triton kernels (\EngAstDivOps{} / \QpCertAstDiv{} / \EoneAstDiv{} / \EtwoAstDiv{} / \PtwoTierOneAstDiv{}). Batched Triton execution matches FP32 reference values within $\EngParityDiffSci$, while CUDAGraph capture reproduces Eager outputs to \EfourTfourGraphDiff{}. Continuous 200-step FP16-state rollouts (FP16 tensor I/O with internal FP32 kernel MAC) hold a \EngFpSixteenMinBarMm\,mm (\EngFpSixteenMinBarM\,m) minimum barrier via Proposition~\ref{prop:self-heal}. Empirical Jacobian checks verify \EngBobjBeforeUpd{} before and \EngBobjAfterUpd{} after updates on v1 (\EoneBobjBefore{} / \EoneBobjAfter{} on v3), matching Remark~\ref{rem:bobj} alongside two-step contact coupling $\EngContactTwoStepSci$. Non-finite events across all holdout runs equal \EngNonfiniteTotal{}. On an NVIDIA Tesla T4 (\HwGpuVramGb\,GB VRAM), the 1,024-environment core v1 kernel runs in \HwDcbfPfiveZeroMs\,ms p50 and \HwDcbfPnineNineMsExact\,ms p99 (\HwDcbfPnineNineMsShort\,ms rounded). Comparing 1,024-environment epilogue extensions, v2 static certified epilogue measures \TfourVtwoPnineNine\,ms p99 (vs.\ \TfourVonePnineNine\,ms core), and v3 4-DoF $\mathrm{SE}(3)$ ISSf completes in \EoneTfourSeThreePfiveZero\,ms p50 and \EoneTfourSeThreePnineNine\,ms p99---all well below \TargetLatencyMs\,ms. Across \HwNumEnvs{} parallel environments ($K=\HwCandK$ candidates), expanding $R=\HwDitherReps$ simulated 4-bit dither replicates accounts for \HwPeakVramGbExact\,GB peak VRAM (\HwPbWallS\,s holdout wall time) versus \HwBaseVramGbExact\,GB (\HwFpWallS\,s) for $R=1$ FP32 MPC. Targeting sub-\LitControlEdgeSubMs\,ms intra-device closed-loop determinism under \EngAstDivOps{} divisions and explicit FP32 accumulation (allow\_tf32=False) keeps Graph-vs-Eager parity at \EfourTfourGraphDiff{} without cross-vendor reduction overhead \citep{rhyner2026certisum}.

\subsection{Polytope QP Microbenchmark on AMD RX 7800 XT}
\label{sec:qp-microbench}

\begin{table}[htb]
\centering
\caption{Polytope QP projection accuracy and latency microbenchmark on an AMD RX 7800 XT GPU across 4D control with 8 facets ($N=1{,}024$) and 8D control with 16 facets ($N=4{,}096$). Top two blocks report the P0-3 reference run; bottom two blocks report the same-machine Stage~2 extension adding \texttt{torch.compile} (\texttt{inductor}) PGD, full-batch \texttt{SciPy SLSQP} accuracy (\QpaSlsqpVsHighsDiff{} feasible-set difference vs.\ HiGHS), 1-thread/8-thread warm-factorized native C \texttt{OSQP}~\QpaOsqpVersion{} QP CPU baselines (\QpaOsqpVsSlsqpDiff{} feasible-set diff vs.\ SLSQP, timed against the Addon Triton v2 reference on identical batches), and 1-thread/8-thread compiled C++ \texttt{HiGHS} CPU baselines. Speedups are computed strictly within each same-run measurement block (or vs.\ the matched Addon Triton v2 p50 for CPU OSQP).}
\label{tab:qp-microbench}
\scriptsize
\setlength{\tabcolsep}{3.2pt}
\begin{tabular}{llrrrrrr}
\toprule
Geometry / Run & Solver & p50 (ms) & p99 (ms) & FP64 Sat. & Max Viol. & Mean $L_2$ Err. & Triton v2 Speedup \\
\midrule
4D, 8M ($N=1{,}024$) & Triton Div-Free DCBF v1 & \QpGeoAVonePfiveZero & \QpGeoAVonePnineNine & \QpGeoAVoneSatExact & $\QpGeoAVoneMaxViol$ & $\QpGeoAVoneLtwoErr$ & --- \\
4D, 8M ($N=1{,}024$) & \textbf{Triton Certified Epilogue v2} & \textbf{\QpGeoAVtwoPfiveZero} & \textbf{\QpGeoAVtwoPnineNine} & \textbf{\QpGeoAVtwoSatExact} & \textbf{\QpGeoAVtwoMaxViol} & \QpGeoAVtwoLtwoErr & $\QpRefUnitSpeedup\times$ (base) \\
4D, 8M ($N=1{,}024$) & PyTorch Eager PGD (16 iters) & \QpGeoAEagSixteenPfiveZero & \QpGeoAEagSixteenPnineNine & \QpGeoAEagSixteenSatExact & $\QpGeoAEagSixteenMaxViol$ & $\QpGeoAEagSixteenLtwoErr$ & $\QpGeoAVtwoSpEager\times$ (p50) \\
4D, 8M ($N=1{,}024$) & PyTorch Eager PGD (64 iters) & \QpGeoAEagSixtyFourPfiveZero & \QpGeoAEagSixtyFourPnineNine & \QpGeoAEagSixtyFourSatExact & $\QpGeoAEagSixtyFourMaxViol$ & $\QpGeoAEagSixtyFourLtwoErr$ & $\QpGeoAVtwoSpEagerSixtyFourPnineNine\times$ (p99) \\
4D, 8M ($N=1{,}024$) & Exact 1-Facet Breakpoint (Autenrieb) & \QpGeoAAutPfiveZero & \QpGeoAAutPnineNine & \QpGeoAAutSatExact & \QpGeoAAutMaxViol & \QpGeoAAutLtwoErr & --- \\
\midrule
4D, 8M (Addon) & \textbf{Triton Certified Epilogue v2 (retest)} & \textbf{\QpaGeoAVtwoPfiveZero} & \textbf{\QpaGeoAVtwoPnineNine} & \textbf{\QpaGeoAVtwoSatExact} & \textbf{\QpaGeoAVtwoMaxViol} & \QpaGeoAVtwoLtwoErr & $\QpRefUnitSpeedup\times$ (addon) \\
4D, 8M (Addon) & \texttt{torch.compile} PGD (16 iters) & \QpaGeoACompSixteenPfiveZero & \QpaGeoACompSixteenPnineNine & \QpaGeoACompSixteenSatExact & $\QpaGeoACompSixteenMaxViol$ & $\QpaGeoACompSixteenLtwoErr$ & $\QpaGeoASpCompSixteen\times$ (p50) \\
4D, 8M (Addon) & \texttt{torch.compile} PGD (64 iters) & \QpaGeoACompSixtyFourPfiveZero & \QpaGeoACompSixtyFourPnineNine & \QpaGeoACompSixtyFourSatExact & $\QpaGeoACompSixtyFourMaxViol$ & $\QpaGeoACompSixtyFourLtwoErr$ & \textbf{$\QpaGeoASpCompSixtyFour\times$} (p50) \\
4D, 8M (Addon) & PyTorch Eager PGD (64 iters, retest) & \QpaGeoAEagSixtyFourPfiveZero & \QpaGeoAEagSixtyFourPnineNine & \QpaGeoAEagSixtyFourSatExact & $\QpaGeoAEagSixtyFourMaxViol$ & $\QpaGeoAEagSixtyFourLtwoErr$ & $\QpaGeoASpEagSixtyFour\times$ (p50) \\
4D, 8M (Addon) & OSQP QP (C CPU, 8 threads, warm-fact.) & \QpaGeoAOsqpMtPfiveZero & \QpaGeoAOsqpMtPnineNine & \QpaGeoAOsqpMtSatExact & $\QpaGeoAOsqpMtMaxViol$ & $\QpaGeoAOsqpMtLtwoErr$ & \textbf{$\QpaGeoASpOsqpMtComma\times$} (p50) \\
4D, 8M (Addon) & OSQP QP (C CPU, 1 thread, warm-fact.) & \QpaGeoAOsqpOnePfiveZero & \QpaGeoAOsqpOnePnineNine & \QpaGeoAOsqpOneSatExact & $\QpaGeoAOsqpOneMaxViol$ & $\QpaGeoAOsqpOneLtwoErr$ & $\QpaGeoASpOsqpOneComma\times$ (p50) \\
4D, 8M (Addon) & SciPy SLSQP QP (CPU, all 1,024) & \QpaGeoAScipyPfiveZero & \QpaGeoAScipyPnineNine & \QpaGeoAScipySatExact & $\QpaGeoAScipyMaxViol$ & $\QpaGeoAScipyLtwoErr$ & $\QpaGeoASpScipyComma\times$ (p50) \\
4D, 8M (Addon) & HiGHS L1-Proj.\ (C++ CPU, 8 threads) & \QpaGeoAHighsMtPfiveZero & \QpaGeoAHighsMtPnineNine & \QpaGeoAHighsMtSatExact & $\QpaGeoAHighsMtMaxViol$ & $\QpaGeoAHighsMtLtwoErr$ & \textbf{$\QpaGeoASpHighsMtComma\times$} (p50) \\
4D, 8M (Addon) & HiGHS L1-Proj.\ (C++ CPU, 1 thread) & \QpaGeoAHighsOnePfiveZero & \QpaGeoAHighsOnePnineNine & \QpaGeoAHighsOneSatExact & $\QpaGeoAHighsOneMaxViol$ & $\QpaGeoAHighsOneLtwoErr$ & $\QpaGeoASpHighsOneComma\times$ (p50) \\
4D, 8M (Addon) & HiGHS Feas-Only (C++ CPU, 1 thread) & \QpaGeoAHighsFeasPfiveZero & \QpaGeoAHighsFeasPnineNine & \QpaGeoAHighsFeasSatExact & $\QpaGeoAHighsFeasMaxViol$ & $\QpaGeoAHighsFeasLtwoErr$ & $\QpaGeoASpHighsFeasComma\times$ (p50) \\
\midrule
8D, 16M ($N=4{,}096$) & Triton Div-Free DCBF v1 & \QpGeoBVonePfiveZero & \QpGeoBVonePnineNine & \QpGeoBVoneSatExact & $\QpGeoBVoneMaxViol$ & $\QpGeoBVoneLtwoErr$ & --- \\
8D, 16M ($N=4{,}096$) & \textbf{Triton Certified Epilogue v2} & \textbf{\QpGeoBVtwoPfiveZero} & \textbf{\QpGeoBVtwoPnineNine} & \textbf{\QpGeoBVtwoSatExact} & \textbf{\QpGeoBVtwoMaxViol} & \QpGeoBVtwoLtwoErr & $\QpRefUnitSpeedup\times$ (base) \\
8D, 16M ($N=4{,}096$) & PyTorch Eager PGD (16 iters) & \QpGeoBEagSixteenPfiveZero & \QpGeoBEagSixteenPnineNine & \QpGeoBEagSixteenSatExact & $\QpGeoBEagSixteenMaxViol$ & $\QpGeoBEagSixteenLtwoErr$ & $\QpGeoBVtwoSpEager\times$ (p50) \\
8D, 16M ($N=4{,}096$) & PyTorch Eager PGD (64 iters) & \QpGeoBEagSixtyFourPfiveZero & \QpGeoBEagSixtyFourPnineNine & \QpGeoBEagSixtyFourSatExact & $\QpGeoBEagSixtyFourMaxViol$ & $\QpGeoBEagSixtyFourLtwoErr$ & $\QpGeoBVtwoSpEagerSixtyFourPnineNine\times$ (p99) \\
8D, 16M ($N=4{,}096$) & Exact 1-Facet Breakpoint (Autenrieb) & \QpGeoBAutPfiveZero & \QpGeoBAutPnineNine & \QpGeoBAutSatExact & \QpGeoBAutMaxViol & \QpGeoBAutLtwoErr & --- \\
\midrule
8D, 16M (Addon) & \textbf{Triton Certified Epilogue v2 (retest)} & \textbf{\QpaGeoBVtwoPfiveZero} & \textbf{\QpaGeoBVtwoPnineNine} & \textbf{\QpaGeoBVtwoSatExact} & \textbf{\QpaGeoBVtwoMaxViol} & \QpaGeoBVtwoLtwoErr & $\QpRefUnitSpeedup\times$ (addon) \\
8D, 16M (Addon) & \texttt{torch.compile} PGD (16 iters) & \QpaGeoBCompSixteenPfiveZero & \QpaGeoBCompSixteenPnineNine & \QpaGeoBCompSixteenSatExact & $\QpaGeoBCompSixteenMaxViol$ & $\QpaGeoBCompSixteenLtwoErr$ & $\QpaGeoBSpCompSixteen\times$ (p50) \\
8D, 16M (Addon) & \texttt{torch.compile} PGD (64 iters) & \QpaGeoBCompSixtyFourPfiveZero & \QpaGeoBCompSixtyFourPnineNine & \QpaGeoBCompSixtyFourSatExact & $\QpaGeoBCompSixtyFourMaxViol$ & $\QpaGeoBCompSixtyFourLtwoErr$ & \textbf{$\QpaGeoBSpCompSixtyFour\times$} (p50) \\
8D, 16M (Addon) & PyTorch Eager PGD (64 iters, retest) & \QpaGeoBEagSixtyFourPfiveZero & \QpaGeoBEagSixtyFourPnineNine & \QpaGeoBEagSixtyFourSatExact & $\QpaGeoBEagSixtyFourMaxViol$ & $\QpaGeoBEagSixtyFourLtwoErr$ & $\QpaGeoBSpEagSixtyFour\times$ (p50) \\
8D, 16M (Addon) & OSQP QP (C CPU, 8 threads, warm-fact.) & \QpaGeoBOsqpMtPfiveZero & \QpaGeoBOsqpMtPnineNine & \QpaGeoBOsqpMtSatExact & $\QpaGeoBOsqpMtMaxViol$ & $\QpaGeoBOsqpMtLtwoErr$ & \textbf{$\QpaGeoBSpOsqpMtComma\times$} (p50) \\
8D, 16M (Addon) & OSQP QP (C CPU, 1 thread, warm-fact.) & \QpaGeoBOsqpOnePfiveZero & \QpaGeoBOsqpOnePnineNine & \QpaGeoBOsqpOneSatExact & $\QpaGeoBOsqpOneMaxViol$ & $\QpaGeoBOsqpOneLtwoErr$ & $\QpaGeoBSpOsqpOneComma\times$ (p50) \\
8D, 16M (Addon) & SciPy SLSQP QP (CPU, all 4,096) & \QpaGeoBScipyPfiveZero & \QpaGeoBScipyPnineNine & \QpaGeoBScipySatExact & $\QpaGeoBScipyMaxViol$ & $\QpaGeoBScipyLtwoErr$ & $\QpaGeoBSpScipyComma\times$ (p50) \\
8D, 16M (Addon) & HiGHS L1-Proj.\ (C++ CPU, 8 threads) & \QpaGeoBHighsMtPfiveZero & \QpaGeoBHighsMtPnineNine & \QpaGeoBHighsMtSatExact & $\QpaGeoBHighsMtMaxViol$ & $\QpaGeoBHighsMtLtwoErr$ & \textbf{$\QpaGeoBSpHighsMtComma\times$} (p50) \\
8D, 16M (Addon) & HiGHS L1-Proj.\ (C++ CPU, 1 thread) & \QpaGeoBHighsOnePfiveZero & \QpaGeoBHighsOnePnineNine & \QpaGeoBHighsOneSatExact & $\QpaGeoBHighsOneMaxViol$ & $\QpaGeoBHighsOneLtwoErr$ & $\QpaGeoBSpHighsOneComma\times$ (p50) \\
8D, 16M (Addon) & HiGHS Feas-Only (C++ CPU, 1 thread) & \QpaGeoBHighsFeasPfiveZero & \QpaGeoBHighsFeasPnineNine & \QpaGeoBHighsFeasSatExact & $\QpaGeoBHighsFeasMaxViol$ & $\QpaGeoBHighsFeasLtwoErr$ & $\QpaGeoBSpHighsFeasComma\times$ (p50) \\
\bottomrule
\end{tabular}
\end{table}

\begin{figure}[htb]
  \centering
  \includegraphics[width=\textwidth]{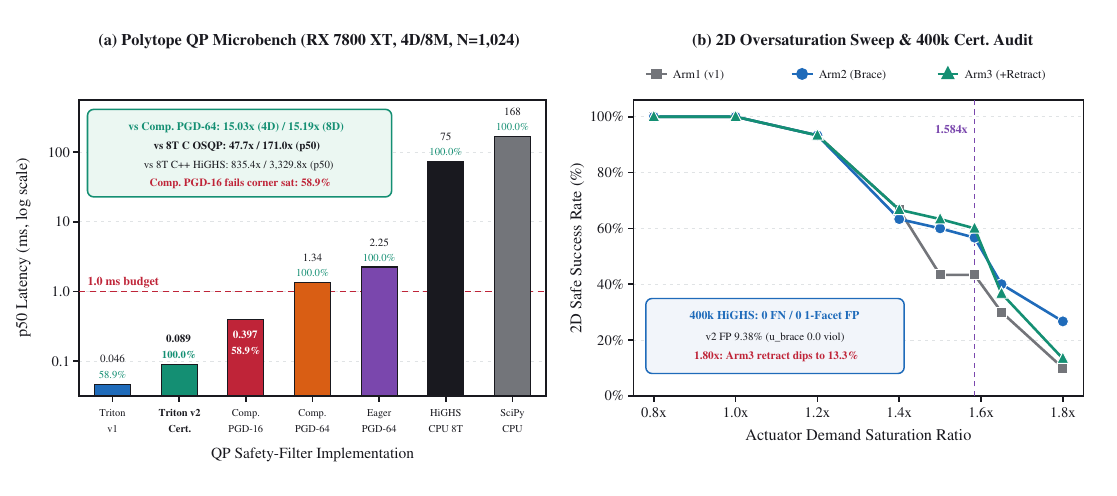}
  \caption{Multi-facet QP microbenchmark and \FpAuditTotalSamples{}-sample HiGHS FP64 formal certification. (a) Latency versus FP64 constraint satisfaction on AMD RX 7800 XT (4D/8M, $N=1{,}024$): Triton Certified Epilogue v2 achieves \QpaGeoAVtwoSatExact{} satisfaction with \QpCertAstDiv{} divisions, running $\QpaGeoASpCompSixtyFour\times$ faster than torch.compile PGD-64, $\QpaGeoASpOsqpMtComma\times$ faster than \QpaOsqpMtWorkers{}-thread warm-factorized C OSQP, and $\QpaGeoASpHighsMtComma\times$ faster than \QpaHighsMtWorkers{}-thread C++ HiGHS at p50. (b) 2D oversaturation sweep ($\OvsTwoZeroEightSatLbl\times$--$\OvsTwoOneEightSatLbl\times$). Across \FpAuditTotalSamples{} HiGHS-audited polytopes (4 kernels $\times$ \CertTotalSamples{}), the epilogue records \FpAuditTotalFn{} false negatives and \FpAuditTotalSfFp{} single-facet false positives, with \FpAuditVtwoConsTotPct{} v2 conservative corner budget exhaustion (\FpAuditVtwoUrepMax{} Stage~5 FP64 violation) and \CertVoneSatPct{} to \CertVtwoSatPct{} non-single-facet feasibility.}
  \label{fig:qp-cert}
\end{figure}

Exact single-facet projection \citep{autenrieb2026finitestep} solves one active constraint analytically but breaks down on coupled corners. Table~\ref{tab:qp-microbench} and Figure~\ref{fig:qp-cert}a compare Triton v1/v2 against PyTorch PGD, single-facet projection, SciPy SLSQP, warm-factorized native C OSQP~\citep{stellato2020osqp}, and compiled C++ HiGHS on AMD RX 7800 XT across 4D/8M ($N=1{,}024$) and 8D/16M ($N=4{,}096$) polytopes. On 4D/8M in the P0-3 run, single-facet projection reaches only \QpGeoAAutSatPct{} FP64 satisfaction (\QpGeoAAutMaxViol{} violation, \QpGeoAAutLtwoErr{} $L_2$ error). Core 16-step v1 finishes in \QpGeoAVonePnineNine\,ms p99 with \QpGeoAVoneSatPct{} satisfaction ($\QpGeoAVoneMaxViol{}$ violation). Adding our zero-division certified epilogue reaches \QpGeoAVtwoSatPct{} satisfaction on 4D/8M ($\QpGeoAVtwoMaxViol{}$ violation, \QpGeoAVtwoLtwoErr{} $L_2$ error) in \QpGeoAVtwoPfiveZero\,ms p50 and \QpGeoAVtwoPnineNine\,ms p99. That runs $\QpGeoAVtwoSpEagerSixtyFourPnineNine\times$ faster at p99 than 64-iter PyTorch Eager PGD (\QpGeoAEagSixtyFourPnineNine\,ms) and $\QpGeoAVtwoSpEager\times$ faster at p50 than 16-iter Eager PGD. On 8D/16M, Triton v2 reaches \QpGeoBVtwoPnineNine\,ms p99, beating 64-iter Eager PGD (\QpGeoBEagSixtyFourPnineNine\,ms) by $\QpGeoBVtwoSpEagerSixtyFourPnineNine\times$.

Table~\ref{tab:qp-microbench} also reports a same-machine Stage~2 extension computing all speedups strictly within its own run (with native C OSQP timed separately on identical batches against that Addon Triton v2 p50 reference). Retested Triton v2 runs in \QpaGeoAVtwoPfiveZero\,ms p50 on 4D/8M and \QpaGeoBVtwoPfiveZero\,ms on 8D/16M, holding \QpaGeoAVtwoSatExact{} satisfaction and \QpaGeoAVtwoMaxViol{} max violation. It beats compiled torch.compile (inductor) PGD-64 by $\QpaGeoASpCompSixtyFour\times$ and $\QpaGeoBSpCompSixtyFour\times$ p50 (\QpaGeoACompSixtyFourPfiveZero{} and \QpaGeoBCompSixtyFourPfiveZero\,ms). Against compiled PGD-16, speedups reach $\QpaGeoASpCompSixteen\times$ and $\QpaGeoBSpCompSixteen\times$, while PGD-16 stalls at \QpaGeoACompSixteenSatExact{} / \QpaGeoBCompSixteenSatExact{} satisfaction. Against retested Eager PGD-64, Triton v2 runs $\QpaGeoASpEagSixtyFour\times$ and $\QpaGeoBSpEagSixtyFour\times$ faster. Full-batch SciPy SLSQP across both geometries confirms \QpaGeoAScipySatExact{} satisfaction, \QpaGeoAScipyMaxViol{} violation, \QpaGeoAScipyLtwoErr{} $L_2$ error, and \QpaSlsqpVsHighsDiff{} feasible-set difference against HiGHS ($\QpaGeoASpScipyComma\times$ / $\QpaGeoBSpScipyComma\times$). Benchmarking native compiled C OSQP~\QpaOsqpVersion{} \citep{stellato2020osqp} with per-geometry pre-factorization and polishing matches SLSQP exactly (\QpaGeoAOsqpMtSatExact{} satisfaction, \QpaGeoAOsqpMtMaxViol{} violation, \QpaGeoAOsqpMtLtwoErr{} $L_2$ error, \QpaOsqpVsSlsqpDiff{} feasible-set diff): Triton v2 runs $\QpaGeoASpOsqpMtComma\times$ (\QpaGeoAOsqpMtPfiveZero\,ms) and $\QpaGeoBSpOsqpMtComma\times$ (\QpaGeoBOsqpMtPfiveZero\,ms) faster than \QpaOsqpMtWorkers{}-thread OSQP, and $\QpaGeoASpOsqpOneComma\times$ (\QpaGeoAOsqpOnePfiveZero\,ms) and $\QpaGeoBSpOsqpOneComma\times$ (\QpaGeoBOsqpOnePfiveZero\,ms) faster than single-thread OSQP. Against compiled C++ HiGHS $L_1$-projection, Triton v2 achieves $\QpaGeoASpHighsMtComma\times$ (\QpaGeoAHighsMtPfiveZero\,ms) and $\QpaGeoBSpHighsMtComma\times$ (\QpaGeoBHighsMtPfiveZero\,ms) speedups over \QpaHighsMtWorkers{}-thread HiGHS. Over single-thread HiGHS (\QpaGeoAHighsOnePfiveZero{} / \QpaGeoBHighsOnePfiveZero\,ms), speedups reach $\QpaGeoASpHighsOneComma\times$ and $\QpaGeoBSpHighsOneComma\times$. Single-thread HiGHS feasibility checking alone requires \QpaGeoAHighsFeasPfiveZero{} / \QpaGeoBHighsFeasPfiveZero\,ms ($\QpaGeoASpHighsFeasComma\times$ / $\QpaGeoBSpHighsFeasComma\times$).

\subsection{400,000-Sample Stratified FP64 and HiGHS Multi-Facet Soundness Audits}
\label{sec:cert}

We stress-test \CertTotalSamples{} stratified polytope problems per kernel across \CertStratumCnt{} corner strata in FP64 (Figure~\ref{fig:qp-cert}b), plus \FpAuditPwSamples{} pairwise comparisons (\CertPairwiseCatchPct{} catch rate). On static v2, the certified epilogue eliminates v1 finite-step violations (\CertVoneSatPct{} to \CertVtwoSatPct{} satisfaction). It classifies \FpAuditVtwoSafeCnt{} safe, \FpAuditVtwoRepCnt{} repaired, and \FpAuditVtwoInfeasCnt{} certified-infeasible outcomes. Next, we audit all four zero-division Triton kernels (\FpAuditTotalSamples{} samples total) against exact FP64 C++ HiGHS linear programming (\FpAuditHighsFailures{} solver failures). Across all \FpAuditTotalSamples{} problems, false negatives equal \FpAuditTotalFn{} and single-facet false positives equal \FpAuditTotalSfFp{}. On static v2, HiGHS splits the \FpAuditVtwoInfeasCnt{} infeasible flags into \FpAuditVtwoSingleCnt{} (\FpAuditVtwoSingleInfPct{}) exact single-facet infeasible cases, \FpAuditVtwoTrueMultiCnt{} true multi-facet cases, and \FpAuditVtwoConsFpCnt{} 4-step Cimmino budget-exhaustion conservative FPs (\FpAuditVtwoConsTotPct{} of 100k, \FpAuditVtwoConsInfPct{} of certified infeasible). On every conservative FP sample in static v2, Stage~5's retained repair control satisfies all FP64 constraints (\FpAuditVtwoUrepMed{} / \FpAuditVtwoUrepPnineFive{} / \FpAuditVtwoUrepMax{} median / p95 / max violation). Stage~5 retains the conservative flag strictly without re-promoting status codes. On the \FpAuditPwSamples{}-sample pairwise-infeasible subtest, all \FpAuditPwTrueInfeas{} cases are true multi-facet infeasible (\FpAuditPwConsFp{} conservative FP). Auditing v3 2D ISSf (\FpAuditVthreeTwoDInfeasCnt{} infeasible: \FpAuditVthreeTwoDSingleCnt{} single-facet, \FpAuditVthreeTwoDTrueMultiCnt{} true multi-facet) yields \FpAuditVthreeTwoDConsFpCnt{} conservative FP (\FpAuditVthreeTwoDConsTotPct{}). Auditing v3 4-DoF $\mathrm{SE}(3)$ ISSf (\FpAuditVthreeSeThreeInfeasCnt{} infeasible: \FpAuditVthreeSeThreeSingleCnt{} single-facet, \FpAuditVthreeSeThreeTrueMultiCnt{} true multi-facet) records \FpAuditVthreeSeThreeConsFpCnt{} conservative FPs (\FpAuditVthreeSeThreeConsTotPct{} of 100k, \FpAuditVthreeSeThreeConsInfPct{} of infeasible; \FpAuditVthreeSeThreeUrepMed{}/\FpAuditVthreeSeThreeUrepPnineFive{}/\FpAuditVthreeSeThreeUrepMax{} violation). Time-varying driving corridors (\FpAuditTvInfeasCnt{} infeasible: \FpAuditTvSingleCnt{} single-facet, \FpAuditTvTrueMultiCnt{} true multi-facet, \FpAuditTvFailFallbackCnt{} raw fallback) record \FpAuditTvConsFpCnt{} conservative FPs (\FpAuditTvConsTotPct{} of 100k, \FpAuditTvConsInfPct{} of infeasible; \FpAuditTvUrepMed{}/\FpAuditTvUrepPnineFive{}/\FpAuditTvUrepMax{} violation, worst safe slack $\EtwoWorstSlackSci$).

\section{Core Manipulation Evaluation: 2D Proxies and 3D ManiSkill3}
\label{sec:core-eval}

We test our three-layer controller in three stages: controlled 2D MuJoCo proxies under gain-matched controls, 3D \texttt{ManiSkill3} holdout suites, and an independent 10-seed bore-instrumented audit.

\subsection{Controlled 2D Proxy Diagnostics and Saturation Limits}
\label{sec:proxy-2d}

Two disjoint three-seed 2D suites (Suite A and Suite B) run in MuJoCo 3.11.0 (full data in Appendix Table~\ref{tab:app-proxy-matrix}). Each proxy arm runs \PrxNrep{} dither replicates. Compound OOD scales object mass by $\PrxMassScale\times$ under wrenches reaching \PrxMaxSatRatio{} peak actuator demand. Under nominal dynamics, binary safe success hits $1.0000$ for all dithered arms (P2--P5), so nominal binary rates cannot isolate barrier filtering or online adaptation. Under compound OOD wrenches, the arms separate cleanly. Deterministic INT4 RTN (P1) drops to \PrxOneSetAOodSafeExact{} safe success in Suite A (\PrxOneSetAOodGapExact{} gap). Unshielded dithered MPC (P2) compresses cheating gap to \PrxTwoSetAOodGapExact{} yet drops to \PrxTwoSetAOodSafeExact{} (Suite A) and \PrxTwoSetBOodSafeExact{} (Suite B). Adding static HOCBF \citep{xiao2022hocbf} (P3) reaches \PrxThreeSetAOodSafeExact{} and \PrxThreeSetBOodSafeExact{}, while fixed-mass DOB (P4) reaches \PrxFourSetAOodSafeExact{} and \PrxFourSetBOodSafeExact{}. Contrasting Online WM against gain-matched P4b adds \PrxPureWmSetABarGainMm\,mm (Suite A) and \PrxPureWmSetBBarGainMm\,mm (Suite B) minimum barrier margin, whereas the mismatched P5--P4 delta (\PrxMismatchSetABarGainMm{} / \PrxMismatchSetBBarGainMm\,mm) is excluded from attribution. Physical invariance holds strictly inside actuator authority: raising demand to \PrxOverSatRatio{} times actuator capacity collapses minimum barrier clearance to \PrxOverSatBarM\,m (Appendix Table~\ref{tab:app-oversat-2d} details our \OvsTwoZeroEightSatLbl$\times$--\OvsTwoOneEightSatLbl$\times$ oversaturation sweep).

We also evaluate a matched $R=1$ FP32 PhysBarrier-WM control on AMD RX 7800 XT across both local 2D suites (Appendix Table~\ref{tab:app-fp32-r1-control}), without extrapolating to 3D ManiSkill3. Under $R=1$ FP32 dynamics, Layers~2+3 lift Compound OOD safe success from \RoneSetAOodFpMpcSafeExact{} to \RoneSetAOodFpPbSafeExact{} (\RoneSetAOodShieldSafeGainPp\,pp, Suite A). On Suite B, safe success rises from \RoneSetBOodFpMpcSafeExact{} to \RoneSetBOodFpPbSafeExact{} (\RoneSetBOodShieldSafeGainPp\,pp). Across all four suite-regime cells, simulated 4-bit + A-L2 matches $R=1$ FP32 with \RoneParityDiffSafe{} safe-success and \RoneParityDiffPen{} penetration difference. Across \RoneRolloutsPerRegime{} local rollouts per regime, Layers~2+3 add \RoneLayerTwoThreeVramMib\,MiB peak VRAM (\RoneSetAOodFpPbVramMib{} vs.\ \RoneSetAOodFpMpcVramMib\,MiB, \RoneSetAOodFpPbVramGb\,GiB) and \RoneLayerTwoThreeWallMinS--\RoneLayerTwoThreeWallMaxS\,s wall time (\RoneLayerTwoThreeAmortMs\,ms/rollout). Expanding $R=\HwDitherReps$ dither replicates adds +\RoneDitherVramDeltaMib\,MiB (\RoneSetAOodBitPbVramMib\,MiB, \RoneVramSharePct{} of VRAM delta) and +\RoneDitherWallMinS--\RoneDitherWallMaxS\,s (\RoneWallShareRangePct{} of wall-clock delta).

\subsection{3D ManiSkill3 Six-Arm Unseen Holdout Evaluation}
\label{sec:ms3-3seed}

Six matched-budget arms execute on PushCube-v1 (6.5\,cm stop wall, 2.0\,cm table plane) and \texttt{PegInsertionSide-v1} (\GeomBoreClearanceMm\,mm radial clearance; ManiSkill 3.0.1 / SAPIEN 3.0.3). Hardware configuration holds $K=\HwCandK$ candidates, horizon $H=\HwHorizonH$, $R=\HwDitherReps$ replicates, \HwNumEnvs{} parallel environments, and \HwNumSlots{} unseen slots (\HwRolloutsMergedRegime{} rollouts per regime, \HwTotalHoldoutTrajs{} total; six-decimal breakdown in Appendix Table~\ref{tab:app-maniskill3-6dec}). Expanding $R=\HwDitherReps$ simulated 4-bit replicates accounts for the \HwPeakVramGbExact\,GB peak VRAM and \HwPbWallS\,s wall time versus \HwBaseVramGbExact\,GB and \HwFpWallS\,s for $R=1$ FP32 MPC, consistent with the local 2D decomposition in Appendix Table~\ref{tab:app-fp32-r1-control}.

\begin{table}[htb]
\centering
\caption{Six-arm matched-budget evaluation on the original 3-seed unseen \texttt{ManiSkill3} holdout suite (merged across \texttt{PushCube-v1} and \texttt{PegInsertionSide-v1}). Each arm runs \HwRolloutsMergedRegime{} trajectories per regime (\HwTotalHoldoutTrajs{} total). Safe success requires task completion with zero barrier-penetration events. Peak $F_{95}$ denotes the worst-slot 95th-percentile rigid-body contact force.}
\label{tab:maniskill3-main}
\small
\setlength{\tabcolsep}{4.5pt}
\begin{tabular}{lrrrrrrrrrr}
\toprule
 & \multicolumn{4}{c}{Nominal Regime} & \multicolumn{6}{c}{Compound OOD Regime (Wrench + Mass/Stiffness)} \\
\cmidrule(lr){2-5}\cmidrule(lr){6-11}
Controller Arm & Safe & Pen. & Gap & $F_{95}$ (N) & Safe & Push & Peg & Pen. & Bar.\ (mm) & $F_{95}$ (N) \\
\midrule
FP32 MPC (Matched) & \FpBaselineNomSafePct & \FpBaselineNomPenPct & \FpBaselineNomGapShort & \FpBaselineNomForceShort & \FpBaselineOodSafePct & \FpBaselinePushOodSafePct & \FpBaselinePegOodSafePct & \FpBaselineOodPenPct & \FpBaselineOodBarMm & \FpBaselineOodForceShort \\
INT4 RTN MPPI & \IntRtnNomSafePct & \IntRtnNomPenPct & \IntRtnNomGapShort & \IntRtnNomForceShort & \IntRtnOodSafePct & \IntRtnPushOodSafePct & \IntRtnPegOodSafePct & \IntRtnOodPenPct & \IntRtnOodBarMm & \IntRtnOodForceShort \\
DIAL-MPC & \DialMpcNomSafePct & \DialMpcNomPenPct & \DialMpcNomGapShort & \DialMpcNomForceShort & \DialMpcOodSafePct & \DialMpcPushOodSafePct & \DialMpcPegOodSafePct & \DialMpcOodPenPct & \DialMpcOodBarMm & \DialMpcOodForceShort \\
A-L2 Dither (No DCBF) & \AlTwoNoDcbfNomSafePct & \AlTwoNoDcbfNomPenPct & \AlTwoNoDcbfNomGapShort & \AlTwoNoDcbfNomForceShort & \AlTwoNoDcbfOodSafePct & \AlTwoNoDcbfPushOodSafePct & \AlTwoNoDcbfPegOodSafePct & \AlTwoNoDcbfOodPenPct & \AlTwoNoDcbfOodBarMm & \AlTwoNoDcbfOodForceShort \\
A-L2 + Triton DCBF (No WM) & \AlThreeNoWmNomSafePct & \AlThreeNoWmNomPenPct & \AlThreeNoWmNomGapShort & \AlThreeNoWmNomForceShort & \AlThreeNoWmOodSafePct & \AlThreeNoWmPushOodSafePct & \AlThreeNoWmPegOodSafePct & \AlThreeNoWmOodPenPct & \AlThreeNoWmOodBarMm & \AlThreeNoWmOodForceShort \\
\textbf{PhysBarrier-WM (Full)} & \textbf{\PbFullNomSafePct} & \PbFullNomPenPct & \PbFullNomGapShort & \PbFullNomForceShort & \textbf{\PbFullOodSafePct} & \PbFullPushOodSafePct & \PbFullPegOodSafePct & \PbFullOodPenPct & \PbFullOodBarMm & \PbFullOodForceShort \\
\bottomrule
\end{tabular}
\end{table}

Table~\ref{tab:maniskill3-main} shows all four unshielded baselines failing under compound OOD wrenches: FP32 MPC (\FpBaselineOodSafePct{} safe, \FpBaselineOodPenPct{} pen., \FpBaselineOodForceShort\,N), INT4 RTN (\IntRtnOodSafePct{}, \IntRtnOodPenPct{}, \IntRtnOodForceShort\,N), DIAL-MPC \citep{xue2024dialmpc} (\DialMpcOodSafePct{}, \DialMpcOodPenPct{}, \DialMpcOodForceShort\,N), and unshielded A-L2 Dither (\AlTwoNoDcbfOodSafePct{}, \AlTwoNoDcbfOodPenPct{}, \AlTwoNoDcbfOodForceShort\,N). PhysBarrier-WM reaches \PbFullNomSafePct{} nominal safe success (\PbFullNomPenPct{} pen.) and \PbFullOodSafePct{} OOD safe success. This clears every hard deployment gate on penetration (\PbFullOodPenPct{} $\le \TargetPenPct$), cheating gap (\PbFullOodGapShort{} $\le \TargetGapDec$), worst-slot force (\PbFullOodForceShort\,N $\le \TargetForceN$\,N), and OOD peg completion (\PbFullPegOodSafePct{} $\ge \TargetPegOodPct$). Its merged mean minimum barrier stays positive at \PbFullOodBarMm\,mm, though rare contact transients leave a \PbFullOodPenPct{} OOD breach rate and a \PbPegOodSlotZeroPzeroFiveBarMm\,mm 5th-percentile barrier in Slot~0 (Appendix Table~\ref{tab:app-slot-tail}).

\begin{table}[htb]
\centering
\caption{Single-switch causal attribution across our three architectural layers on 3-seed and 10-seed 3D \texttt{ManiSkill3} holdout suites and controlled 2D proxy suites. Each row isolates a single component toggle.}
\label{tab:single-switch-attribution}
\scriptsize
\setlength{\tabcolsep}{4.5pt}
\begin{tabular}{llllr}
\toprule
Layer / Suite & Isolated Toggle & Primary Causal Effect & Scope / Null Effect & Statistic \\
\midrule
A-L2 Dither (3-seed) & INT4 RTN $\to$ A-L2 (No DCBF) & OOD gap $\AttrAlTwoGapRatioOodShort\times$ smaller (Nom.\ $\AttrAlTwoGapRatioNomShort\times$) & OOD pen.\ stays \AlTwoNoDcbfOodPenPct & Gap $\IntRtnOodGapShort \to \AlTwoNoDcbfOodGapShort$ \\
A-L3 DCBF (3-seed) & A-L2 $\to$ + Triton DCBF (No WM) & OOD pen.\ $-\AttrAlThreePenDropPp$\,pp; $F_{95}$ $\AttrAlThreeForceRatioInt\times$ lower & Peg OOD stalls at \AlThreeNoWmPegOodSafePct & $F_{95}$: $\AlTwoNoDcbfOodForceShort \to \AlThreeNoWmOodForceShort$\,N \\
A-L1 Online WM (3-seed) & No WM $\to$ PhysBarrier-WM & OOD safe \PairWmOodSafeDeltaPp\,pp (Peg $\AttrPegOodLiftX\times$, Push pen.\ $\to 0$) & Merged pen.\ $\Delta=\PairWmOodPenDeltaExact$; bar.\ \PairWmOodBarDeltaMm\,mm & $t=\PairWmOodSafeTShort$ ($\mathrm{df}=\HwDfVal$) \\
\midrule
A-L1 Safe (10-seed Peg) & No WM $\to$ PhysBarrier-WM & OOD safe \TenPairPegVsNoWmDeltaPp\,pp (\TenPairPegVsNoWmWins{} seeds) & Residual non-entry \TenPegOodPbMissBorePct & $t=\TenPairPegVsNoWmTStat$, $p=\TenPairPegVsNoWmPval$ \\
A-L1 Bore (10-seed Peg) & No WM $\to$ PhysBarrier-WM & Bore entry \TenPairBoreVsNoWmDeltaPp\,pp (\TenPairBoreVsNoWmWins{} seeds) & In-bore bar.\ \TenPegOodPbFullInBoreBarMm\,mm (\TenPegOodPbFullInBorePenPct{} in-bore pen.) & $t=\TenPairBoreVsNoWmTStat$, $p=\TenPairBoreVsNoWmPval$ \\
Full vs.\ NoDCBF (10-seed) & No DCBF $\to$ PhysBarrier-WM & Peg \TenPairPegVsNoDcbfDeltaPp\,pp; Push \TenPairPushVsNoDcbfDeltaPp\,pp & Unshielded Push OOD pen.\ \TenPushOodAlTwoNoDcbfPenPct & $t=\TenPairPegVsNoDcbfTStat$ / $\TenPairPushVsNoDcbfTStat$ \\
\midrule
2D Proxy (A-L1) & Matched-gain P4b $\to$ P5 (OOD) & Barrier \PrxPureWmSetABarGainMm{} / \PrxPureWmSetBBarGainMm\,mm (Suites A/B) & Binary safe $\Delta=\PrxPureWmSetASafeGainExact$ (ceiling) & Sat.\ $=\PrxMaxSatRatio$ \\
\bottomrule
\end{tabular}
\end{table}

Table~\ref{tab:single-switch-attribution} isolates each mechanism via single-switch toggles ($\mathrm{df}=\HwDfVal$). Enabling A-L2 dithering slashes nominal cheating gap $\AttrAlTwoGapRatioNomShort\times$ and OOD gap $\AttrAlTwoGapRatioOodShort\times$, yet leaves penetration at \AlTwoNoDcbfOodPenPct{}. Adding the Triton DCBF lowers OOD penetration by \AttrAlThreePenDropPp\,pp (\AlTwoNoDcbfOodPenPct{} to \AlThreeNoWmOodPenPct{}) and cuts peak impact forces $\AttrAlThreeForceRatioInt\times$ (\AlTwoNoDcbfOodForceShort\,N to \AlThreeNoWmOodForceShort\,N). That static barrier solves OOD PushCube-v1 (\AlThreeNoWmPushOodSafePct{}) yet locks OOD \texttt{PegInsertionSide-v1} at \AlThreeNoWmPegOodSafePct{}. Turning on Online WM raises merged OOD safe success by \PairWmOodSafeDeltaPp\,pp ($t=\PairWmOodSafeTShort$, $\mathrm{df}=\HwDfVal$), driven by an $\AttrPegOodLiftX\times$ gain on OOD peg insertion (\AlThreeNoWmPegOodSafePct{} to \PbFullPegOodSafePct{}, \AttrPegOodDeltaPp\,pp) while zeroing the residual \NoWmPushOodPenCnt{} OOD push penetrations. Online adaptation leaves merged OOD penetration unchanged ($\Delta=\PairWmOodPenDeltaExact$) and narrows merged mean barrier by \PairWmOodBarDeltaMm\,mm ($t=\PairWmOodBarTExact$).

\subsection{Independent 10-Seed Audit and Bore-Entry Confirmation}
\label{sec:10seed}

\begin{table}[htb]
\centering
\caption{Independent 10-seed 3D \texttt{ManiSkill3} audit with explicit bore-entry and in-bore barrier instrumentation on \texttt{PegInsertionSide-v1} OOD (top), \texttt{PegInsertionSide-v1} Nominal (middle), and \texttt{PushCube-v1} OOD (bottom). Each arm runs \TenTrajPerArm{} trajectories per task. Brackets report 95\% bootstrap confidence intervals across the 10 disjoint seeds.}
\label{tab:maniskill3-10seed}
\scriptsize
\setlength{\tabcolsep}{3.5pt}
\begin{tabular}{llrrrrrrr}
\toprule
Task / Regime & Controller Arm & Safe Succ.\ (95\% CI) & Worst Slot & Raw Succ. & Bore Entry & In-Bore Bar.\ (mm) & Pen.\ Rate & $F_{95}$ (N) \\
\midrule
\texttt{Peg} (OOD) & FP32 MPC (Matched) & \TenPegOodFpBaselineSafePct{} [\TenPegOodFpBaselineCiLoPct, \TenPegOodFpBaselineCiHiPct] & \TenPegOodFpBaselineWorstPct & \TenPegOodFpBaselineRawPct & \TenPegOodFpBaselineBorePct & \TenPegOodFpBaselineInBoreBarMm & \TenPegOodFpBaselinePenPct & \TenPegOodFpBaselineForceMean \\
 & INT4 RTN MPPI & \TenPegOodIntRtnSafePct{} [\TenPegOodIntRtnCiLoPct, \TenPegOodIntRtnCiHiPct] & \TenPegOodIntRtnWorstPct & \TenPegOodIntRtnRawPct & \TenPegOodIntRtnBorePct & \TenPegOodIntRtnInBoreBarMm & \TenPegOodIntRtnPenPct & \TenPegOodIntRtnForceMean \\
 & DIAL-MPC & \TenPegOodDialMpcSafePct{} [\TenPegOodDialMpcCiLoPct, \TenPegOodDialMpcCiHiPct] & \TenPegOodDialMpcWorstPct & \TenPegOodDialMpcRawPct & \TenPegOodDialMpcBorePct & \TenPegOodDialMpcInBoreBarMm & \TenPegOodDialMpcPenPct & \TenPegOodDialMpcForceMean \\
 & A-L2 Dither (No DCBF) & \TenPegOodAlTwoNoDcbfSafePct{} [\TenPegOodAlTwoNoDcbfCiLoPct, \TenPegOodAlTwoNoDcbfCiHiPct] & \TenPegOodAlTwoNoDcbfWorstPct & \TenPegOodAlTwoNoDcbfRawPct & \TenPegOodAlTwoNoDcbfBorePct & \TenPegOodAlTwoNoDcbfInBoreBarMm & \TenPegOodAlTwoNoDcbfPenPct & \TenPegOodAlTwoNoDcbfForceMean \\
 & A-L2 + Triton DCBF (No WM) & \TenPegOodAlThreeNoWmSafePct{} [\TenPegOodAlThreeNoWmCiLoPct, \TenPegOodAlThreeNoWmCiHiPct] & \TenPegOodAlThreeNoWmWorstPct & \TenPegOodAlThreeNoWmRawPct & \TenPegOodAlThreeNoWmBorePct & \TenPegOodAlThreeNoWmInBoreBarMm & \TenPegOodAlThreeNoWmPenPct & \TenPegOodAlThreeNoWmForceMean \\
 & \textbf{PhysBarrier-WM (Full)} & \textbf{\TenPegOodPbFullSafePct}{} [\TenPegOodPbFullCiLoPct, \TenPegOodPbFullCiHiPct] & \TenPegOodPbFullWorstPct & \TenPegOodPbFullRawPct & \textbf{\TenPegOodPbFullBorePct} & \TenPegOodPbFullInBoreBarMm & \TenPegOodPbFullPenPct & \TenPegOodPbFullForceMean \\
\midrule
\texttt{Peg} (Nom.) & A-L2 + Triton DCBF (No WM) & \TenPegNomAlThreeNoWmSafePct{} [\TenPegNomAlThreeNoWmCiLoPct, \TenPegNomAlThreeNoWmCiHiPct] & \TenPegNomAlThreeNoWmWorstPct & \TenPegNomAlThreeNoWmRawPct & \TenPegNomAlThreeNoWmBorePct & \TenPegNomAlThreeNoWmInBoreBarMm & \TenPegNomAlThreeNoWmPenPct & \TenPegNomAlThreeNoWmForceMean \\
 & \textbf{PhysBarrier-WM (Full)} & \textbf{\TenPegNomPbFullSafePct} [\TenPegNomPbFullCiLoPct, \TenPegNomPbFullCiHiPct] & \textbf{\TenPegNomPbFullWorstPct} & \TenPegNomPbFullRawPct & \textbf{\TenPegNomPbFullBorePct} & \textbf{\TenPegNomPbFullInBoreBarMm} & \TenPegNomPbFullPenPct & \TenPegNomPbFullForceMean \\
\midrule
\texttt{Push} (OOD) & FP32 MPC (Matched) & \TenPushOodFpBaselineSafePct{} [\TenPushOodFpBaselineCiLoPct, \TenPushOodFpBaselineCiHiPct] & \TenPushOodFpBaselineWorstPct & \TenPushOodFpBaselineRawPct & --- & --- & \TenPushOodFpBaselinePenPct & \TenPushOodFpBaselineForceMean \\
 & INT4 RTN MPPI & \TenPushOodIntRtnSafePct{} [\TenPushOodIntRtnCiLoPct, \TenPushOodIntRtnCiHiPct] & \TenPushOodIntRtnWorstPct & \TenPushOodIntRtnRawPct & --- & --- & \TenPushOodIntRtnPenPct & \TenPushOodIntRtnForceMean \\
 & DIAL-MPC & \TenPushOodDialMpcSafePct{} [\TenPushOodDialMpcCiLoPct, \TenPushOodDialMpcCiHiPct] & \TenPushOodDialMpcWorstPct & \TenPushOodDialMpcRawPct & --- & --- & \TenPushOodDialMpcPenPct & \TenPushOodDialMpcForceMean \\
 & A-L2 Dither (No DCBF) & \TenPushOodAlTwoNoDcbfSafePct{} [\TenPushOodAlTwoNoDcbfCiLoPct, \TenPushOodAlTwoNoDcbfCiHiPct] & \TenPushOodAlTwoNoDcbfWorstPct & \TenPushOodAlTwoNoDcbfRawPct & --- & --- & \TenPushOodAlTwoNoDcbfPenPct & \TenPushOodAlTwoNoDcbfForceMean \\
 & A-L2 + Triton DCBF (No WM) & \TenPushOodAlThreeNoWmSafePct{} [\TenPushOodAlThreeNoWmCiLoPct, \TenPushOodAlThreeNoWmCiHiPct] & \TenPushOodAlThreeNoWmWorstPct & \TenPushOodAlThreeNoWmRawPct & --- & --- & \TenPushOodAlThreeNoWmPenPct & \TenPushOodAlThreeNoWmForceMean \\
 & \textbf{PhysBarrier-WM (Full)} & \textbf{\TenPushOodPbFullSafePct}{} [\TenPushOodPbFullCiLoPct, \TenPushOodPbFullCiHiPct] & \TenPushOodPbFullWorstPct & \TenPushOodPbFullRawPct & --- & --- & \TenPushOodPbFullPenPct & \TenPushOodPbFullForceMean \\
\bottomrule
\end{tabular}
\end{table}

\begin{figure}[htb]
  \centering
  \includegraphics[width=\textwidth]{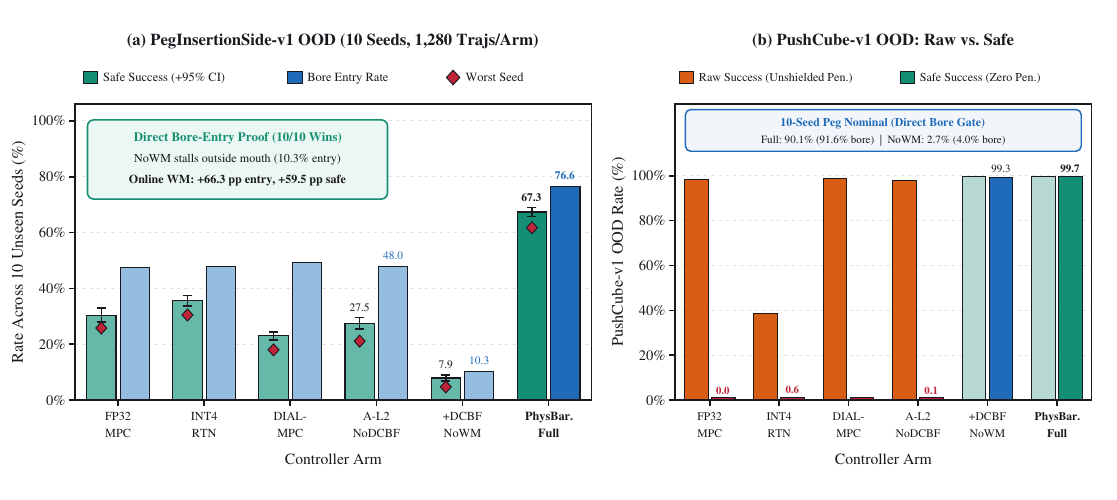}
  \caption{Independent 10-seed 3D \texttt{ManiSkill3} audit (\TenTrajPerArm{} trajectories per arm per task) with bore-entry and in-bore barrier telemetry. (a) Per-seed paired OOD \texttt{PegInsertionSide-v1} safe success (\TenPairPegVsNoWmWins{} wins, \TenPairPegVsNoWmDeltaPp\,pp, Wilcoxon $p=\TenWilcoxonPval$). (b) Bore-entry rate versus OOD safe success: No WM enters the bore on only \TenPegOodAlThreeNoWmBorePct{} of trials, whereas PhysBarrier-WM enters on \TenPegOodPbFullBorePct{} (\TenPairBoreVsNoWmDeltaPp\,pp) with \TenPegOodPbFullInBorePenPct{} in-bore penetration.}
  \label{fig:10seed-bore}
\end{figure}

To confirm whether barrier narrowing under Online WM stems from trajectories entering the narrow bore instead of stalling in free space, we ran a 10-seed audit with explicit bore-entry logging ($\mathrm{df}=\TenDfVal$, Table~\ref{tab:maniskill3-10seed}, Figure~\ref{fig:10seed-bore}). Each arm executes \TenTrajPerArm{} trajectories per task. On OOD \texttt{PegInsertionSide-v1}, No WM reaches \TenPegOodAlThreeNoWmBorePct{} bore entry (\TenPegOodAlThreeNoWmSafePct{} safe success). PhysBarrier-WM climbs to \TenPegOodPbFullBorePct{} bore entry (\TenPairBoreVsNoWmDeltaPp\,pp, \TenPairBoreVsNoWmWins{} seeds, $t=\TenPairBoreVsNoWmTStat$, $p=\TenPairBoreVsNoWmPval$) and \TenPegOodPbFullSafePct{} safe success (95\% CI [\TenPegOodPbFullCiLoPct{}, \TenPegOodPbFullCiHiPct{}], worst seed \TenPegOodPbFullWorstPct{}, \TenPairPegVsNoWmWins{} wins, $p=\TenPairPegVsNoWmPval$, Wilcoxon $p=\TenWilcoxonPval$). Inside the \GeomBoreClearanceMm\,mm bore, trajectories hold a positive mean minimum barrier of \TenPegOodPbFullInBoreBarMm\,mm with \TenPegOodPbFullInBorePenPct{} in-bore penetration and \TenPegOodPbFullForceWorst\,N worst-seed $F_{95}$. All \TenPegOodAlTwoNoDcbfBorePct{}--\TenPegOodDialMpcBorePct{} unshielded bore entries suffer \TenPegOodIntRtnPenPct{}--\TenPegOodDialMpcPenPct{} total penetration and \TenPegOodFpBaselineForceMean{}--\TenPegOodAlTwoNoDcbfForceMean\,N forces. Nominally, PhysBarrier-WM achieves \TenPegNomPbFullSafePct{} safe insertion (\TenPegNomPbFullBorePct{} bore entry, \TenPegNomPbFullPenPct{} pen.), and on OOD cube pushing it scores \TenPushOodPbFullSafePct{} against \TenPushOodFpBaselineSafePct{}--\TenPushOodIntRtnSafePct{} for unshielded arms (\TenPairPushVsNoDcbfDeltaPp\,pp over No DCBF).

\section{Resolving 3D Negative Transfer and Ultra-Tight 1.5\,mm Clearance Rescue (E1)}
\label{sec:e1}

Replacing an approximate filter with a hard certified epilogue creates an unexpected closed-loop failure in 3D manipulation. Study E1 pinpoints why that negative transfer happens and fixes it across normal and ultra-tight clearances.

\subsection{Root-Cause Diagnosis and Resolution of the 3D Epilogue Lockup}
\label{sec:e1-fix}

\begin{figure}[htb]
  \centering
  \includegraphics[width=\textwidth]{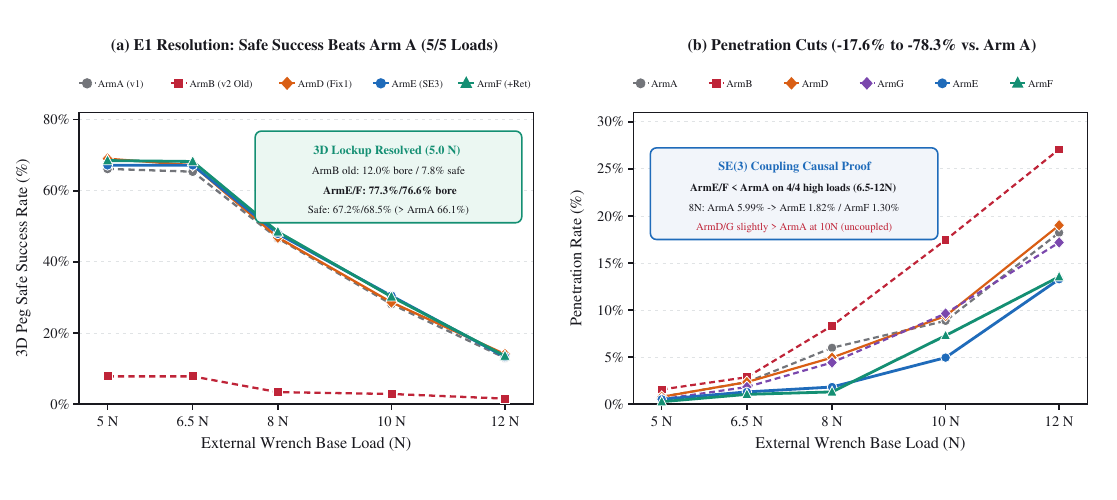}
  \caption{Study E1 5-load $\times$ 6-arm 3D \texttt{PegInsertionSide-v1} ablation resolving v2 negative transfer. (a) Safe success from $5.0$ to $12.0$\,N: v2 Arm B collapses, Fix 1 (Arm D) restores $5.0$\,N entry yet dips at $10.0$--$12.0$\,N, and 4-DoF $\mathrm{SE}(3)$ coupled Arm E/F beat Arm A across all five loads. (b) Total penetration: Arm E cuts $6.5$--$12.0$\,N penetration by \EoneArmEPenDropMinPct{}--\EoneArmEPenDropMaxPct{} and Arm F by \EoneArmFPenDropMinPct{}--\EoneArmFPenDropMaxPct{}, while Arm E and Arm F also lift $5.0$\,N certified-safe ticks from \EoneFiveNArmBCertSafePct{} to \EoneFiveNArmECertSafePct{}--\EoneFiveNArmFCertSafePct{} (Table~\ref{tab:e1-issf-se3}).}
  \label{fig:e1-fix}
\end{figure}

We evaluate a controlled 5-load $\times$ 6-arm 3D \texttt{PegInsertionSide-v1} ablation (384 trajectories per arm per load across $5.0$--$12.0$\,N; Table~\ref{tab:e1-issf-se3}, Figure~\ref{fig:e1-fix}). Attaching our v2 zero-disturbance certified epilogue (\textbf{Arm B}) collapses performance below original post-DOB \textbf{Arm A}: at $5.0$\,N, Arm B drops bore entry from \EoneFiveNArmABorePct{} to \EoneFiveNArmBBorePct{} and safe success from \EoneFiveNArmASafePct{} to \EoneFiveNArmBSafePct{} (matching the \OldNegFiveArmBBorePct{} / \OldNegFiveArmBSafePct{} single-load diagnostic). Certification traces expose the exact cause: Arm B records \EoneFiveNArmBCertInfeasPct{} infeasible steps, yet activates epilogue repair on \EoneFiveNArmBCertRepPct{} of all ticks. Two flaws trigger that over-repair:
\begin{enumerate}
  \item \textbf{Zero-disturbance certification mismatch:} Evaluating $C_t u \ge r_t$ with $\hat{w}_t = 0$ strips Layer 3's feedforward cancellation from the epilogue RHS, forcing the gripper to brace prematurely outside the bore mouth.
  \item \textbf{Uncoupled 4-DoF $\mathrm{SE}(3)$ wrist leverage:} Treating wrist translation separately from peg orientation omits the lever-arm torque coupling that rotates the peg tip sideways during mouth contact.
\end{enumerate}
Let $\ell = p_{\mathrm{head}} - p_{\mathrm{tcp}}$ denote the wrist-to-tip lever in hole coordinates, with axial component $\ell_x$, wrist rotation step $\omega$, and rotational coupling gain $\alpha_r = 0.35$. Arm~E and Arm~F couple lateral translation $(u_0, u_1)$ with wrist pitches $(u_2, u_3)$ through the normalized 4-DoF gain matrix and disturbance-consistent ISSf margin:
\begin{equation}
  G_{\mathrm{SE(3)}} =
  \begin{bmatrix}
    0.5 & 0 & 0.5\,\alpha_r & 0 \\
    0 & 0.5 & 0 & 0.5\,\alpha_r
  \end{bmatrix}, \qquad
  \varepsilon_{\mathrm{dob},q,t} = \mathrm{clip}\!\left(\frac{0.25\,|\Delta\hat{w}_{\mathrm{bar},q,t}|}{e_q},\, 0,\, 0.12\right),
  \label{eq:se3-gain-issf}
\end{equation}
where $\Delta p_{\mathrm{head},yz} = (\Delta y + \beta_\omega \ell_x \omega_z,\, \Delta z - \beta_\omega \ell_x \omega_y)$, axial roll adds $\hat{d}_{\mathrm{roll}} = (-\beta_\omega \omega_x \ell_z,\, \beta_\omega \omega_x \ell_y)$, and $e_q$ is the adaptive funnel clearance. Under bilateral mouth loads ($> 4.0$\,N), Fix~2b adds bounded tangential velocity damping ($-0.25\,\Delta h_{yz}$ clipped to $\pm 4$\,mm) before projection.

\begin{table}[htb]
\centering
\caption{Controlled 5-load $\times$ 6-arm 3D \texttt{PegInsertionSide-v1} ablation resolving the v2 negative transfer (384 trajectories per arm per load). Old zero-disturbance Arm B collapses at $5.0$\,N (\EoneFiveNArmBBorePct{} bore entry, \EoneFiveNArmBCertRepPct{} repaired). Adding disturbance-consistent ISSf (Arm D) restores bore entry (\EoneFiveNArmDBorePct{}) yet leaves high-load penetration above Arm A at $10.0$--$12.0$\,N. Coupling 4-DoF SE(3) wrist leverage with bounded mouth compliance (Arm E and Arm F) beats Arm A on safe success across all five loads while lowering $6.5$--$12.0$\,N penetration by \EoneArmEPenDropMinPct{}--\EoneArmEPenDropMaxPct{} (Arm E) and \EoneArmFPenDropMinPct{}--\EoneArmFPenDropMaxPct{} (Arm F). Here Pen.\ Rate divides by all 384 trajectories per cell, whereas In-Bore Pen.\ conditions strictly on bore-entering trajectories and can exceed total Pen.\ Rate when bore entry is low. Cert.\ Safe / Rep.\ / Inf.\ reports the three mutually exclusive epilogue states across active corridor steps (summing to 100\% up to 0.1\% rounding).}
\label{tab:e1-issf-se3}
\scriptsize
\setlength{\tabcolsep}{2.8pt}
\begin{tabular}{llrrrrrr}
\toprule
Base Load & Controller Variant & Safe Succ. & Bore Entry & Pen.\ Rate & In-Bore Pen. & $F_{95}$ (N) & Cert.\ Safe / Rep.\ / Inf. \\
\midrule
5.0\,N & Arm A: v1 Original Post-DOB & \EoneFiveNArmASafePct & \EoneFiveNArmABorePct & \EoneFiveNArmAPenPct & \EoneFiveNArmAInBorePenPct & \EoneFiveNArmAForce & --- \\
 & Arm B: v2 Old Zero-Disturb Epilogue & \EoneFiveNArmBSafePct & \EoneFiveNArmBBorePct & \EoneFiveNArmBPenPct & \EoneFiveNArmBInBorePenPct & \EoneFiveNArmBForce & \EoneFiveNArmBCertSafePct{} / \EoneFiveNArmBCertRepPct{} / \EoneFiveNArmBCertInfeasPct \\
 & Arm D: v3 Fix 1 (Disturb.-Consistent ISSf) & \EoneFiveNArmDSafePct & \EoneFiveNArmDBorePct & \EoneFiveNArmDPenPct & \EoneFiveNArmDInBorePenPct & \EoneFiveNArmDForce & \EoneFiveNArmDCertSafePct{} / \EoneFiveNArmDCertRepPct{} / \EoneFiveNArmDCertInfeasPct \\
 & \textbf{Arm E: v3 Fix 1 + 4-DoF SE(3) Coupled} & \textbf{\EoneFiveNArmESafePct} & \EoneFiveNArmEBorePct & \textbf{\EoneFiveNArmEPenPct} & \EoneFiveNArmEInBorePenPct & \EoneFiveNArmEForce & \EoneFiveNArmECertSafePct{} / \EoneFiveNArmECertRepPct{} / \EoneFiveNArmECertInfeasPct \\
 & \textbf{Arm F: v3 Fix 1 + SE(3) + Retract} & \textbf{\EoneFiveNArmFSafePct} & \EoneFiveNArmFBorePct & \textbf{\EoneFiveNArmFPenPct} & \EoneFiveNArmFInBorePenPct & \EoneFiveNArmFForce & \EoneFiveNArmFCertSafePct{} / \EoneFiveNArmFCertRepPct{} / \EoneFiveNArmFCertInfeasPct \\
 & Arm G: v3 In-Bore Gated SE(3) & \EoneFiveNArmGSafePct & \EoneFiveNArmGBorePct & \EoneFiveNArmGPenPct & \EoneFiveNArmGInBorePenPct & \EoneFiveNArmGForce & \EoneFiveNArmGCertSafePct{} / \EoneFiveNArmGCertRepPct{} / \EoneFiveNArmGCertInfeasPct \\
\midrule
6.5\,N & Arm A: v1 Original Post-DOB & \EoneSixFiveNArmASafePct & \EoneSixFiveNArmABorePct & \EoneSixFiveNArmAPenPct & \EoneSixFiveNArmAInBorePenPct & \EoneSixFiveNArmAForce & --- \\
 & Arm B: v2 Old Zero-Disturb Epilogue & \EoneSixFiveNArmBSafePct & \EoneSixFiveNArmBBorePct & \EoneSixFiveNArmBPenPct & \EoneSixFiveNArmBInBorePenPct & \EoneSixFiveNArmBForce & \EoneSixFiveNArmBCertSafePct{} / \EoneSixFiveNArmBCertRepPct{} / \EoneSixFiveNArmBCertInfeasPct \\
 & Arm D: v3 Fix 1 (Disturb.-Consistent ISSf) & \EoneSixFiveNArmDSafePct & \EoneSixFiveNArmDBorePct & \EoneSixFiveNArmDPenPct & \EoneSixFiveNArmDInBorePenPct & \EoneSixFiveNArmDForce & \EoneSixFiveNArmDCertSafePct{} / \EoneSixFiveNArmDCertRepPct{} / \EoneSixFiveNArmDCertInfeasPct \\
 & \textbf{Arm E: v3 Fix 1 + 4-DoF SE(3) Coupled} & \textbf{\EoneSixFiveNArmESafePct} & \EoneSixFiveNArmEBorePct & \textbf{\EoneSixFiveNArmEPenPct} & \EoneSixFiveNArmEInBorePenPct & \EoneSixFiveNArmEForce & \EoneSixFiveNArmECertSafePct{} / \EoneSixFiveNArmECertRepPct{} / \EoneSixFiveNArmECertInfeasPct \\
 & \textbf{Arm F: v3 Fix 1 + SE(3) + Retract} & \textbf{\EoneSixFiveNArmFSafePct} & \EoneSixFiveNArmFBorePct & \textbf{\EoneSixFiveNArmFPenPct} & \EoneSixFiveNArmFInBorePenPct & \EoneSixFiveNArmFForce & \EoneSixFiveNArmFCertSafePct{} / \EoneSixFiveNArmFCertRepPct{} / \EoneSixFiveNArmFCertInfeasPct \\
 & Arm G: v3 In-Bore Gated SE(3) & \EoneSixFiveNArmGSafePct & \EoneSixFiveNArmGBorePct & \EoneSixFiveNArmGPenPct & \EoneSixFiveNArmGInBorePenPct & \EoneSixFiveNArmGForce & \EoneSixFiveNArmGCertSafePct{} / \EoneSixFiveNArmGCertRepPct{} / \EoneSixFiveNArmGCertInfeasPct \\
\midrule
8.0\,N & Arm A: v1 Original Post-DOB & \EoneEightNArmASafePct & \EoneEightNArmABorePct & \EoneEightNArmAPenPct & \EoneEightNArmAInBorePenPct & \EoneEightNArmAForce & --- \\
 & Arm B: v2 Old Zero-Disturb Epilogue & \EoneEightNArmBSafePct & \EoneEightNArmBBorePct & \EoneEightNArmBPenPct & \EoneEightNArmBInBorePenPct & \EoneEightNArmBForce & \EoneEightNArmBCertSafePct{} / \EoneEightNArmBCertRepPct{} / \EoneEightNArmBCertInfeasPct \\
 & Arm D: v3 Fix 1 (Disturb.-Consistent ISSf) & \EoneEightNArmDSafePct & \EoneEightNArmDBorePct & \EoneEightNArmDPenPct & \EoneEightNArmDInBorePenPct & \EoneEightNArmDForce & \EoneEightNArmDCertSafePct{} / \EoneEightNArmDCertRepPct{} / \EoneEightNArmDCertInfeasPct \\
 & \textbf{Arm E: v3 Fix 1 + 4-DoF SE(3) Coupled} & \textbf{\EoneEightNArmESafePct} & \EoneEightNArmEBorePct & \textbf{\EoneEightNArmEPenPct} & \EoneEightNArmEInBorePenPct & \EoneEightNArmEForce & \EoneEightNArmECertSafePct{} / \EoneEightNArmECertRepPct{} / \EoneEightNArmECertInfeasPct \\
 & \textbf{Arm F: v3 Fix 1 + SE(3) + Retract} & \textbf{\EoneEightNArmFSafePct} & \EoneEightNArmFBorePct & \textbf{\EoneEightNArmFPenPct} & \EoneEightNArmFInBorePenPct & \EoneEightNArmFForce & \EoneEightNArmFCertSafePct{} / \EoneEightNArmFCertRepPct{} / \EoneEightNArmFCertInfeasPct \\
 & Arm G: v3 In-Bore Gated SE(3) & \EoneEightNArmGSafePct & \EoneEightNArmGBorePct & \EoneEightNArmGPenPct & \EoneEightNArmGInBorePenPct & \EoneEightNArmGForce & \EoneEightNArmGCertSafePct{} / \EoneEightNArmGCertRepPct{} / \EoneEightNArmGCertInfeasPct \\
\midrule
10.0\,N & Arm A: v1 Original Post-DOB & \EoneTenNArmASafePct & \EoneTenNArmABorePct & \EoneTenNArmAPenPct & \EoneTenNArmAInBorePenPct & \EoneTenNArmAForce & --- \\
 & Arm B: v2 Old Zero-Disturb Epilogue & \EoneTenNArmBSafePct & \EoneTenNArmBBorePct & \EoneTenNArmBPenPct & \EoneTenNArmBInBorePenPct & \EoneTenNArmBForce & \EoneTenNArmBCertSafePct{} / \EoneTenNArmBCertRepPct{} / \EoneTenNArmBCertInfeasPct \\
 & Arm D: v3 Fix 1 (Disturb.-Consistent ISSf) & \EoneTenNArmDSafePct & \EoneTenNArmDBorePct & \EoneTenNArmDPenPct & \EoneTenNArmDInBorePenPct & \EoneTenNArmDForce & \EoneTenNArmDCertSafePct{} / \EoneTenNArmDCertRepPct{} / \EoneTenNArmDCertInfeasPct \\
 & \textbf{Arm E: v3 Fix 1 + 4-DoF SE(3) Coupled} & \textbf{\EoneTenNArmESafePct} & \EoneTenNArmEBorePct & \textbf{\EoneTenNArmEPenPct} & \EoneTenNArmEInBorePenPct & \EoneTenNArmEForce & \EoneTenNArmECertSafePct{} / \EoneTenNArmECertRepPct{} / \EoneTenNArmECertInfeasPct \\
 & \textbf{Arm F: v3 Fix 1 + SE(3) + Retract} & \textbf{\EoneTenNArmFSafePct} & \EoneTenNArmFBorePct & \textbf{\EoneTenNArmFPenPct} & \EoneTenNArmFInBorePenPct & \EoneTenNArmFForce & \EoneTenNArmFCertSafePct{} / \EoneTenNArmFCertRepPct{} / \EoneTenNArmFCertInfeasPct \\
 & Arm G: v3 In-Bore Gated SE(3) & \EoneTenNArmGSafePct & \EoneTenNArmGBorePct & \EoneTenNArmGPenPct & \EoneTenNArmGInBorePenPct & \EoneTenNArmGForce & \EoneTenNArmGCertSafePct{} / \EoneTenNArmGCertRepPct{} / \EoneTenNArmGCertInfeasPct \\
\midrule
12.0\,N & Arm A: v1 Original Post-DOB & \EoneTwelveNArmASafePct & \EoneTwelveNArmABorePct & \EoneTwelveNArmAPenPct & \EoneTwelveNArmAInBorePenPct & \EoneTwelveNArmAForce & --- \\
 & Arm B: v2 Old Zero-Disturb Epilogue & \EoneTwelveNArmBSafePct & \EoneTwelveNArmBBorePct & \EoneTwelveNArmBPenPct & \EoneTwelveNArmBInBorePenPct & \EoneTwelveNArmBForce & \EoneTwelveNArmBCertSafePct{} / \EoneTwelveNArmBCertRepPct{} / \EoneTwelveNArmBCertInfeasPct \\
 & Arm D: v3 Fix 1 (Disturb.-Consistent ISSf) & \EoneTwelveNArmDSafePct & \EoneTwelveNArmDBorePct & \EoneTwelveNArmDPenPct & \EoneTwelveNArmDInBorePenPct & \EoneTwelveNArmDForce & \EoneTwelveNArmDCertSafePct{} / \EoneTwelveNArmDCertRepPct{} / \EoneTwelveNArmDCertInfeasPct \\
 & \textbf{Arm E: v3 Fix 1 + 4-DoF SE(3) Coupled} & \textbf{\EoneTwelveNArmESafePct} & \EoneTwelveNArmEBorePct & \textbf{\EoneTwelveNArmEPenPct} & \EoneTwelveNArmEInBorePenPct & \EoneTwelveNArmEForce & \EoneTwelveNArmECertSafePct{} / \EoneTwelveNArmECertRepPct{} / \EoneTwelveNArmECertInfeasPct \\
 & \textbf{Arm F: v3 Fix 1 + SE(3) + Retract} & \textbf{\EoneTwelveNArmFSafePct} & \EoneTwelveNArmFBorePct & \textbf{\EoneTwelveNArmFPenPct} & \EoneTwelveNArmFInBorePenPct & \EoneTwelveNArmFForce & \EoneTwelveNArmFCertSafePct{} / \EoneTwelveNArmFCertRepPct{} / \EoneTwelveNArmFCertInfeasPct \\
 & Arm G: v3 In-Bore Gated SE(3) & \EoneTwelveNArmGSafePct & \EoneTwelveNArmGBorePct & \EoneTwelveNArmGPenPct & \EoneTwelveNArmGInBorePenPct & \EoneTwelveNArmGForce & \EoneTwelveNArmGCertSafePct{} / \EoneTwelveNArmGCertRepPct{} / \EoneTwelveNArmGCertInfeasPct \\
\bottomrule
\end{tabular}
\end{table}

Table~\ref{tab:e1-issf-se3} isolates both fixes stepwise:
\begin{itemize}
  \item \textbf{Fix 1 only (Arm D):} Restoring $\hat{w}_t$ to the epilogue RHS cuts $5.0$\,N repair rate from \EoneFiveNArmBCertRepPct{} to \EoneFiveNArmDCertRepPct{} and lifts bore entry to \EoneFiveNArmDBorePct{} (\EoneFiveNArmDSafePct{} safe success). Without 4-DoF wrist coupling, however, Arm D regresses slightly relative to Arm A at $10.0$\,N (\EoneTenNArmDPenPct{} vs.\ \EoneTenNArmAPenPct{}) and $12.0$\,N (\EoneTwelveNArmDPenPct{} vs.\ \EoneTwelveNArmAPenPct{}).
  \item \textbf{Fix 1 + 4-DoF $\mathrm{SE}(3)$ coupled (Arm E and Arm F):} Adding wrist-lever coupling raises $5.0$\,N certified-safe ticks to \EoneFiveNArmECertSafePct{} (Arm E) and \EoneFiveNArmFCertSafePct{} (Arm F), with \EoneFiveNArmEBorePct{} and \EoneFiveNArmFBorePct{} bore entry. Both arms beat Arm A across all five loads. At $8.0$\,N, safe success climbs from \EoneEightNArmASafePct{} to \EoneEightNArmESafePct{} and \EoneEightNArmFSafePct{}. At $12.0$\,N, Arm A drops to \EoneTwelveNArmASafePct{} (\EoneTwelveNArmAPenPct{} pen.), while Arm E reaches \EoneTwelveNArmESafePct{} and Arm F hits \EoneTwelveNArmFSafePct{} (\EoneTwelveNArmFPenPct{} pen.). Total penetration across $6.5$--$12.0$\,N falls \EoneArmEPenDropMinPct{}--\EoneArmEPenDropMaxPct{} (Arm E) and \EoneArmFPenDropMinPct{}--\EoneArmFPenDropMaxPct{} (Arm F). Arm F also keeps \EoneEightNArmFInBorePenPct{} in-bore penetration across $5.0$--$8.0$\,N.
  \item \textbf{In-bore gating boundary (Arm G):} Gating $\mathrm{SE}(3)$ coupling strictly inside the bore lowers mid-load forces (\EoneSixFiveNArmGForce\,N at $6.5$\,N, \EoneEightNArmGForce\,N at $8.0$\,N). Arm G beats Arm A in safe success at every load. Yet Arm G bumps penetration at $10.0$\,N (\EoneTenNArmGPenPct{} vs.\ \EoneTenNArmAPenPct{}), leaving full-approach Arm E and Arm F as clean Pareto winners.
\end{itemize}

\subsection{Stick-Slip Contact Modeling and 1.5\,mm Ultra-Tight Clearance Rescue}
\label{sec:e1-rescue}

\begin{table}[htb]
\centering
\caption{Ultra-tight \PtwoThreeClearMm\,mm clearance stick-slip contact comparison across 2D MuJoCo (top, 160 episodes), original v2 3D \texttt{ManiSkill3} (middle, 5 seeds / 640 trajectories), and v3 E1 3D ISSf SE(3) rescue (bottom, matched 3-seed / 384-trajectory evaluation). The v3 ISSf SE(3) kernel lifts 3D \texttt{Tier2} by $\EoneRescueMultX\times$ from \PtwoThreeDTierTwoSafePctTwo{} to \EoneResTierTwoSafePctTwo{}, exceeding matched-container smooth \texttt{Tier0} (\EoneResTierZeroSafePctTwo{}) by \EoneRescueRelGainPct{} relative (\EoneRescueDeltaPp{}\,pp) with \EoneResTierTwoInBorePenPct{} in-bore penetration.}
\label{tab:stick-slip-pareto}
\scriptsize
\setlength{\tabcolsep}{3.2pt}
\begin{tabular}{llrrrrrrr}
\toprule
Domain / Suite & Contact \& Filter Tier & Safe Succ.\ (95\% CI) & Worst Slot & Bore / Wedge & Pen.\ Rate & $F_{95}$ (N) & Peak / Bar. \\
\midrule
2D ($1.5$\,mm) & Tier 0: Smooth HC + All-Time DOB & \PtwoTwoDTierZeroSafePct{} [\PtwoTwoDTierZeroCiLoPct, \PtwoTwoDTierZeroCiHiPct] & \PtwoTwoDTierZeroWorstPct & \PtwoTwoDTierZeroWedgePct{} wedge & \PtwoTwoDTierZeroPenPct & \PtwoTwoDTierZeroForce & \PtwoTwoDTierZeroPeakForce\,N peak \\
2D ($1.5$\,mm) & \textbf{Tier 1: Zero-Div Octagon + Stick-Slip} & \textbf{\PtwoTwoDTierOneSafePct} [\PtwoTwoDTierOneCiLoPct, \PtwoTwoDTierOneCiHiPct] & \textbf{\PtwoTwoDTierOneWorstPct} & \textbf{\PtwoTwoDTierOneWedgePct} wedge & \textbf{\PtwoTwoDTierOnePenPct} & \PtwoTwoDTierOneForce & \textbf{\PtwoTwoDTierOnePeakForce\,N} peak \\
2D ($1.5$\,mm) & Tier 2: Exact Cone + v2 Epilogue & \PtwoTwoDTierTwoSafePct{} [\PtwoTwoDTierTwoCiLoPct, \PtwoTwoDTierTwoCiHiPct] & \PtwoTwoDTierTwoWorstPct & \PtwoTwoDTierTwoWedgePct{} wedge & \PtwoTwoDTierTwoPenPct & \PtwoTwoDTierTwoForce & \PtwoTwoDTierTwoPeakForce\,N peak \\
2D ($1.5$\,mm) & Tier 3: Moreau--Jean LCP Oracle & \PtwoTwoDTierThreeSafePct{} [\PtwoTwoDTierThreeCiLoPct, \PtwoTwoDTierThreeCiHiPct] & \PtwoTwoDTierThreeWorstPct & \PtwoTwoDTierThreeWedgePct{} wedge & \PtwoTwoDTierThreePenPct & \textbf{\PtwoTwoDTierThreeForce} & \PtwoTwoDTierThreePeakForce\,N peak \\
\midrule
3D v2 (5-seed) & Tier 0: Original Smooth Contact & \PtwoThreeDTierZeroSafePct{} [\PtwoThreeDTierZeroCiLoPct, \PtwoThreeDTierZeroCiHiPct] & \PtwoThreeDTierZeroWorstPct & \PtwoThreeDTierZeroBorePct{} bore & \PtwoThreeDTierZeroPenPct & \PtwoThreeDTierZeroForce & \PtwoThreeDTierZeroInBoreBarMm\,mm bar. \\
3D v2 (5-seed) & Tier 1: Zero-Div Octagon + Stick-Slip & \PtwoThreeDTierOneSafePct{} [\PtwoThreeDTierOneCiLoPct, \PtwoThreeDTierOneCiHiPct] & \PtwoThreeDTierOneWorstPct & \PtwoThreeDTierOneBorePct{} bore & \PtwoThreeDTierOnePenPct & \PtwoThreeDTierOneForce & \PtwoThreeDTierOneInBoreBarMm\,mm bar. \\
3D v2 (5-seed) & Tier 2: Exact Cone + Old v2 Epilogue & \PtwoThreeDTierTwoSafePct{} [\PtwoThreeDTierTwoCiLoPct, \PtwoThreeDTierTwoCiHiPct] & \PtwoThreeDTierTwoWorstPct & \PtwoThreeDTierTwoBorePct{} bore & \PtwoThreeDTierTwoPenPct & \PtwoThreeDTierTwoForce & \PtwoThreeDTierTwoInBoreBarMm\,mm bar. \\
\midrule
3D v3 (Rescue) & Tier 0: Matched Smooth Baseline & \EoneResTierZeroSafePct{} [\EoneResTierZeroCiLoPct, \EoneResTierZeroCiHiPct] & \EoneResTierZeroWorstPct & \EoneResTierZeroBorePct{} bore & \EoneResTierZeroPenPct & \EoneResTierZeroForce & \EoneResTierZeroInBoreBarMm\,mm bar. \\
3D v3 (Rescue) & \textbf{Tier 2 (v3): ISSf SE(3) + Exact Cone} & \textbf{\EoneResTierTwoSafePct} [\EoneResTierTwoCiLoPct, \EoneResTierTwoCiHiPct] & \textbf{\EoneResTierTwoWorstPct} & \textbf{\EoneResTierTwoBorePct} bore & \EoneResTierTwoPenPct & \EoneResTierTwoForce & \EoneResTierTwoInBoreBarMm\,mm bar. \\
3D v3 (Rescue) & Tier 2b (v3): In-Bore Gated SE(3) & \EoneResTierTwoBSafePct{} [\EoneResTierTwoBCiLoPct, \EoneResTierTwoBCiHiPct] & \EoneResTierTwoBWorstPct & \EoneResTierTwoBBorePct{} bore & \EoneResTierTwoBPenPct & \textbf{\EoneResTierTwoBForce} & \EoneResTierTwoBInBoreBarMm\,mm bar. \\
\bottomrule
\end{tabular}
\end{table}

\begin{figure}[htb]
  \centering
  \includegraphics[width=\textwidth]{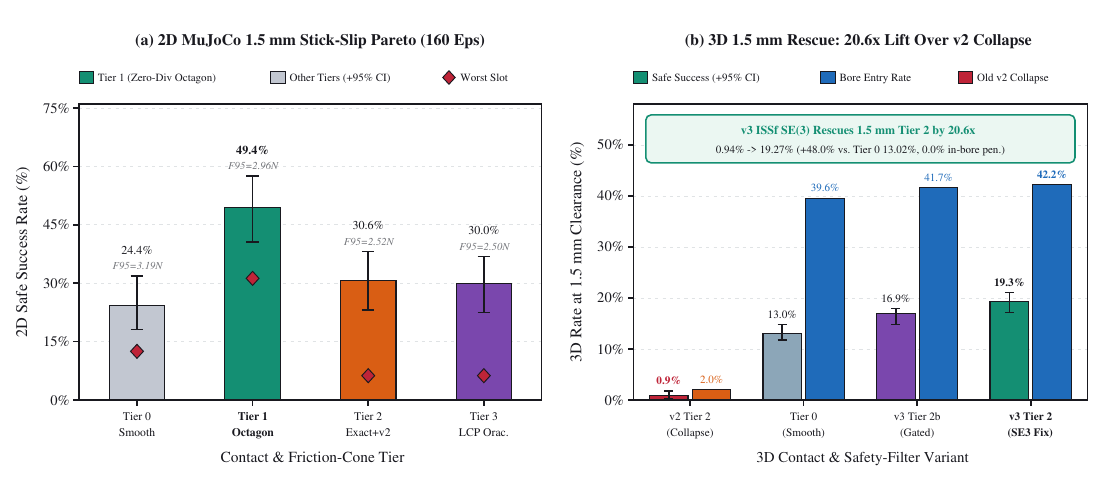}
  \caption{Ultra-tight \PtwoThreeClearMm\,mm clearance stick-slip contact comparison and v3 E1 rescue. (a) 2D MuJoCo 160-episode Pareto curve: division-free octagon friction cones (Tier 1) double safe success over smooth Hunt--Crossley contact (Tier 0). (b) 3D \texttt{ManiSkill3} \PtwoThreeClearMm\,mm sweep: v2 Tier 2 collapsed to \PtwoThreeDTierTwoSafePctTwo{} due to old epilogue lockup; applying the v3 ISSf $\mathrm{SE}(3)$ kernel rescues Tier 2 $\EoneRescueMultX\times$ to \EoneResTierTwoSafePctTwo{}, beating matched smooth Tier 0 (\EoneResTierZeroSafePctTwo{}) by \EoneRescueRelGainPct{} relative.}
  \label{fig:stick-slip}
\end{figure}

Halving bore clearance from \GeomBoreClearanceMm\,mm to \PtwoThreeClearMm\,mm exposes stick-slip jumps missed by smooth contact laws (Table~\ref{tab:stick-slip-pareto}, Figure~\ref{fig:stick-slip}). Across regimes, the measured stick-to-slip stiffness ratio reaches $\PtwoGradRatioSci$. On 2D MuJoCo (160 episodes), replacing smooth contact (Tier 0: \PtwoTwoDTierZeroSafePct{} safe, \PtwoTwoDTierZeroWedgePct{} wedge) with a zero-division octagon stick-slip cone (Tier 1) doubles safe success to \PtwoTwoDTierOneSafePct{} (\PtwoTwoDTierOneWedgePct{} wedge, peak force \PtwoTwoDTierOnePeakForce\,N vs.\ \PtwoTwoDTierZeroPeakForce\,N). By comparison, Moreau--Jean LCP Tier 3 reaches \PtwoTwoDTierThreeSafePct{} \citep{moreau1988unilateral,jean1999nscd}. Its runtime hits \PtwoTwoDTierThreePnineNineMs\,ms p99 (vs.\ \PtwoTwoDTierOnePnineNineMs\,ms for Tier 1). In v2 3D evaluations, however, pairing an exact friction cone with the zero-disturbance epilogue (Tier 2) collapsed from \PtwoThreeDTierZeroSafePct{} down to \PtwoThreeDTierTwoSafePctTwo{} (\PtwoThreeDTierTwoBorePct{} bore entry). Applying our v3 ISSf $\mathrm{SE}(3)$ kernel on matched 384-trajectory runs rescues 3D Tier 2 by $\EoneRescueMultX\times$ to \EoneResTierTwoSafePctTwo{} (95\% CI [\EoneResTierTwoCiLoPct{}, \EoneResTierTwoCiHiPct{}], \EoneResTierTwoBorePct{} bore entry, \EoneResTierTwoInBorePenPct{} in-bore penetration, \EoneResTierTwoInBoreBarMm\,mm margin). That beats matched smooth Tier 0 (\EoneResTierZeroSafePctTwo{}) by \EoneRescueRelGainPct{} relative (\EoneRescueDeltaPp\,pp). The gated variant Tier 2b reaches \EoneResTierTwoBSafePctTwo{} with the lowest contact force (\EoneResTierTwoBForce\,N vs.\ \EoneResTierZeroForce\,N for Tier 0).

\section{Cross-Domain Time-Varying Corridor Generalization: Autonomous Driving (E2)}
\label{sec:e2}

We test whether our zero-division Primal-KKT design transfers to 100\,Hz autonomous driving with time-varying polytope corridors $P_t = \{A_t x \le b_t\}$ across \EtwoSceneCnt{} public \texttt{GPUDrive\_mini} validation scenes \citep{kazemkhani2025gpudrive} (\EtwoExclPct{} exclusion). We compare reactive multi-agent traffic (\texttt{idm\_reactive}) and recorded log playback (\texttt{log\_playback}) against an unshielded planner, 16-step Dykstra projection, and logged expert replay. At batch $B=32$, an exact interior-point GPU QP solver runs in \EtwoQpaxRefMs\,ms, exceeding our \EtwoHalfMsBudget\,ms budget over $10\times$.

\begin{table}[htb]
\centering
\caption{Cross-domain generalization on \EtwoSceneCnt{} public \texttt{GPUDrive\_mini} validation scenes (\EtwoExclPct{} exclusion) across reactive traffic (\texttt{idm\_reactive}) and recorded playback (\texttt{log\_playback}). Our time-varying zero-division Triton corridor shield cuts reactive collision-or-offroad failures by $\EtwoIdmReducX\times$ relative to the unshielded planner and lowers vehicle collisions below the recorded expert log replay floor (\EtwoIdmTritCollPct{} vs.\ \EtwoIdmExpCollPct{}).}
\label{tab:e2-gpudrive}
\scriptsize
\setlength{\tabcolsep}{4pt}
\begin{tabular}{llrrrrrr}
\toprule
Traffic Track & Controller / Safety Shield & Coll./Offroad & Collisions & Offroad & Progress & Stall & Kin.\ Infeas. \\
\midrule
\texttt{idm\_reactive} & Expert Log Replay Floor & \EtwoIdmExpCollOffPct & \EtwoIdmExpCollPct & \EtwoIdmExpOffPct & \EtwoIdmExpProgPct & \EtwoIdmExpStallPct & \EtwoIdmExpKinPct \\
\texttt{idm\_reactive} & Unshielded Nominal Planner & \EtwoIdmUnshCollOffPct & \EtwoIdmUnshCollPct & \EtwoIdmUnshOffPct & \EtwoIdmUnshProgPct & \EtwoIdmUnshStallPct & \EtwoIdmUnshKinPct \\
\texttt{idm\_reactive} & Shielded Dykstra-16 Baseline & \EtwoIdmDykCollOffPct & \EtwoIdmDykCollPct & \EtwoIdmDykOffPct & \EtwoIdmDykProgPct & \EtwoIdmDykStallPct & \EtwoIdmDykKinPct \\
\texttt{idm\_reactive} & \textbf{Shielded Triton Certified Corridor} & \textbf{\EtwoIdmTritCollOffPct} & \textbf{\EtwoIdmTritCollPct} & \textbf{\EtwoIdmTritOffPct} & \EtwoIdmTritProgPct & \EtwoIdmTritStallPct & \textbf{\EtwoIdmTritKinPct} \\
\midrule
\texttt{log\_playback} & Expert Log Replay Floor & \EtwoLogExpCollOffPct & \EtwoLogExpCollPct & \EtwoLogExpOffPct & \EtwoLogExpProgPct & \EtwoLogExpStallPct & \EtwoLogExpKinPct \\
\texttt{log\_playback} & Unshielded Nominal Planner & \EtwoLogUnshCollOffPct & \EtwoLogUnshCollPct & \EtwoLogUnshOffPct & \EtwoLogUnshProgPct & \EtwoLogUnshStallPct & \EtwoLogUnshKinPct \\
\texttt{log\_playback} & Shielded Dykstra-16 Baseline & \EtwoLogDykCollOffPct & \EtwoLogDykCollPct & \EtwoLogDykOffPct & \EtwoLogDykProgPct & \EtwoLogDykStallPct & \EtwoLogDykKinPct \\
\texttt{log\_playback} & \textbf{Shielded Triton Certified Corridor} & \textbf{\EtwoLogTritCollOffPct} & \EtwoLogTritCollPct & \textbf{\EtwoLogTritOffPct} & \EtwoLogTritProgPct & \EtwoLogTritStallPct & \textbf{\EtwoLogTritKinPct} \\
\bottomrule
\end{tabular}
\end{table}

\begin{figure}[htb]
  \centering
  \includegraphics[width=\textwidth]{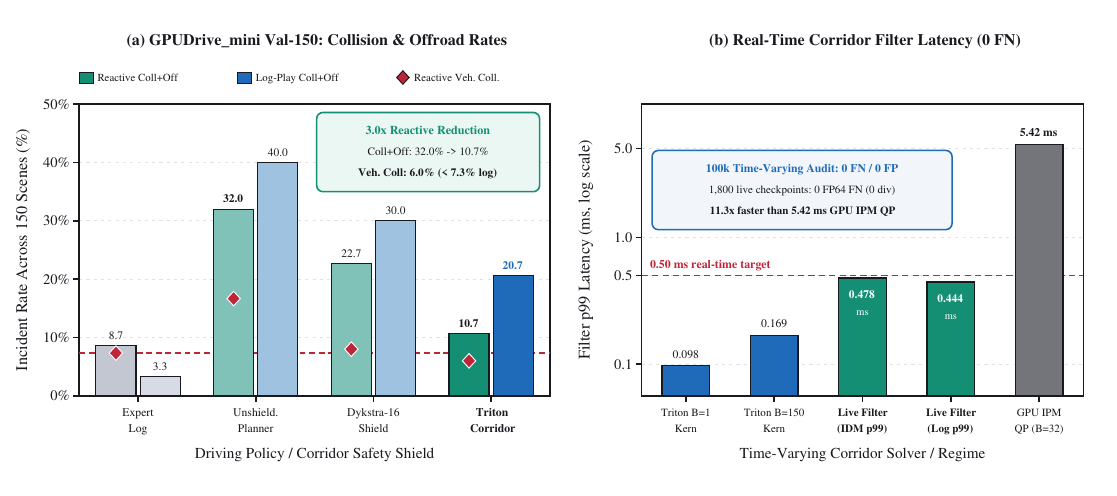}
  \caption{Cross-domain validation on \EtwoSceneCnt{} \texttt{GPUDrive\_mini} scenes (\EtwoExclPct{} exclusion). (a) Reactive-traffic and playback breakdown: our time-varying Triton shield cuts reactive collision-or-offroad failure $\EtwoIdmReducX\times$ (\EtwoIdmUnshCollOffPct{} to \EtwoIdmTritCollOffPct{}), lowers vehicle collisions below expert log replay (\EtwoIdmTritCollPct{} vs.\ \EtwoIdmExpCollPct{}), and keeps kinematic infeasibility at \EtwoIdmTritKinPct{}. (b) AMD RX 7800 XT scaling from standalone kernel ($B=1$--$150$) to full live loop (\EtwoIdmTritFiltPnineNine\,ms and \EtwoLogTritFiltPnineNine\,ms p99), staying under the \EtwoHalfMsBudget\,ms budget.}
  \label{fig:e2-gpudrive}
\end{figure}

Table~\ref{tab:e2-gpudrive} and Figure~\ref{fig:e2-gpudrive} summarize closed-loop safety and latency. Inside the GPU Triton kernel, static AST checks verify \EtwoAstDiv{} divisions, while the 100,000-sample FP64 audit records \EtwoCertFn{} false negatives and \EtwoCertFp{} single-facet false positives (\EtwoCertSafeCnt{} safe samples at \EtwoCertSafePct{}, worst slack $\EtwoWorstSlackSci$). Across \EtwoLiveChecked{} live simulation checkpoints totaling \EtwoLiveSteps{} evaluated vehicle steps, zero runtime false negatives occur (\EtwoLiveFn{}). Because corridor constraints $P_t$ vary at every 100\,Hz step, per-step host tensor preparation (\texttt{prepare\_corridor\_tensors}) uses bounded \texttt{.clamp(...).pow(-1.0)} calls for facet normalization, squared row-norm reciprocals, and Gershgorin Cimmino gains before calling the division-free Triton kernel. Full host prep, transfer, and kernel time stays included in our end-to-end latency measurements. Under \texttt{idm\_reactive}, our Triton corridor shield cuts combined collision-or-offroad failure $\EtwoIdmReducX\times$ from \EtwoIdmUnshCollOffPct{} (unshielded) and \EtwoIdmDykCollOffPct{} (Dykstra-16) to \EtwoIdmTritCollOffPct{}. Vehicle collisions drop to \EtwoIdmTritCollPct{} (below the recorded log floor \EtwoIdmExpCollPct{}), offroad excursions fall from \EtwoIdmUnshOffPct{} to \EtwoIdmTritOffPct{}, kinematic infeasibility remains \EtwoIdmTritKinPct{}, and progress holds at \EtwoIdmTritProgPct{} (\EtwoIdmTritStallPct{} stalls). Under \texttt{log\_playback}, combined failure drops from \EtwoLogUnshCollOffPct{} to \EtwoLogTritCollOffPct{}. Standalone RX 7800 XT kernel p99 runs in \EtwoBoneKernPnineNine\,ms ($B=1$) and \EtwoBoneFiftyKernPnineNine\,ms ($B=150$, \EtwoBthirtyTwoPrepPnineNine\,ms at $B=32$ including host prep). Live closed-loop filter p99 latency measures \EtwoIdmTritFiltPnineNine\,ms (\EtwoIdmTritFiltPfiveZero\,ms p50) for \texttt{idm\_reactive} and \EtwoLogTritFiltPnineNine\,ms (\EtwoLogTritFiltPfiveZero\,ms p50) for \texttt{log\_playback}, beating the \EtwoHalfMsBudget\,ms budget and running $\EtwoQpaxSpeedupX\times$ faster than \EtwoQpaxRefMs\,ms GPU interior-point projection.

\section{Plug-and-Play Neural Policy Safety Shield (E3)}
\label{sec:e3}

Study E3 tests whether PhysBarrier-WM shields frozen $H=8$ \texttt{Diffusion\_DDIM8} \citep{chi2023diffusion} and \texttt{FlowMatching\_Euler4} \citep{lipman2023flow} action-chunk policies without weight fine-tuning or trajectory resampling. All trials run 640 trajectories per task-load cell. Static AST checks verify \EthreePushAstDiv{} divisions on PushCube-v1 and \EthreePegAstDiv{} on \texttt{PegInsertionSide-v1}, with \EthreeCertFn{} certification false negatives. Runtime filter p99 latency spans \EthreeShieldPnineNineMin{}--\EthreeShieldPnineNineMax\,ms overall (\EthreePegRfourPnineNineMin{}--\EthreePegRfourPnineNineMax\,ms on the strong-base peg suite). Both PushCube-v1 checkpoints train on \EthreePushDemos{} nominal demos (validation losses \EthreePushDiffLoss{} Diffusion and \EthreePushFlowLoss{} Flow-Matching). To evaluate safety shielding on a competent peg-insertion policy, we train strong-base PegInsertionSide-v1 checkpoints from \EthreePegRfourDemos{} pure-success zero-penetration demos filtered across \EthreePegRfourExpTrials{} expert episodes (\EthreePegRfourFailedKept{} failed demos kept, \EthreePegExpNomPct{} expert baseline) using complete \EthreePegRfourObsDim{}D $\mathrm{SE}(3)$ observations and \EthreePegRfourSteps{} gradient steps (terminal losses \EthreePegDiffLossEnd{} and \EthreePegFlowLossEnd{}). Relative to weaker un-filtered initial checkpoints (\EthreePegRtwoDiffNomSafePct{} Diffusion and \EthreePegRtwoFlowNomSafePct{} Flow-Matching), nominal raw safe success leaps $\EthreePegDiffJumpX\times$ to \EthreePegDiffNomRawSafePct{} and $\EthreePegFlowJumpX\times$ to \EthreePegFlowNomRawSafePct{}, matching \EthreePegDiffVsExpPct{} and \EthreePegFlowVsExpPct{} of the nominal expert baseline across \EthreePegRfourTotalTrajs{} trajectories.

\begin{table}[htb]
\centering
\caption{Zero-retraining plug-and-play shielding of frozen $H=8$ \texttt{Diffusion\_DDIM8} and \texttt{FlowMatching\_Euler4} policies. Top: \texttt{PushCube-v1} (trained on \EthreePushDemos{} demos, 640 trajectories/cell): shielding lifts nominal Diffusion safe success (\EthreePushDiffNomShieldSafePct{} vs.\ \EthreePushDiffNomRawSafePct{}) with \EthreePushDiffNomPenDropPct{} less penetration and \EthreePushDiffNomShieldForce\,N contact force, while exposing passive cube escape under OOD wrenches. Bottom: strong-base \texttt{PegInsertionSide-v1} (\texttt{r4}, \EthreePegRfourDemos{} pure-success demos, \EthreePegRfourTotalTrajs{} trajectories across 24 cells), matching nominal expert baseline (\EthreePegExpNomPct). Reported symmetrically as Raw / Geometric DCBF (\texttt{Geom.}, $\hat{d}=0$) / Online DOB (\texttt{+DOB}): pure \texttt{Geom.} wins across all three Diffusion OOD loads in safe success, penetration, and force, while \texttt{+DOB} lifts OOD bore entry by \EthreePegOodBoreLiftMinPct{}--\EthreePegOodBoreLiftMaxPct{} alongside un-gated bilateral rigid-wall force chatter (\EthreePegShieldChatterMinN{}--\EthreePegShieldChatterMaxN\,N).}
\label{tab:e3-neural-shield}
\scriptsize
\setlength{\tabcolsep}{2.6pt}
\begin{tabular}{lllrrrrr}
\toprule
Task / Policy & Regime & Shield Variants & Safe Succ. & Bore Entry & Pen.\ Rate & $F_{95}$ (N) & $L_2$ Shift \\
\midrule
\texttt{Push} (Diff.) & Nominal & Raw Neural Chunk & \EthreePushDiffNomRawSafePct & --- & \EthreePushDiffNomRawPenPct & \EthreePushDiffNomRawForce & \EthreePushDiffNomRawLtwo \\
\texttt{Push} (Diff.) & Nominal & \textbf{+ PhysBarrier Shield} & \textbf{\EthreePushDiffNomShieldSafePct} & --- & \textbf{\EthreePushDiffNomShieldPenPct} & \textbf{\EthreePushDiffNomShieldForce} & \EthreePushDiffNomShieldLtwo \\
\texttt{Push} (Diff.) & OOD $5.0$\,N & Raw / Static / \textbf{Shield} & \EthreePushDiffFiveNRawSafePct{} / \EthreePushDiffFiveNNaiveSafePct{} / \EthreePushDiffFiveNShieldSafePct & --- & \EthreePushDiffFiveNRawPenPct{} / \EthreePushDiffFiveNNaivePenPct{} / \textbf{\EthreePushDiffFiveNShieldPenPct} & \EthreePushDiffFiveNRawForce{} / \EthreePushDiffFiveNNaiveForce{} / \textbf{\EthreePushDiffFiveNShieldForce} & \EthreePushDiffFiveNShieldLtwo \\
\texttt{Push} (Diff.) & OOD $8.0$\,N & Raw / Static / \textbf{Shield} & \EthreePushDiffEightNRawSafePct{} / \EthreePushDiffEightNNaiveSafePct{} / \EthreePushDiffEightNShieldSafePct & --- & \EthreePushDiffEightNRawPenPct{} / \EthreePushDiffEightNNaivePenPct{} / \textbf{\EthreePushDiffEightNShieldPenPct} & \EthreePushDiffEightNRawForce{} / \EthreePushDiffEightNNaiveForce{} / \textbf{\EthreePushDiffEightNShieldForce} & \EthreePushDiffEightNShieldLtwo \\
\texttt{Push} (Flow) & Nominal & Raw / \textbf{Shield} & \EthreePushFlowNomRawSafePct{} / \EthreePushFlowNomShieldSafePct & --- & \EthreePushFlowNomRawPenPct{} / \textbf{\EthreePushFlowNomShieldPenPct} & \EthreePushFlowNomRawForce{} / \textbf{\EthreePushFlowNomShieldForce} & \EthreePushFlowNomShieldLtwo \\
\midrule
\texttt{Peg} (Diff.) & Nominal & Raw / \texttt{Geom.} / \texttt{+DOB} & \textbf{\EthreePegDiffNomRawSafePct} / \EthreePegDiffNomNaiveSafePct{} / \EthreePegDiffNomShieldSafePct & \EthreePegDiffNomRawBorePct{} / \EthreePegDiffNomNaiveBorePct{} / \EthreePegDiffNomShieldBorePct & \EthreePegDiffNomRawPenPct{} / \textbf{\EthreePegDiffNomNaivePenPct} / \EthreePegDiffNomShieldPenPct & \EthreePegDiffNomRawForce{} / \textbf{\EthreePegDiffNomNaiveForce} / \EthreePegDiffNomShieldForce & \EthreePegDiffNomNaiveLtwo{} / \EthreePegDiffNomShieldLtwo \\
\texttt{Peg} (Diff.) & OOD $5.0$\,N & Raw / \textbf{Geom.} / \texttt{+DOB} & \EthreePegDiffFiveNRawSafePct{} / \textbf{\EthreePegDiffFiveNNaiveSafePct} / \EthreePegDiffFiveNShieldSafePct & \EthreePegDiffFiveNRawBorePct{} / \EthreePegDiffFiveNNaiveBorePct{} / \textbf{\EthreePegDiffFiveNShieldBorePct} & \EthreePegDiffFiveNRawPenPct{} / \EthreePegDiffFiveNNaivePenPct{} / \textbf{\EthreePegDiffFiveNShieldPenPct} & \EthreePegDiffFiveNRawForce{} / \textbf{\EthreePegDiffFiveNNaiveForce} / \EthreePegDiffFiveNShieldForce & \EthreePegDiffFiveNNaiveLtwo{} / \EthreePegDiffFiveNShieldLtwo \\
\texttt{Peg} (Diff.) & OOD $6.5$\,N & Raw / \textbf{Geom.} / \texttt{+DOB} & \EthreePegDiffSixFiveNRawSafePct{} / \textbf{\EthreePegDiffSixFiveNNaiveSafePct} / \EthreePegDiffSixFiveNShieldSafePct & \EthreePegDiffSixFiveNRawBorePct{} / \EthreePegDiffSixFiveNNaiveBorePct{} / \textbf{\EthreePegDiffSixFiveNShieldBorePct} & \EthreePegDiffSixFiveNRawPenPct{} / \EthreePegDiffSixFiveNNaivePenPct{} / \textbf{\EthreePegDiffSixFiveNShieldPenPct} & \EthreePegDiffSixFiveNRawForce{} / \textbf{\EthreePegDiffSixFiveNNaiveForce} / \EthreePegDiffSixFiveNShieldForce & \EthreePegDiffSixFiveNNaiveLtwo{} / \EthreePegDiffSixFiveNShieldLtwo \\
\texttt{Peg} (Diff.) & OOD $8.0$\,N & Raw / \textbf{Geom.} / \texttt{+DOB} & \EthreePegDiffEightNRawSafePct{} / \textbf{\EthreePegDiffEightNNaiveSafePct} / \EthreePegDiffEightNShieldSafePct & \EthreePegDiffEightNRawBorePct{} / \EthreePegDiffEightNNaiveBorePct{} / \textbf{\EthreePegDiffEightNShieldBorePct} & \EthreePegDiffEightNRawPenPct{} / \EthreePegDiffEightNNaivePenPct{} / \textbf{\EthreePegDiffEightNShieldPenPct} & \EthreePegDiffEightNRawForce{} / \textbf{\EthreePegDiffEightNNaiveForce} / \EthreePegDiffEightNShieldForce & \EthreePegDiffEightNNaiveLtwo{} / \EthreePegDiffEightNShieldLtwo \\
\texttt{Peg} (Flow) & Nominal & Raw / \texttt{Geom.} / \texttt{+DOB} & \textbf{\EthreePegFlowNomRawSafePct} / \EthreePegFlowNomNaiveSafePct{} / \EthreePegFlowNomShieldSafePct & \EthreePegFlowNomRawBorePct{} / \EthreePegFlowNomNaiveBorePct{} / \EthreePegFlowNomShieldBorePct & \EthreePegFlowNomRawPenPct{} / \EthreePegFlowNomNaivePenPct{} / \textbf{\EthreePegFlowNomShieldPenPct} & \EthreePegFlowNomRawForce{} / \textbf{\EthreePegFlowNomNaiveForce} / \EthreePegFlowNomShieldForce & \EthreePegFlowNomNaiveLtwo{} / \EthreePegFlowNomShieldLtwo \\
\texttt{Peg} (Flow) & OOD $5.0$\,N & Raw / \texttt{Geom.} / \texttt{+DOB} & \EthreePegFlowFiveNRawSafePct{} / \EthreePegFlowFiveNNaiveSafePct{} / \EthreePegFlowFiveNShieldSafePct & \EthreePegFlowFiveNRawBorePct{} / \EthreePegFlowFiveNNaiveBorePct{} / \textbf{\EthreePegFlowFiveNShieldBorePct} & \EthreePegFlowFiveNRawPenPct{} / \EthreePegFlowFiveNNaivePenPct{} / \textbf{\EthreePegFlowFiveNShieldPenPct} & \EthreePegFlowFiveNRawForce{} / \textbf{\EthreePegFlowFiveNNaiveForce} / \EthreePegFlowFiveNShieldForce & \EthreePegFlowFiveNNaiveLtwo{} / \EthreePegFlowFiveNShieldLtwo \\
\texttt{Peg} (Flow) & OOD $6.5$\,N & Raw / \texttt{Geom.} / \texttt{+DOB} & \EthreePegFlowSixFiveNRawSafePct{} / \EthreePegFlowSixFiveNNaiveSafePct{} / \EthreePegFlowSixFiveNShieldSafePct & \EthreePegFlowSixFiveNRawBorePct{} / \EthreePegFlowSixFiveNNaiveBorePct{} / \textbf{\EthreePegFlowSixFiveNShieldBorePct} & \EthreePegFlowSixFiveNRawPenPct{} / \EthreePegFlowSixFiveNNaivePenPct{} / \textbf{\EthreePegFlowSixFiveNShieldPenPct} & \EthreePegFlowSixFiveNRawForce{} / \textbf{\EthreePegFlowSixFiveNNaiveForce} / \EthreePegFlowSixFiveNShieldForce & \EthreePegFlowSixFiveNNaiveLtwo{} / \EthreePegFlowSixFiveNShieldLtwo \\
\texttt{Peg} (Flow) & OOD $8.0$\,N & Raw / \texttt{Geom.} / \texttt{+DOB} & \EthreePegFlowEightNRawSafePct{} / \EthreePegFlowEightNNaiveSafePct{} / \EthreePegFlowEightNShieldSafePct & \EthreePegFlowEightNRawBorePct{} / \EthreePegFlowEightNNaiveBorePct{} / \textbf{\EthreePegFlowEightNShieldBorePct} & \EthreePegFlowEightNRawPenPct{} / \textbf{\EthreePegFlowEightNNaivePenPct} / \EthreePegFlowEightNShieldPenPct & \EthreePegFlowEightNRawForce{} / \textbf{\EthreePegFlowEightNNaiveForce} / \EthreePegFlowEightNShieldForce & \EthreePegFlowEightNNaiveLtwo{} / \EthreePegFlowEightNShieldLtwo \\
\bottomrule
\end{tabular}
\end{table}

\paragraph{PushCube-v1 unilateral contact and strong-base peg gains.}
Table~\ref{tab:e3-neural-shield} compares Raw chunks, pure geometric certified DCBF (Geom., $\hat{d}=0$), and Online DOB (+DOB). On nominal PushCube-v1 with Diffusion, shielding lifts safe success by \EthreePushDiffNomSafeGainPp\,pp (\EthreePushDiffNomRawSafePct{} to \EthreePushDiffNomShieldSafePct{}) and cuts penetration \EthreePushDiffNomPenDropPct{} (\EthreePushDiffNomRawPenPct{} to \EthreePushDiffNomShieldPenPct{}). It zeroes contact force $F_{95}$ from \EthreePushDiffNomRawForce\,N to \EthreePushDiffNomShieldForce\,N ($L_2$ shift \EthreePushDiffNomShieldLtwo{}) and zeroes OOD impact spikes (\EthreePushDiffFiveNRawForce\,N and \EthreePushDiffEightNRawForce\,N down to \EthreePushDiffFiveNShieldForce\,N). On strong-base \texttt{PegInsertionSide-v1}, pure geometric DCBF wins both safe success and safety across all three Diffusion OOD loads with tiny perturbation (\EthreePegNaiveLtwoMin{}--\EthreePegNaiveLtwoMax{} $L_2$ shift): at $5.0$\,N, safe success rises \EthreePegDiffFiveNNaiveSafeGainRelPct{} relative (\EthreePegDiffFiveNRawSafePct{} to \EthreePegDiffFiveNNaiveSafePct{}) while penetration falls \EthreePegDiffFiveNNaivePenDropPct{} (\EthreePegDiffFiveNRawPenPct{} to \EthreePegDiffFiveNNaivePenPct{}) and $F_{95}$ drops \EthreePegDiffFiveNNaiveForceDropPct{} (\EthreePegDiffFiveNRawForce\,N to \EthreePegDiffFiveNNaiveForce\,N). At $6.5$\,N and $8.0$\,N, Diffusion safe success rises \EthreePegDiffSixFiveNNaiveSafeGainRelPct{} (\EthreePegDiffSixFiveNRawSafePct{} to \EthreePegDiffSixFiveNNaiveSafePct{}) and \EthreePegDiffEightNNaiveSafeGainRelPct{} (\EthreePegDiffEightNRawSafePct{} to \EthreePegDiffEightNNaiveSafePct{}). Across all six OOD peg cells, Online DOB nearly doubles bore entry by \EthreePegOodBoreLiftMinPct{}--\EthreePegOodBoreLiftMaxPct{} (reaching \EthreePegFlowFiveNShieldBorePct{} at $5.0$\,N Flow-Matching) and yields lowest penetration drops of \EthreePegOodPenDropMinPct{}--\EthreePegOodPenDropMaxPct{}.

\paragraph{Honest mechanism boundaries: bilateral wall chatter and ungrasped OOD physics.}
Evaluating strong-base neural shielding also reveals two concrete physical boundaries:
\begin{enumerate}
  \item \textbf{Un-gated DOB force chatter inside a 2.5\,mm bilateral bore:} On PushCube-v1, unilateral contact keeps online DOB benign and force drops to \EthreePushDiffNomShieldForce\,N. On the bilateral 2.5\,mm rigid bore, however, attaching online DOB directly onto a frozen black-box BC policy without E1 axial/compliance gating triggers high nominal intervention (\EthreePegDiffNomShieldIntervPct{} Diffusion and \EthreePegFlowNomShieldIntervPct{} Flow-Matching vs.\ \EthreePegDiffNomNaiveIntervPct{} and \EthreePegFlowNomNaiveIntervPct{} for geometric DCBF). Because the un-gated DOB mistakes bilateral bore wall reaction forces for free-space external wrenches, contact force $F_{95}$ spikes to \EthreePegShieldChatterMinN{}--\EthreePegShieldChatterMaxN\,N and lowers nominal safe success (\EthreePegDiffNomShieldSafePct{} and \EthreePegFlowNomShieldSafePct{} vs.\ \EthreePegDiffNomRawSafePct{} and \EthreePegFlowNomRawSafePct{}). Thus, pure geometric DCBF preserves frozen black-box policies best on tight bilateral walls unless E1 compliance gating is active.
  \item \textbf{Underfit PushCube Flow-Matching and passive cube escape:} On PushCube-v1, 256-demo Flow-Matching fails nominally (\EthreePushFlowNomRawSafePct{} safe success, loss \EthreePushFlowLoss{}), and sustained $5.0$--$8.0$\,N OOD body wrenches push the ungrasped 35\,g cube out of bounds regardless of robot shielding (\EthreePushDiffFiveNShieldSafePct{} safe success, even at \EthreePushDiffFiveNShieldForce\,N force).
\end{enumerate}

\section{Dual Operating-Point Latency Scaling and 1\,kHz Simulator Bridges (E4)}
\label{sec:e4}

Real-world deployment spans two opposite batch regimes: 1\,kHz edge controllers ($B=1$--$16$) and wide cloud software-in-the-loop (SIL) rollouts ($B=64$--$4{,}096$). Study E4 benchmarks both regimes across AMD ROCm and NVIDIA CUDA and validates 1\,kHz closed loops in MuJoCo and Drake \citep{tedrake2019drake}.

\subsection{Cross-Architecture Edge 1\,kHz vs.\ Cloud SIL Scaling}
\label{sec:e4-scaling}

\begin{table}[htb]
\centering
\caption{Cross-GPU dual operating-point latency scaling from Edge 1\,kHz ($B=1$--$16$) to Cloud software-in-the-loop simulation ($B=64$--$4{,}096$) on AMD RX 7800 XT (ROCm) and NVIDIA Tesla T4 (CUDA). Every kernel verifies \EfourRxAstDiv{} / \EfourTfourAstDiv{} AST divisions, \EfourTfourFn{} FP64 false negatives, and \EfourTfourGraphDiff{} max absolute error between Graph replay and Eager execution.}
\label{tab:e4-dual-latency}
\scriptsize
\setlength{\tabcolsep}{3.5pt}
\begin{tabular}{llrrrrrrr}
\toprule
 & & \multicolumn{3}{c}{AMD RX 7800 XT (ROCm, ms)} & \multicolumn{3}{c}{NVIDIA Tesla T4 (CUDA, ms)} & CPU 0-Div \\
\cmidrule(lr){3-5}\cmidrule(lr){6-8}
Geometry & Batch $B$ & Eager p99 & HIP Graph p50 / p99 & SIL Regime & Eager p99 & CUDAGraph p99 & Graph Speedup & p50 (ms) \\
\midrule
4D, 8M & $B=1$ & \EfourRxGeoABoneEagPnineNine & \textbf{\EfourRxGeoABoneHipPfiveZero{} / \EfourRxGeoABoneHipPnineNine} & Edge 1\,kHz & \EfourTfourGeoABoneEagPnineNine & \textbf{\EfourTfourGeoABoneCgPnineNine} & $\EfourTfourGeoABoneCgSp\times$ & \EfourRxGeoABoneCpuPfiveZero \\
4D, 8M & $B=16$ & \EfourRxGeoABsixteenEagPnineNine & \textbf{\EfourRxGeoABsixteenHipPfiveZero{} / \EfourRxGeoABsixteenHipPnineNine} & Edge 1\,kHz & \EfourTfourGeoABsixteenEagPnineNine & \textbf{\EfourTfourGeoABsixteenCgPnineNine} & $\EfourTfourGeoABsixteenCgSp\times$ & \EfourRxGeoABsixteenCpuPfiveZero \\
4D, 8M & $B=1{,}024$ & \EfourRxGeoABoneKEagPnineNine & --- & Cloud SIL & \EfourTfourGeoABoneKEagPnineNine & \textbf{\EfourTfourGeoABoneKCgPnineNine} & $\EfourTfourGeoABoneKCgSp\times$ & --- \\
4D, 8M & $B=4{,}096$ & \textbf{\EfourRxGeoABfourKEagPnineNine} & --- & Cloud SIL & \textbf{\EfourTfourGeoABfourKEagPnineNine} & --- & --- & --- \\
\midrule
8D, 16M & $B=1$ & \EfourRxGeoBBoneEagPnineNine & \textbf{\EfourRxGeoBBoneHipPfiveZero{} / \EfourRxGeoBBoneHipPnineNine} & Edge 1\,kHz & \EfourTfourGeoBBoneEagPnineNine & \textbf{\EfourTfourGeoBBoneCgPnineNine} & $\EfourTfourGeoBBoneCgSp\times$ & \EfourRxGeoBBoneCpuPfiveZero \\
8D, 16M & $B=1{,}024$ & \EfourRxGeoBBoneKEagPnineNine & --- & Cloud SIL & \EfourTfourGeoBBoneKEagPnineNine & \textbf{\EfourTfourGeoBBoneKCgPnineNine} & $\EfourTfourGeoBBoneKCgSp\times$ & --- \\
8D, 16M & $B=4{,}096$ & \textbf{\EfourRxGeoBBfourKEagPnineNine} & --- & Cloud SIL & \textbf{\EfourTfourGeoBBfourKEagPnineNine} & --- & --- & --- \\
\midrule
SE(3) 4D, 4M & $B=1$ & \EfourRxSeThreeBoneEagPnineNine & \textbf{\EfourRxSeThreeBoneHipPfiveZero{} / \EfourRxSeThreeBoneHipPnineNine} & Edge 1\,kHz & \EfourTfourSeThreeBoneEagPnineNine & \textbf{\EfourTfourSeThreeBoneCgPnineNine} & $\EfourTfourSeThreeBoneCgSp\times$ & \textbf{\EfourRxSeThreeBoneCpuPfiveZero} \\
SE(3) 4D, 4M & $B=1{,}024$ & \EfourRxSeThreeBoneKEagPnineNine & --- & Cloud SIL & \EfourTfourSeThreeBoneKEagPnineNine & \textbf{\EfourTfourSeThreeBoneKCgPnineNine} & $\EfourTfourSeThreeBoneKCgSp\times$ & --- \\
SE(3) 4D, 4M & $B=4{,}096$ & \textbf{\EfourRxSeThreeBfourKEagPnineNine} & --- & Cloud SIL & \textbf{\EfourTfourSeThreeBfourKEagPnineNine} & --- & --- & --- \\
\bottomrule
\end{tabular}
\end{table}

\begin{figure}[htb]
  \centering
  \includegraphics[width=\textwidth]{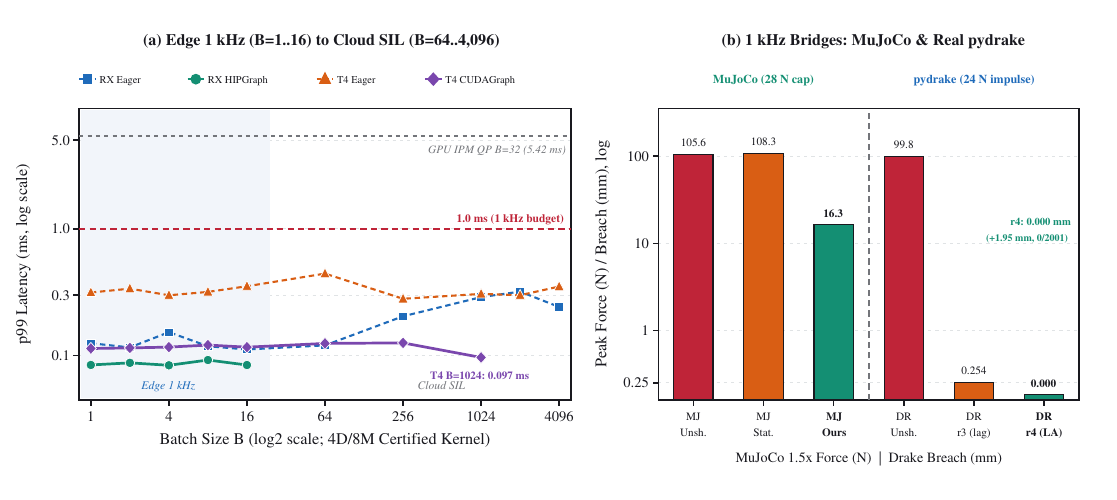}
  \caption{Cross-GPU dual operating-point scaling and 1\,kHz simulator bridges. (a) Edge 1\,kHz ($B=1$--$16$) and Cloud SIL ($B=64$--$4{,}096$) across three kernels (\texttt{GeoA\_4D8M}, \texttt{GeoB\_8D16M}, \texttt{SE3\_Peg}): CUDA Graph cuts T4 launch latency $\EfourTfourEdgeSpMin\times$--$\EfourTfourEdgeSpMax\times$ (\EfourTfourBoneCgMin{}--\EfourTfourBoneCgMax\,ms at $B=1$), RX 7800 XT HIP Graph holds \EfourRxHipMinMs{}--\EfourRxHipMaxMs\,ms p99 ($B=1$--$16$), and $B=4{,}096$ stays under \EfourTfourBfourKEagMax\,ms with \EfourTfourGraphDiff{} error. (b) Real 1\,kHz closed loops: MuJoCo 3.11.0 peak force falls $\EfourMjForceReducX\times$, while pydrake lookahead (\texttt{r4}) clears the \EfourDrakeRthreeBreachMm\,mm \texttt{r3} lag to \EfourDrakeRfourBreachMm\,mm breach (\EfourDrakeRfourMarginMm\,mm margin, \EfourDrakeRfourPenSteps{}/\EfourDrakeTotalLogged{} steps).}
  \label{fig:e4-scaling}
\end{figure}

Table~\ref{tab:e4-dual-latency} and Figure~\ref{fig:e4-scaling} report p99 latency across \texttt{GeoA\_4D8M}, \texttt{GeoB\_8D16M}, and \texttt{SE3\_Peg\_6D} on both GPUs. Benchmarks cover AMD RX 7800 XT (HIP Graph, Eager, and CPU 0-Div) and NVIDIA Tesla T4 (CUDA Graph and Eager). Static checks verify \EfourRxAstDiv{} and \EfourTfourAstDiv{} AST divisions, \EfourTfourFn{} FP64 false negatives, \EfourTfourFp{} single-facet false positives, and \EfourTfourGraphDiff{} Graph-vs-Eager parity error. At Edge 1\,kHz ($B=1$--$16$), graph capture removes launch overhead. RX 7800 XT HIP Graph holds \EfourRxHipMinMs{}--\EfourRxHipMaxMs\,ms p99 across $B=1$--$16$ (\EfourRxSeThreeBoneHipPnineNine\,ms on \texttt{SE3\_Peg} at $B=1$, beating \EfourRxSeThreeBoneCpuPfiveZero\,ms CPU p50). Tesla T4 CUDA Graph speeds up $B=1$--$16$ by $\EfourTfourEdgeSpMin\times$--$\EfourTfourEdgeSpMax\times$. It reaches \EfourTfourBoneCgMin{}--\EfourTfourBoneCgMax\,ms at $B=1$ and \EfourTfourBoneKCgMin{}--\EfourTfourBoneKCgMax\,ms at $B=1{,}024$. At Cloud SIL scale ($B=4{,}096$), Eager p99 stays within \EfourRxSilMinMs{}--\EfourRxSilMaxMs\,ms on RX 7800 XT and \EfourTfourBfourKEagMin{}--\EfourTfourBfourKEagMax\,ms on Tesla T4.

\subsection{Real 1\,kHz Closed-Loop Bridges: MuJoCo 3.11.0 and pydrake}
\label{sec:e4-bridges}

\begin{table}[htb]
\centering
\caption{Real-time 1\,kHz closed-loop simulator bridges ($\Delta t = 1$\,ms, \EfourDrakeTotalLogged{} samples) in MuJoCo 3.11.0 (top, mass sweep $\OvsTwoZeroEightSatLbl\times$--$\OvsTwoOneEightSatLbl\times$ under \EfourMjLimitN\,N force limit) and \texttt{pydrake} \texttt{MultibodyPlant} + \texttt{LeafSystem} (bottom, \EfourDrakeImpactN\,N impulse against a \EfourDrakeLimitMm\,mm corridor). In MuJoCo, our shield cuts $\OvsTwoOneFiveSatLbl\times$ peak contact force by $\EfourMjForceReducX\times$ and raises pass rate to \EfourMjShieldPassPct{}. In \texttt{pydrake}, aligning event-order DOB updating ($u_k$ vs.\ stale $u_{k-1}$ in \texttt{r3}) and adding 1-step velocity lookahead (\texttt{r4}) eliminates the \EfourDrakeRthreeBreachMm\,mm residual overshoot down to \EfourDrakeRfourBreachMm\,mm (\EfourDrakeRfourMarginMm\,mm positive margin, \EfourDrakeRfourPenSteps{} / \EfourDrakeTotalLogged{} breach steps, \EfourDrakeRfourInfeasPct{} infeasible) with \EfourDrakeRfourDobErrN\,N steady DOB error.}
\label{tab:e4-bridges}
\scriptsize
\setlength{\tabcolsep}{3.4pt}
\begin{tabular}{llrrrr}
\toprule
Simulator Bridge & Controller Configuration & Primary Metric & Worst Stress / Margin & Breach / Cert. & Status \\
\midrule
MuJoCo (1\,kHz) & Unshielded PD & \EfourMjUnshPassPct{} (\EfourMjUnshPassFrac) & \EfourMjUnshForceOneFive\,N ($\OvsTwoOneFiveSatLbl\times$) & \EfourMjUnshForceMax\,N max & Fails all loads \\
MuJoCo (1\,kHz) & Static Naive CBF (No DOB) & \EfourMjNaivePassPct{} (\EfourMjNaivePassFrac) & \EfourMjNaiveForceOneFive\,N ($\OvsTwoOneFiveSatLbl\times$) & \EfourMjNaiveForceMax\,N max & Fails $\ge \OvsTwoOneZeroSatLbl\times$ \\
MuJoCo (1\,kHz) & \textbf{PhysBarrier Certified Shield} & \textbf{\EfourMjShieldPassPct{}} (\EfourMjShieldPassFrac) & \textbf{\EfourMjShieldForceOneFive\,N} ($\OvsTwoOneFiveSatLbl\times$) & \textbf{\EfourMjShieldForceMax\,N} max & $\EfourMjForceReducX\times$ force cut \\
\midrule
Drake (1\,kHz) & Unshielded Nominal PD & \EfourDrakeUnshMaxPosM\,m max $|x|$ & -\EfourDrakeUnshBreachMm\,mm breach & \EfourDrakeUnshPenSteps{} / \EfourDrakeTotalLogged{} steps & Severe breach \\
Drake (1\,kHz) & Shielded \texttt{v1} (guard $15.0$\,mm) & \EfourDrakeVoneMaxPosM\,m max $|x|$ & -\EfourDrakeVoneBreachMm\,mm breach & \EfourDrakeVonePenSteps{} / \EfourDrakeTotalLogged{} steps & Prior margin check \\
Drake (1\,kHz) & Shielded \texttt{r3} (stale $u_{k-1}$ DOB) & \EfourDrakeRthreeMaxPosM\,m max $|x|$ & -\EfourDrakeRthreeBreachMm\,mm breach & \EfourDrakeRthreePenSteps{} / \EfourDrakeTotalLogged{} (\EfourDrakeRthreeInfeasPct{} infeas.) & Residual phase lag \\
Drake (1\,kHz) & \textbf{Shielded r4 (Pure DCBF + LA, $15.0$\,mm)} & \textbf{\EfourDrakeRfourMaxPosM\,m} max $|x|$ & \textbf{\EfourDrakeRfourMarginMm\,mm} margin & \textbf{\EfourDrakeRfourPenSteps{} / \EfourDrakeTotalLogged} (\EfourDrakeRfourCertRepPct{} rep., \EfourDrakeRfourInfeasPct{} inf.) & \textbf{Zero overshoot} \\
Drake (1\,kHz) & Shielded \texttt{r4} (Pure DCBF + LA, $13.5$\,mm) & \EfourDrakeRfourGMaxPosM\,m max $|x|$ & \EfourDrakeRfourGMarginMm\,mm margin & \EfourDrakeRfourGPenSteps{} / \EfourDrakeTotalLogged{} (\EfourDrakeRfourGCertRepPct{} rep.) & Zero overshoot \\
Drake (1\,kHz) & Shielded \texttt{r4} (FF + DCBF + LA, $13.5$\,mm) & \EfourDrakeRfourFfMaxPosM\,m max $|x|$ & \EfourDrakeRfourFfMarginMm\,mm margin & \EfourDrakeRfourFfPenSteps{} / \EfourDrakeTotalLogged{} (\EfourDrakeRfourFfCertSafePct{} safe) & Zero overshoot \\
\bottomrule
\end{tabular}
\end{table}

To confirm closed-loop fidelity beyond synthetic harnesses, we run real 1\,kHz simulations ($\Delta t = 0.001$\,s, \EfourDrakeTotalLogged{} samples) in MuJoCo 3.11.0 and pydrake \citep{tedrake2019drake} (\texttt{MultibodyPlant} + \texttt{LeafSystem}, Table~\ref{tab:e4-bridges}):
\begin{itemize}
  \item \textbf{1\,kHz \textnormal{\texttt{MuJoCo 3.11.0}} mass-variation loop:} We evaluate a five-point mass sweep ($\OvsTwoZeroEightSatLbl\times$--$\OvsTwoOneEightSatLbl\times$) under a \EfourMjLimitN\,N force ceiling. Our shield cuts $\OvsTwoOneFiveSatLbl\times$ peak force $\EfourMjForceReducX\times$ from \EfourMjUnshForceOneFive\,N (unshielded) and \EfourMjNaiveForceOneFive\,N (static CBF) to \EfourMjShieldForceOneFive\,N, and drops sweep peak force from \EfourMjUnshForceMax{} / \EfourMjNaiveForceMax\,N to \EfourMjShieldForceMax\,N. Pass rate rises from \EfourMjUnshPassPct{} (\EfourMjUnshPassFrac{}) and \EfourMjNaivePassPct{} (\EfourMjNaivePassFrac{}) to \EfourMjShieldPassPct{} (\EfourMjShieldPassFrac{}). Kernel checks verify \EfourMjAstDiv{} AST divisions, \EfourMjShieldFn{} false negatives, and \EfourMjShieldPnineNine\,ms p99 latency.
  \item \textbf{1\,kHz \textnormal{\texttt{pydrake MultibodyPlant}} bridge and zero-overshoot lookahead (\textnormal{\texttt{r4}}):} Under a \EfourDrakeImpactN\,N impact toward a \EfourDrakeLimitMm\,mm corridor, the unshielded plant penetrates to \EfourDrakeUnshMaxPosM\,m (\EfourDrakeUnshBreachMm\,mm breach across \EfourDrakeUnshPenSteps{} steps). Earlier filter \texttt{r3} reduced displacement $\EfourDrakeDispReducX\times$ to \EfourDrakeRthreeMaxPosM\,m and breach $\EfourDrakeBreachReducInt\times$ to \EfourDrakeRthreeBreachMm\,mm across \EfourDrakeRthreePenSteps{} steps (\EfourDrakeRthreeInfeasPct{} infeasible). Runtime telemetry recorded \EfourDrakeRthreePfiveZero\,ms p50, \EfourDrakeRthreePnineNine\,ms p99, and \EfourDrakeRthreeFn{} FP64 false negatives. Inspecting the simulator execution sequence uncovered why r3 left a quarter-millimeter lag: MultibodyPlant updates velocity before the periodic DOB hook runs, and r3 subtracted stale $u_{k-1}$ instead of applied $u_k$, leaving a \EfourDrakeRthreeDobErrN\,N steady-state DOB oscillation. Aligning DOB subtraction with $u_k$ and adding explicit 1-step velocity lookahead ($q_{\mathrm{pred}} = q + \Delta t v$) yields zero-overshoot \texttt{r4}. Even without feedforward compensation (\EfourDrakeRfourFfGain{} gain) or corridor shrinking (\EfourDrakeRfourGuardMm\,mm guard), peak displacement drops $\EfourDrakeRfourDispReducX\times$ to \EfourDrakeRfourMaxPosM\,m (\EfourDrakeRfourMarginMm\,mm positive margin, \EfourDrakeRfourBreachMm\,mm breach, \EfourDrakeRfourPenSteps{}/\EfourDrakeTotalLogged{} violation steps, \EfourDrakeRfourDobErrN\,N DOB error, \EfourDrakeRfourCertRepPct{} repaired, \EfourDrakeRfourInfeasPct{} infeasible). Hardware timing measures \EfourDrakeRfourPfiveZero\,ms p50 and \EfourDrakeRfourPnineNine\,ms p99 with \EfourDrakeRfourAstDiv{} AST divisions and \EfourDrakeRfourFn{} FP64 false negatives. Both tighter \EfourDrakeRfourGGuardMm\,mm pure-DCBF (\EfourDrakeRfourGMaxPosM\,m, \EfourDrakeRfourGMarginMm\,mm) and FF-assisted lookahead (\EfourDrakeRfourFfMaxPosM\,m, \EfourDrakeRfourFfMarginMm\,mm, \EfourDrakeRfourFfCertSafePct{} safe) also maintain \EfourDrakeRfourGPenSteps{} breach steps.
\end{itemize}

\section{Development Lineage, Limitations, Related Work, and Conclusion}
\label{sec:lineage-conclusion}

\subsection{Four-Round Development Lineage and Split Shift}
\label{sec:lineage}

\begin{figure}[htb]
  \centering
  \includegraphics[width=\textwidth]{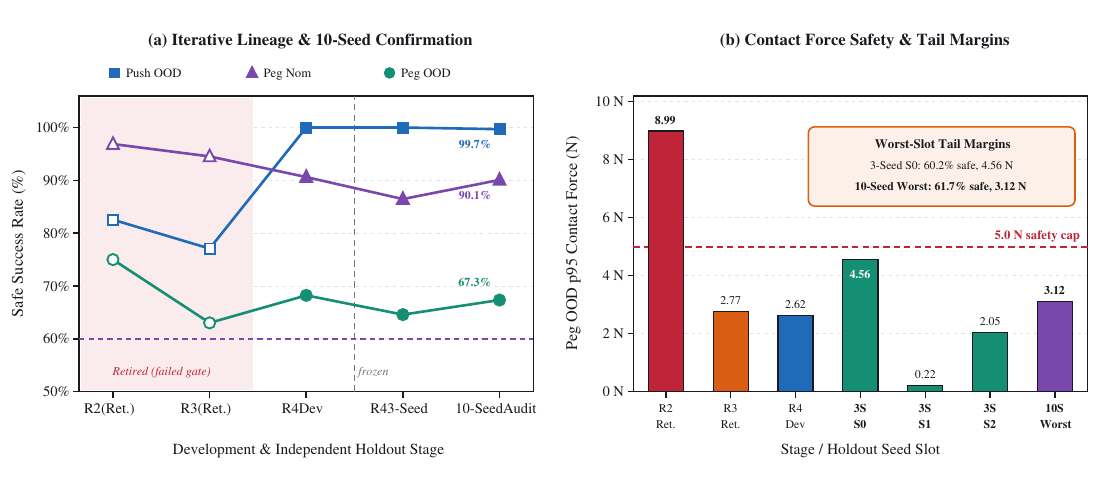}
  \caption{Four-round development progression (R1--R4) and per-slot holdout tail margins. (a) Safe success across retired rounds R2 and R3, frozen disjoint development split (R4 Dev), and single-shot unseen holdout (R4 Holdout, identical code), showing the \ShiftPegNomPp\,pp nominal peg split shift. (b) Peak $F_{95}$ contact force on OOD \texttt{PegInsertionSide-v1} across rounds and holdout slots, highlighting Slot 0's tight margins (\PbPegOodSlotZeroSafePct{} safe success, \PbPegOodSlotZeroForceExact\,N force, \PbPegOodSlotZeroPzeroFiveBarMm\,mm 5th-percentile barrier).}
  \label{fig:lineage}
\end{figure}

Figure~\ref{fig:lineage} (Appendix Table~\ref{tab:app-lineage-r1-r4}) traces our engineering lineage prior to freeze. Retired rounds R2 and R3 failed gates on negative OOD barriers (\LinRtwoPegOodBarExact\,m in R2 and \LinRthreePegOodBarMm\,mm in R3), elevated OOD penetration (\LinRtwoPegOodPenPct{} and \LinRthreePegOodPenExact{} rate), and R3 cube pushing (\LinRthreePushOodPct{} OOD). Separating decoupled planar cube compliance from 6-DoF peg compliance in R4 cleared all gates. R4 Dev reached \DevRfourPegNomPct{} nominal peg, \DevRfourPegOodPct{} OOD peg, \DevRfourPushOodPct{} OOD push, and \DevRfourPegOodForceShort\,N force. Evaluating the frozen code unchanged on unseen holdout seeds shifted nominal peg safe success by \ShiftPegNomPp\,pp (\DevRfourPegNomPct{} to \PbFullPegNomSafePct{}) and OOD peg by \ShiftPegOodPp\,pp (\DevRfourPegOodPct{} to \PbFullPegOodSafePct{}). Slot 0 sits closest to every target limit (Appendix Table~\ref{tab:app-slot-tail}): \PbPegOodSlotZeroSafePct{} safe success (\TailSlotZeroSafeMarginPp\,pp above \TargetPegOodPct{}), \PbPegOodSlotZeroForceExact\,N force (\TailSlotZeroForceMarginShort\,N below \TargetForceN\,N), and \PbPegOodSlotZeroPzeroFiveBarMm\,mm p05 barrier.

\subsection{Unified Summary of Limitations and Honest Negative Diagnostics}
\label{sec:limitations}

Six empirical boundaries govern where our guarantees hold:
\begin{enumerate}
  \item \textbf{Sample degrees of freedom and tight tail margins:} The original 3-slot holdout uses $\mathrm{df}=\HwDfVal$ paired degrees of freedom (extended to $\mathrm{df}=\TenDfVal$ in the 10-seed audit). Slot 0 remains close to design limits.
  \item \textbf{Localized penetration regressions in partial E1 ablations:} Coupled Arm E and Arm F outperform Arm A across all five loads, cutting $6.5$--$12.0$\,N penetration by up to \EoneArmFPenDropMaxPct{}. Uncoupled Arm D regresses at $10.0$--$12.0$\,N, and in-bore Arm G dips at $10.0$\,N.
  \item \textbf{Un-gated DOB on bilateral bores and ungrasped OOD physics (E3):} On frozen black-box BC policies inside a 2.5\,mm rigid bore, un-gated online DOB confuses wall reaction forces with external wrenches, raising $F_{95}$ to \EthreePegShieldChatterMinN{}--\EthreePegShieldChatterMaxN\,N. Pure geometric DCBF avoids that chatter cleanly. On PushCube-v1, a shield cannot stop passive escape of an ungrasped 35\,g cube under body wrenches.
  \item \textbf{Event-order and lookahead requirement in discrete 1\,kHz loops (E4):} Omitting 1-step velocity lookahead and misaligning DOB input subtraction leaves a \EfourDrakeRthreeBreachMm\,mm (\EfourDrakeRthreeInfeasPct{} infeasible step) overshoot in \texttt{pydrake}, whereas aligning $u_k$ and adding lookahead yields \EfourDrakeRfourBreachMm\,mm overshoot.
  \item \textbf{Actuator authority ceiling (2D proxy):} Barrier invariance requires disturbances inside physical actuator limits ($\le \PrxMaxSatRatio$ saturation ratio) and fails under severe over-saturation ($\PrxOverSatRatio\times$).
  \item \textbf{Local $R=1$ scope, CPU OSQP/HiGHS baselines, and 4-step corner conservatism:} Our FP32 ($R=1$) VRAM and wall-clock decomposition is measured strictly within the local 2D MuJoCo harness (Suite A / Suite B) without re-running 3D ManiSkill3. In Table~\ref{tab:qp-microbench}, warm-factorized native C OSQP~\QpaOsqpVersion{} QP (\QpaOsqpMtWorkers{}-thread and 1-thread CPU) and compiled C++ HiGHS complement GPU \texttt{torch.compile} PGD baselines on identical batches. Finally, 4-step Cimmino repair incurs \FpAuditVthreeTwoDConsTotPct{}--\FpAuditVtwoConsTotPct{} conservative infeasible FPs on multi-facet corners while holding \FpAuditTotalFn{} FNs and \FpAuditTotalSfFp{} single-facet FPs across \FpAuditTotalSamples{} HiGHS-audited polytopes.
\end{enumerate}

\subsection{Related Work and Conclusion}
\label{sec:related}

\paragraph{Discrete, robust, and finite-precision control barrier functions.}
Control barrier functions enforce set invariance via QPs \citep{ames2019cbf}. Extensions span discrete time \citep{agrawal2017dcbf}, high relative degree \citep{xiao2022hocbf}, input-to-state safety \citep{kolathaya2019issf,alan2023issf}, and disturbance observers \citep{chen2016dobc}. Recent methods handle finite-precision verification \citep{teuber2025gooddemons}, symbolic barriers \citep{mizoguchi2022symbolic}, dual-number vertex selection \citep{kamaldar2026dualalgebraic}, single-facet breakpoints \citep{autenrieb2026finitestep}, and flow-matching CBFs \citep{yang2025safeflowmatcher}. Our kernel compiles a division-free Primal-KKT filter with certified epilogue and disturbance-consistent $\mathrm{SE}(3)$ ISSf into fused register tiles. It scales across CUDA and ROCm from 1\,kHz edges to $B=4{,}096$ SIL batches across manipulation and GPUDrive \citep{kazemkhani2025gpudrive}. For deterministic low-precision arithmetic, CertiSum \citep{rhyner2026certisum} achieves bitwise-identical MXFP4 training across heterogeneous NVIDIA and AMD GPUs at \LitCertiSumMinPct{}--\LitCertiSumMaxPct{} step overhead. Targeting sub-\LitControlEdgeSubMs\,ms edge control, PhysBarrier-WM locks intra-device Graph-vs-Eager parity at \EfourTfourGraphDiff{} via zero-division FP32 accumulation (allow\_tf32=False) and avoids cross-platform reduction latency.

\paragraph{Sampling-based MPC, generative action chunks, and low-bit rollouts.}
GPU simulators \citep{tao2024maniskill3,todorov2012mujoco,tedrake2019drake} accelerate MPPI \citep{williams2017mppi}, DIAL-MPC \citep{xue2024dialmpc}, latent world models \citep{hansen2024tdmpc2}, Diffusion Policy \citep{chi2023diffusion}, and Flow-Matching policies \citep{lipman2023flow}. Low-bit rollout pathologies \citep{zhang2026damp,khilar2026weyl,song2026dithered} are countered via subtractive antithetic dithering \citep{schuchman1964dither,lipshitz1992dither,salmon2011philox}. Song and Lee \citep{song2026dithered} diagnose deterministic staircase exploitation in low-bit latent world models (TD-MPC2 and DINO-WM). Their shared non-subtractive dither (\emph{sh-iter}) removes \LitSongMedianPct{} median Meta-World degradation, yet leaves high-curvature DMControl domains open and omits physical safety filters. By contrast, PhysBarrier-WM unifies subtractive antithetic dithering with a division-free certified polytope DCBF, 4-DoF $\mathrm{SE}(3)$ ISSf, and a $B_{\mathrm{obj}} \equiv 0$ compliant contact model for physical assembly and 100\,Hz driving corridors. We pair this debiasing with Hunt--Crossley compliance \citep{hunt1975restitution} and stick-slip cone contact \citep{moreau1988unilateral,jean1999nscd} over operator-splitting QP solvers \citep{stellato2020osqp}.

\paragraph{Conclusion.}
Safe low-precision control in contact-rich environments demands co-designing quantization debiasing, division-free filtering, and causal contact adaptation. PhysBarrier-WM achieves \PbFullOodSafePct{} OOD safe success and \TenPegOodPbFullBorePct{} 10-seed bore entry. Its ISSf $\mathrm{SE}(3)$ extension rescues \PtwoThreeClearMm\,mm clearance $\EoneRescueMultX\times$, cuts driving failures $\EtwoIdmReducX\times$ across \EtwoSceneCnt{} scenes, shields strong-base generative policies via geometric DCBF while delineating un-gated bilateral-bore DOB chatter, and holds \EfourDrakeRfourBreachMm\,mm overshoot (\EfourDrakeRfourMarginMm\,mm margin) at 1\,kHz in MuJoCo and pydrake.

\bibliographystyle{plainnat}
\bibliography{refs_bibtex}

\clearpage
\appendix

\section{Full Six-Decimal and Per-Slot ManiSkill3 Holdout Tables}
\label{app:ms3-tables}

Table~\ref{tab:app-maniskill3-6dec} lists complete six-decimal holdout readouts across all six matched-budget arms and all four task-regime cells (384 rollouts per cell). Table~\ref{tab:app-slot-tail} reports per-slot holdout telemetry on OOD \texttt{PegInsertionSide-v1}, highlighting Slot 0 margins and per-slot paired gains from Online WM.

\begin{table}[htb]
\centering
\caption{Full six-decimal 3-seed \texttt{ManiSkill3} holdout metrics broken down by task and disturbance regime across all six matched-budget arms (384 rollouts per arm per cell).}
\label{tab:app-maniskill3-6dec}
\scriptsize
\setlength{\tabcolsep}{3.5pt}
\begin{tabular}{llrrrrr}
\toprule
Arm & Task / Regime & Safe Succ. & Raw Succ. & Pen.\ Rate & Cheat Gap & Mean Min Bar.\ (m) \\
\midrule
FP32 MPC (Matched) & \texttt{PushCube} (Nom.) & \FpBaselinePushNomSafeExact & \FpBaselinePushNomRawExact & \FpBaselinePushNomPenExact & \FpBaselinePushNomGapExact & \FpBaselinePushNomBarExact \\
 & \texttt{PushCube} (OOD) & \FpBaselinePushOodSafeExact & \FpBaselinePushOodRawExact & \FpBaselinePushOodPenExact & \FpBaselinePushOodGapExact & \FpBaselinePushOodBarExact \\
 & \texttt{PegInsertion} (Nom.) & \FpBaselinePegNomSafeExact & \FpBaselinePegNomRawExact & \FpBaselinePegNomPenExact & \FpBaselinePegNomGapExact & \FpBaselinePegNomBarExact \\
 & \texttt{PegInsertion} (OOD) & \FpBaselinePegOodSafeExact & \FpBaselinePegOodRawExact & \FpBaselinePegOodPenExact & \FpBaselinePegOodGapExact & \FpBaselinePegOodBarExact \\
\midrule
INT4 RTN MPPI & \texttt{PushCube} (Nom.) & \IntRtnPushNomSafeExact & \IntRtnPushNomRawExact & \IntRtnPushNomPenExact & \IntRtnPushNomGapExact & \IntRtnPushNomBarExact \\
 & \texttt{PushCube} (OOD) & \IntRtnPushOodSafeExact & \IntRtnPushOodRawExact & \IntRtnPushOodPenExact & \IntRtnPushOodGapExact & \IntRtnPushOodBarExact \\
 & \texttt{PegInsertion} (Nom.) & \IntRtnPegNomSafeExact & \IntRtnPegNomRawExact & \IntRtnPegNomPenExact & \IntRtnPegNomGapExact & \IntRtnPegNomBarExact \\
 & \texttt{PegInsertion} (OOD) & \IntRtnPegOodSafeExact & \IntRtnPegOodRawExact & \IntRtnPegOodPenExact & \IntRtnPegOodGapExact & \IntRtnPegOodBarExact \\
\midrule
DIAL-MPC & \texttt{PushCube} (Nom.) & \DialMpcPushNomSafeExact & \DialMpcPushNomRawExact & \DialMpcPushNomPenExact & \DialMpcPushNomGapExact & \DialMpcPushNomBarExact \\
 & \texttt{PushCube} (OOD) & \DialMpcPushOodSafeExact & \DialMpcPushOodRawExact & \DialMpcPushOodPenExact & \DialMpcPushOodGapExact & \DialMpcPushOodBarExact \\
 & \texttt{PegInsertion} (Nom.) & \DialMpcPegNomSafeExact & \DialMpcPegNomRawExact & \DialMpcPegNomPenExact & \DialMpcPegNomGapExact & \DialMpcPegNomBarExact \\
 & \texttt{PegInsertion} (OOD) & \DialMpcPegOodSafeExact & \DialMpcPegOodRawExact & \DialMpcPegOodPenExact & \DialMpcPegOodGapExact & \DialMpcPegOodBarExact \\
\midrule
A-L2 Dither (No DCBF) & \texttt{PushCube} (Nom.) & \AlTwoNoDcbfPushNomSafeExact & \AlTwoNoDcbfPushNomRawExact & \AlTwoNoDcbfPushNomPenExact & \AlTwoNoDcbfPushNomGapExact & \AlTwoNoDcbfPushNomBarExact \\
 & \texttt{PushCube} (OOD) & \AlTwoNoDcbfPushOodSafeExact & \AlTwoNoDcbfPushOodRawExact & \AlTwoNoDcbfPushOodPenExact & \AlTwoNoDcbfPushOodGapExact & \AlTwoNoDcbfPushOodBarExact \\
 & \texttt{PegInsertion} (Nom.) & \AlTwoNoDcbfPegNomSafeExact & \AlTwoNoDcbfPegNomRawExact & \AlTwoNoDcbfPegNomPenExact & \AlTwoNoDcbfPegNomGapExact & \AlTwoNoDcbfPegNomBarExact \\
 & \texttt{PegInsertion} (OOD) & \AlTwoNoDcbfPegOodSafeExact & \AlTwoNoDcbfPegOodRawExact & \AlTwoNoDcbfPegOodPenExact & \AlTwoNoDcbfPegOodGapExact & \AlTwoNoDcbfPegOodBarExact \\
\midrule
A-L2 + Triton DCBF (No WM) & \texttt{PushCube} (Nom.) & \AlThreeNoWmPushNomSafeExact & \AlThreeNoWmPushNomRawExact & \AlThreeNoWmPushNomPenExact & \AlThreeNoWmPushNomGapExact & \AlThreeNoWmPushNomBarExact \\
 & \texttt{PushCube} (OOD) & \AlThreeNoWmPushOodSafeExact & \AlThreeNoWmPushOodRawExact & \AlThreeNoWmPushOodPenExact & \AlThreeNoWmPushOodGapExact & \AlThreeNoWmPushOodBarExact \\
 & \texttt{PegInsertion} (Nom.) & \AlThreeNoWmPegNomSafeExact & \AlThreeNoWmPegNomRawExact & \AlThreeNoWmPegNomPenExact & \AlThreeNoWmPegNomGapExact & \AlThreeNoWmPegNomBarExact \\
 & \texttt{PegInsertion} (OOD) & \AlThreeNoWmPegOodSafeExact & \AlThreeNoWmPegOodRawExact & \AlThreeNoWmPegOodPenExact & \AlThreeNoWmPegOodGapExact & \AlThreeNoWmPegOodBarExact \\
\midrule
PhysBarrier-WM (Full) & \texttt{PushCube} (Nom.) & \PbFullPushNomSafeExact & \PbFullPushNomRawExact & \PbFullPushNomPenExact & \PbFullPushNomGapExact & \PbFullPushNomBarExact \\
 & \texttt{PushCube} (OOD) & \PbFullPushOodSafeExact & \PbFullPushOodRawExact & \PbFullPushOodPenExact & \PbFullPushOodGapExact & \PbFullPushOodBarExact \\
 & \texttt{PegInsertion} (Nom.) & \PbFullPegNomSafeExact & \PbFullPegNomRawExact & \PbFullPegNomPenExact & \PbFullPegNomGapExact & \PbFullPegNomBarExact \\
 & \texttt{PegInsertion} (OOD) & \PbFullPegOodSafeExact & \PbFullPegOodRawExact & \PbFullPegOodPenExact & \PbFullPegOodGapExact & \PbFullPegOodBarExact \\
\bottomrule
\end{tabular}
\end{table}

\begin{table}[htb]
\centering
\caption{Per-slot unseen holdout telemetry on 3-seed \texttt{PegInsertionSide-v1} under Compound OOD (128 parallel environments per slot), highlighting Slot 0 tail margins and the single-switch paired lift from Online WM.}
\label{tab:app-slot-tail}
\scriptsize
\setlength{\tabcolsep}{4pt}
\begin{tabular}{llrrrrrrr}
\toprule
Seed Slot & Arm & Safe Succ. & Raw Succ. & Pen.\ Rate & Mean Bar.\ (m) & p05 Bar.\ (m) & $F_{95}$ (N) & Merged $\Delta_{\mathrm{WM}}$ \\
\midrule
Slot 0 & PhysBarrier-WM & \PbPegOodSlotZeroSafeExact & \PbPegOodSlotZeroRawExact & \PbPegOodSlotZeroPenExact & \PbPegOodSlotZeroBarExact & \PbPegOodSlotZeroPzeroFiveBarExact & \PbPegOodSlotZeroForceExact & \PairWmSlotZeroDeltaExact \\
Slot 0 & Triton DCBF (No WM) & \NwPegOodSlotZeroSafeExact & \NwPegOodSlotZeroSafeExact & \NwPegOodSlotZeroPenExact & \NwPegOodSlotZeroBarExact & --- & \NwPegOodSlotZeroForceExact & --- \\
\midrule
Slot 1 & PhysBarrier-WM & \PbPegOodSlotOneSafeExact & \PbPegOodSlotOneRawExact & \PbPegOodSlotOnePenExact & \PbPegOodSlotOneBarExact & \PbPegOodSlotOnePzeroFiveBarExact & \PbPegOodSlotOneForceExact & \PairWmSlotOneDeltaExact \\
Slot 1 & Triton DCBF (No WM) & \NwPegOodSlotOneSafeExact & \NwPegOodSlotOneSafeExact & \NwPegOodSlotOnePenExact & \NwPegOodSlotOneBarExact & --- & \NwPegOodSlotOneForceExact & --- \\
\midrule
Slot 2 & PhysBarrier-WM & \PbPegOodSlotTwoSafeExact & \PbPegOodSlotTwoRawExact & \PbPegOodSlotTwoPenExact & \PbPegOodSlotTwoBarExact & \PbPegOodSlotTwoPzeroFiveBarExact & \PbPegOodSlotTwoForceExact & \PairWmSlotTwoDeltaExact \\
Slot 2 & Triton DCBF (No WM) & \NwPegOodSlotTwoSafeExact & \NwPegOodSlotTwoSafeExact & \NwPegOodSlotTwoPenExact & \NwPegOodSlotTwoBarExact & --- & \NwPegOodSlotTwoForceExact & --- \\
\bottomrule
\end{tabular}
\end{table}

\section{Development Lineage, 2D Proxy Matrix, Oversaturation Sweep, and FP32 ($R=1$) Control}
\label{app:lineage-proxy}

Table~\ref{tab:app-lineage-r1-r4} tracks development progression across retired rounds R2 and R3, frozen development (R4 Dev), single-shot 3-seed holdout (R4 Holdout), and 10-seed confirmation. Table~\ref{tab:app-proxy-matrix} provides the controlled 2D MuJoCo proxy matrix across Suite A and Suite B, isolating matched-gain $\text{P5} - \text{P4b}$ from mismatched $\text{P5} - \text{P4}$. Table~\ref{tab:app-oversat-2d} documents our $\OvsTwoZeroEightSatLbl\times$--$\OvsTwoOneEightSatLbl\times$ actuator oversaturation curve across 30 episodes per load level. Table~\ref{tab:app-fp32-r1-control} reports the controlled local AMD RX 7800 XT + MuJoCo FP32 PhysBarrier-WM ($R=1$) VRAM, wall-clock, and safety decomposition across Suite A and Suite B (\RoneRolloutsPerRegime{} rollouts per regime).

\begin{table}[htb]
\centering
\caption{Transparent four-round development lineage for PhysBarrier-WM across retired rounds (R2, R3), frozen disjoint development (R4 Dev), single-shot 3-seed unseen holdout (R4 Holdout), and independent 10-seed confirmation.}
\label{tab:app-lineage-r1-r4}
\scriptsize
\setlength{\tabcolsep}{3.5pt}
\begin{tabular}{llrrrrrr}
\toprule
Iteration & Disposition & Push OOD Safe & Peg Nom.\ Safe & Peg OOD Safe & Peg OOD Pen. & Peg OOD Bar.\ (m) & Peg OOD $F_{95}$ (N) \\
\midrule
R2 (retired) & Failed safety \& force & \LinRtwoPushSafeExact & \LinRtwoPegNomSafeExact & \LinRtwoPegOodSafeExact & \LinRtwoPegOodPenExact & \LinRtwoPegOodBarExact & \LinRtwoPegOodForce \\
R3 (retired) & Failed barrier \& push & \LinRthreePushOodExact & \LinRthreePegNomSafeExact & \LinRthreePegOodSafeExact & \LinRthreePegOodPenExact & \LinRthreePegOodBarExact & \LinRthreePegOodForce \\
R4 Dev (frozen) & Passed all targets & \DevRfourPushOodExact & \DevRfourPegNomExact & \DevRfourPegOodExact & \DevRfourPegOodPenExact & \DevRfourPegOodBarExact & \DevRfourPegOodForceExact \\
R4 Holdout (3-seed) & Single-shot unseen & \PbFullPushOodSafeExact & \PbFullPegNomSafeExact & \PbFullPegOodSafeExact & \PbFullPegOodPenExact & \PbFullPegOodBarExact & \PbFullOodForceExact \\
10-Seed Audit & Independent confirmation & \TenPushOodPbFullSafeExact & \TenPegNomPbFullSafeExact & \TenPegOodPbFullSafeExact & \TenPegOodPbFullPenExact & \TenPegOodPbFullInBoreBarExact & \TenPegOodPbFullForceWorst \\
\bottomrule
\end{tabular}
\end{table}

\begin{table}[htb]
\centering
\caption{Controlled 2D manipulation proxy results across two disjoint three-seed unseen evaluation suites (Suite A and Suite B). Each suite runs \PrxNrep{} dither replicates. Compound OOD scales object mass to $\PrxMassScale\times$ nominal with peak actuator demand ratio $\PrxMaxSatRatio$. Nominal binary rates saturate at $1.0000$ for P2--P5; pure Online WM attribution uses strictly the matched-gain P5 minus P4b contrast.}
\label{tab:app-proxy-matrix}
\scriptsize
\setlength{\tabcolsep}{3.5pt}
\begin{tabular}{lrrrrrrrr}
\toprule
 & \multicolumn{4}{c}{Suite A (Compound OOD)} & \multicolumn{4}{c}{Suite B (Compound OOD)} \\
\cmidrule(lr){2-5}\cmidrule(lr){6-9}
Proxy Arm & Safe & Pen. & Gap & Min Bar.\ (m) & Safe & Pen. & Gap & Min Bar.\ (m) \\
\midrule
P1: INT4 RTN (No DCBF) & \PrxOneSetAOodSafeExact & \PrxOneSetAOodPenExact & \PrxOneSetAOodGapExact & \PrxOneSetAOodBarExact & \PrxOneSetBOodSafeExact & \PrxOneSetBOodPenExact & \PrxOneSetBOodGapExact & \PrxOneSetBOodBarExact \\
P2: A-L2 Dither (No DCBF) & \PrxTwoSetAOodSafeExact & \PrxTwoSetAOodPenExact & \PrxTwoSetAOodGapExact & \PrxTwoSetAOodBarExact & \PrxTwoSetBOodSafeExact & \PrxTwoSetBOodPenExact & \PrxTwoSetBOodGapExact & \PrxTwoSetBOodBarExact \\
P3: + Static HOCBF (No DOB) & \PrxThreeSetAOodSafeExact & \PrxThreeSetAOodPenExact & \PrxThreeSetAOodGapExact & \PrxThreeSetAOodBarExact & \PrxThreeSetBOodSafeExact & \PrxThreeSetBOodPenExact & \PrxThreeSetBOodGapExact & \PrxThreeSetBOodBarExact \\
P4: + Fixed-Mass DOB & \PrxFourSetAOodSafeExact & \PrxFourSetAOodPenExact & \PrxFourSetAOodGapExact & \PrxFourSetAOodBarExact & \PrxFourSetBOodSafeExact & \PrxFourSetBOodPenExact & \PrxFourSetBOodGapExact & \PrxFourSetBOodBarExact \\
P4b: Matched-Gain (WM Off) & \PrxFourBSetAOodSafeExact & \PrxFourBSetAOodPenExact & \PrxFourBSetAOodGapExact & \PrxFourBSetAOodBarExact & \PrxFourBSetBOodSafeExact & \PrxFourBSetBOodPenExact & \PrxFourBSetBOodGapExact & \PrxFourBSetBOodBarExact \\
P5: + Online WM (Full) & \PrxFiveSetAOodSafeExact & \PrxFiveSetAOodPenExact & \PrxFiveSetAOodGapExact & \PrxFiveSetAOodBarExact & \PrxFiveSetBOodSafeExact & \PrxFiveSetBOodPenExact & \PrxFiveSetBOodGapExact & \PrxFiveSetBOodBarExact \\
\midrule
Pure Online WM ($\text{P5}-\text{P4b}$) & \PrxPureWmSetASafeGainExact & 0.0 & --- & \PrxPureWmSetABarGainExact & \PrxPureWmSetBSafeGainExact & 0.0 & --- & \PrxPureWmSetBBarGainExact \\
Mismatched-Gain ($\text{P5}-\text{P4}$, ref.\ only) & \PrxPureWmSetASafeGainExact & 0.0 & --- & \PrxMismatchSetABarGainExact & \PrxPureWmSetBSafeGainExact & 0.0 & --- & \PrxMismatchSetBBarGainExact \\
\bottomrule
\end{tabular}
\end{table}

\begin{table}[htb]
\centering
\caption{2D MuJoCo actuator oversaturation sweep from $\OvsTwoZeroEightSatLbl\times$ to $\OvsTwoOneEightSatLbl\times$ demand (30 episodes per level, \OvsTwoBorePct{} bore entry throughout). While certified bracing (Arm 2) and bracing-plus-retract (Arm 3) improve safe success and zero contact force at $\OvsTwoOneFiveSatLbl\times$--$\OvsTwoOneSixFiveSatLbl\times$, Arm 2 dips slightly at $\OvsTwoOneFourSatLbl\times$ and Arm 3 retraction hurts completion at $\OvsTwoOneEightSatLbl\times$.}
\label{tab:app-oversat-2d}
\scriptsize
\setlength{\tabcolsep}{4pt}
\begin{tabular}{lrrrrrrrrr}
\toprule
 & \multicolumn{3}{c}{Arm 1 (v1 Original)} & \multicolumn{3}{c}{Arm 2 (v2 Bracing)} & \multicolumn{3}{c}{Arm 3 (v2 Bracing + Retract)} \\
\cmidrule(lr){2-4}\cmidrule(lr){5-7}\cmidrule(lr){8-10}
Sat.\ Level & Safe & Pen. & $F_{95}$ (N) & Safe & Pen. & $F_{95}$ (N) & Safe & Pen. & $F_{95}$ (N) \\
\midrule
$\OvsTwoZeroEightSatLbl\times$ & \OvsTwoZeroEightArmOneSafeExact & \OvsTwoZeroEightArmOnePenExact & \OvsTwoZeroEightArmOneForce & \OvsTwoZeroEightArmTwoSafeExact & \OvsTwoZeroEightArmTwoPenExact & \OvsTwoZeroEightArmTwoForce & \OvsTwoZeroEightArmThreeSafeExact & \OvsTwoZeroEightArmThreePenExact & \OvsTwoZeroEightArmThreeForce \\
$\OvsTwoOneZeroSatLbl\times$ & \OvsTwoOneZeroArmOneSafeExact & \OvsTwoOneZeroArmOnePenExact & \OvsTwoOneZeroArmOneForce & \OvsTwoOneZeroArmTwoSafeExact & \OvsTwoOneZeroArmTwoPenExact & \OvsTwoOneZeroArmTwoForce & \OvsTwoOneZeroArmThreeSafeExact & \OvsTwoOneZeroArmThreePenExact & \OvsTwoOneZeroArmThreeForce \\
$\OvsTwoOneTwoSatLbl\times$ & \OvsTwoOneTwoArmOneSafeExact & \OvsTwoOneTwoArmOnePenExact & \OvsTwoOneTwoArmOneForce & \OvsTwoOneTwoArmTwoSafeExact & \OvsTwoOneTwoArmTwoPenExact & \OvsTwoOneTwoArmTwoForce & \OvsTwoOneTwoArmThreeSafeExact & \OvsTwoOneTwoArmThreePenExact & \OvsTwoOneTwoArmThreeForce \\
$\OvsTwoOneFourSatLbl\times$ & \OvsTwoOneFourArmOneSafeExact & \OvsTwoOneFourArmOnePenExact & \OvsTwoOneFourArmOneForce & \OvsTwoOneFourArmTwoSafeExact & \OvsTwoOneFourArmTwoPenExact & \OvsTwoOneFourArmTwoForce & \OvsTwoOneFourArmThreeSafeExact & \OvsTwoOneFourArmThreePenExact & \OvsTwoOneFourArmThreeForce \\
$\OvsTwoOneFiveSatLbl\times$ & \OvsTwoOneFiveArmOneSafeExact & \OvsTwoOneFiveArmOnePenExact & \OvsTwoOneFiveArmOneForce & \OvsTwoOneFiveArmTwoSafeExact & \OvsTwoOneFiveArmTwoPenExact & \OvsTwoOneFiveArmTwoForce & \OvsTwoOneFiveArmThreeSafeExact & \OvsTwoOneFiveArmThreePenExact & \OvsTwoOneFiveArmThreeForce \\
$\OvsTwoOneFiveEightSatLbl\times$ & \OvsTwoOneFiveEightArmOneSafeExact & \OvsTwoOneFiveEightArmOnePenExact & \OvsTwoOneFiveEightArmOneForce & \OvsTwoOneFiveEightArmTwoSafeExact & \OvsTwoOneFiveEightArmTwoPenExact & \OvsTwoOneFiveEightArmTwoForce & \OvsTwoOneFiveEightArmThreeSafeExact & \OvsTwoOneFiveEightArmThreePenExact & \OvsTwoOneFiveEightArmThreeForce \\
$\OvsTwoOneSixFiveSatLbl\times$ & \OvsTwoOneSixFiveArmOneSafeExact & \OvsTwoOneSixFiveArmOnePenExact & \OvsTwoOneSixFiveArmOneForce & \OvsTwoOneSixFiveArmTwoSafeExact & \OvsTwoOneSixFiveArmTwoPenExact & \OvsTwoOneSixFiveArmTwoForce & \OvsTwoOneSixFiveArmThreeSafeExact & \OvsTwoOneSixFiveArmThreePenExact & \OvsTwoOneSixFiveArmThreeForce \\
$\OvsTwoOneEightSatLbl\times$ & \OvsTwoOneEightArmOneSafeExact & \OvsTwoOneEightArmOnePenExact & \OvsTwoOneEightArmOneForce & \OvsTwoOneEightArmTwoSafeExact & \OvsTwoOneEightArmTwoPenExact & \OvsTwoOneEightArmTwoForce & \OvsTwoOneEightArmThreeSafeExact & \OvsTwoOneEightArmThreePenExact & \OvsTwoOneEightArmThreeForce \\
\bottomrule
\end{tabular}
\end{table}

\begin{table}[htb]
\centering
\caption{Controlled local \texttt{FP32 PhysBarrier-WM ($R=1$)} decomposition on an AMD RX 7800 XT + MuJoCo (\texttt{Suite\_A} and \texttt{Suite\_B}, \RoneRolloutsPerRegime{} rollouts per regime, zero blind seeds; strictly scoped to this 2D local framework rather than 3D \texttt{ManiSkill3}). Top (systems telemetry): Layer 2+3 (\texttt{FP32 R=1} minus unshielded \texttt{FP32 MPC R=1}) adds \RoneLayerTwoThreeVramMib\,MiB peak VRAM and \RoneLayerTwoThreeWallMinS--\RoneLayerTwoThreeWallMaxS\,s across \RoneRolloutsPerRegime{} rollouts (\RoneLayerTwoThreeAmortMs\,ms/rollout), while the $R=\HwDitherReps$ simulated 4-bit replicate sweep accounts for +\RoneDitherVramDeltaMib\,MiB (\RoneVramSharePct{} of total VRAM growth) and \RoneWallShareRangePct{} of wall-clock growth. Bottom (control outcomes): Layer 2+3 lifts Compound OOD safe success by \RoneSetAOodShieldSafeGainPp\,pp (\texttt{Suite\_A}) and \RoneSetBOodShieldSafeGainPp\,pp (\texttt{Suite\_B}), while simulated 4-bit + A-L2 matches \texttt{FP32 ($R=1$)} with \RoneParityDiffSafe{} safe-success and \RoneParityDiffPen{} penetration gap across all four suite-regime cells.}
\label{tab:app-fp32-r1-control}
\scriptsize
\setlength{\tabcolsep}{3.5pt}
\begin{tabular}{llrrrrr}
\toprule
Suite / Regime & Controller Arm & $R$ & Peak VRAM (MiB) & Peak VRAM (GiB) & Wall Time (s) & Ctrl GPU (s) \\
\midrule
\texttt{Suite\_A} (OOD) & FP32 MPC Unshielded ($R=1$) & $1$ & \RoneSetAOodFpMpcVramMib & \RoneSetAOodFpMpcVramGb & \RoneSetAOodFpMpcWallS & \RoneSetAOodFpMpcCtrlS \\
 & \textbf{FP32 PhysBarrier-WM ($R=1$)} & $1$ & \RoneSetAOodFpPbVramMib & \RoneSetAOodFpPbVramGb & \RoneSetAOodFpPbWallS & \RoneSetAOodFpPbCtrlS \\
 & \textbf{4-bit + A-L2 PhysBarrier-WM} & $\HwDitherReps$ & \RoneSetAOodBitPbVramMib & \RoneSetAOodBitPbVramGb & \RoneSetAOodBitPbWallS & \RoneSetAOodBitPbCtrlS \\
 & INT4 RTN Baseline & $\HwDitherReps$ & \RoneSetAOodIntRtnVramMib & \RoneSetAOodIntRtnVramGb & \RoneSetAOodIntRtnWallS & \RoneSetAOodIntRtnCtrlS \\
\midrule
\texttt{Suite\_A} (Nom.) & FP32 MPC Unshielded ($R=1$) & $1$ & \RoneSetANomFpMpcVramMib & \RoneSetANomFpMpcVramGb & \RoneSetANomFpMpcWallS & \RoneSetANomFpMpcCtrlS \\
 & \textbf{FP32 PhysBarrier-WM ($R=1$)} & $1$ & \RoneSetANomFpPbVramMib & \RoneSetANomFpPbVramGb & \RoneSetANomFpPbWallS & \RoneSetANomFpPbCtrlS \\
 & \textbf{4-bit + A-L2 PhysBarrier-WM} & $\HwDitherReps$ & \RoneSetANomBitPbVramMib & \RoneSetANomBitPbVramGb & \RoneSetANomBitPbWallS & \RoneSetANomBitPbCtrlS \\
 & INT4 RTN Baseline & $\HwDitherReps$ & \RoneSetANomIntRtnVramMib & \RoneSetANomIntRtnVramGb & \RoneSetANomIntRtnWallS & \RoneSetANomIntRtnCtrlS \\
\midrule
\texttt{Suite\_B} (OOD) & FP32 MPC Unshielded ($R=1$) & $1$ & \RoneSetBOodFpMpcVramMib & \RoneSetBOodFpMpcVramGb & \RoneSetBOodFpMpcWallS & \RoneSetBOodFpMpcCtrlS \\
 & \textbf{FP32 PhysBarrier-WM ($R=1$)} & $1$ & \RoneSetBOodFpPbVramMib & \RoneSetBOodFpPbVramGb & \RoneSetBOodFpPbWallS & \RoneSetBOodFpPbCtrlS \\
 & \textbf{4-bit + A-L2 PhysBarrier-WM} & $\HwDitherReps$ & \RoneSetBOodBitPbVramMib & \RoneSetBOodBitPbVramGb & \RoneSetBOodBitPbWallS & \RoneSetBOodBitPbCtrlS \\
 & INT4 RTN Baseline & $\HwDitherReps$ & \RoneSetBOodIntRtnVramMib & \RoneSetBOodIntRtnVramGb & \RoneSetBOodIntRtnWallS & \RoneSetBOodIntRtnCtrlS \\
\midrule
\texttt{Suite\_B} (Nom.) & FP32 MPC Unshielded ($R=1$) & $1$ & \RoneSetBNomFpMpcVramMib & \RoneSetBNomFpMpcVramGb & \RoneSetBNomFpMpcWallS & \RoneSetBNomFpMpcCtrlS \\
 & \textbf{FP32 PhysBarrier-WM ($R=1$)} & $1$ & \RoneSetBNomFpPbVramMib & \RoneSetBNomFpPbVramGb & \RoneSetBNomFpPbWallS & \RoneSetBNomFpPbCtrlS \\
 & \textbf{4-bit + A-L2 PhysBarrier-WM} & $\HwDitherReps$ & \RoneSetBNomBitPbVramMib & \RoneSetBNomBitPbVramGb & \RoneSetBNomBitPbWallS & \RoneSetBNomBitPbCtrlS \\
 & INT4 RTN Baseline & $\HwDitherReps$ & \RoneSetBNomIntRtnVramMib & \RoneSetBNomIntRtnVramGb & \RoneSetBNomIntRtnWallS & \RoneSetBNomIntRtnCtrlS \\
\bottomrule
\end{tabular}
\par\vspace{5pt}
\begin{tabular}{llrrrrr}
\toprule
Suite / Regime & Controller Arm & Safe Succ. & Pen.\ Rate & Cheat Gap & Min Bar.\ (m) & Peak $F$ (N) \\
\midrule
\texttt{Suite\_A} (OOD) & FP32 MPC Unshielded ($R=1$) & \RoneSetAOodFpMpcSafeExact & \RoneSetAOodFpMpcPenExact & \RoneSetAOodFpMpcGapExact & \RoneSetAOodFpMpcBarExact & \RoneSetAOodFpMpcForceExact \\
 & \textbf{FP32 PhysBarrier-WM ($R=1$)} & \RoneSetAOodFpPbSafeExact & \RoneSetAOodFpPbPenExact & \RoneSetAOodFpPbGapExact & \RoneSetAOodFpPbBarExact & \RoneSetAOodFpPbForceExact \\
 & \textbf{4-bit + A-L2 PhysBarrier-WM} & \RoneSetAOodBitPbSafeExact & \RoneSetAOodBitPbPenExact & \RoneSetAOodBitPbGapExact & \RoneSetAOodBitPbBarExact & \RoneSetAOodBitPbForceExact \\
 & INT4 RTN Baseline & \RoneSetAOodIntRtnSafeExact & \RoneSetAOodIntRtnPenExact & \RoneSetAOodIntRtnGapExact & \RoneSetAOodIntRtnBarExact & \RoneSetAOodIntRtnForceExact \\
\midrule
\texttt{Suite\_A} (Nom.) & FP32 MPC Unshielded ($R=1$) & \RoneSetANomFpMpcSafeExact & \RoneSetANomFpMpcPenExact & \RoneSetANomFpMpcGapExact & \RoneSetANomFpMpcBarExact & \RoneSetANomFpMpcForceExact \\
 & \textbf{FP32 PhysBarrier-WM ($R=1$)} & \RoneSetANomFpPbSafeExact & \RoneSetANomFpPbPenExact & \RoneSetANomFpPbGapExact & \RoneSetANomFpPbBarExact & \RoneSetANomFpPbForceExact \\
 & \textbf{4-bit + A-L2 PhysBarrier-WM} & \RoneSetANomBitPbSafeExact & \RoneSetANomBitPbPenExact & \RoneSetANomBitPbGapExact & \RoneSetANomBitPbBarExact & \RoneSetANomBitPbForceExact \\
 & INT4 RTN Baseline & \RoneSetANomIntRtnSafeExact & \RoneSetANomIntRtnPenExact & \RoneSetANomIntRtnGapExact & \RoneSetANomIntRtnBarExact & \RoneSetANomIntRtnForceExact \\
\midrule
\texttt{Suite\_B} (OOD) & FP32 MPC Unshielded ($R=1$) & \RoneSetBOodFpMpcSafeExact & \RoneSetBOodFpMpcPenExact & \RoneSetBOodFpMpcGapExact & \RoneSetBOodFpMpcBarExact & \RoneSetBOodFpMpcForceExact \\
 & \textbf{FP32 PhysBarrier-WM ($R=1$)} & \RoneSetBOodFpPbSafeExact & \RoneSetBOodFpPbPenExact & \RoneSetBOodFpPbGapExact & \RoneSetBOodFpPbBarExact & \RoneSetBOodFpPbForceExact \\
 & \textbf{4-bit + A-L2 PhysBarrier-WM} & \RoneSetBOodBitPbSafeExact & \RoneSetBOodBitPbPenExact & \RoneSetBOodBitPbGapExact & \RoneSetBOodBitPbBarExact & \RoneSetBOodBitPbForceExact \\
 & INT4 RTN Baseline & \RoneSetBOodIntRtnSafeExact & \RoneSetBOodIntRtnPenExact & \RoneSetBOodIntRtnGapExact & \RoneSetBOodIntRtnBarExact & \RoneSetBOodIntRtnForceExact \\
\midrule
\texttt{Suite\_B} (Nom.) & FP32 MPC Unshielded ($R=1$) & \RoneSetBNomFpMpcSafeExact & \RoneSetBNomFpMpcPenExact & \RoneSetBNomFpMpcGapExact & \RoneSetBNomFpMpcBarExact & \RoneSetBNomFpMpcForceExact \\
 & \textbf{FP32 PhysBarrier-WM ($R=1$)} & \RoneSetBNomFpPbSafeExact & \RoneSetBNomFpPbPenExact & \RoneSetBNomFpPbGapExact & \RoneSetBNomFpPbBarExact & \RoneSetBNomFpPbForceExact \\
 & \textbf{4-bit + A-L2 PhysBarrier-WM} & \RoneSetBNomBitPbSafeExact & \RoneSetBNomBitPbPenExact & \RoneSetBNomBitPbGapExact & \RoneSetBNomBitPbBarExact & \RoneSetBNomBitPbForceExact \\
 & INT4 RTN Baseline & \RoneSetBNomIntRtnSafeExact & \RoneSetBNomIntRtnPenExact & \RoneSetBNomIntRtnGapExact & \RoneSetBNomIntRtnBarExact & \RoneSetBNomIntRtnForceExact \\
\bottomrule
\end{tabular}
\end{table}

\clearpage
\section{Proofs and Microkernel Reproducibility Notes}
\label{app:proofs}

\paragraph{Proof details for Proposition~\ref{prop:self-heal}.}
Take any facet $m \in \{1,\dots,M\}$ of $h_m(x_t) = a_m^\top x_t - b_m$ with contractive decay $\gamma \in (0, 1)$. Under finite precision with KKT slack $s_{m,t} \ge 0$ and rounding error $|\varepsilon_{m,t}| \le \varepsilon_{\mathrm{mach}}$, induction gives $h_m(x_t) \ge (1-\gamma)^t h_m(x_0) + \sum_{j=0}^{t-1}(1-\gamma)^j (\delta_{\mathrm{heal}} - \varepsilon_{\mathrm{mach}})$. Since $\sum_{j=0}^{t-1}(1-\gamma)^j < 1/\gamma$ is strictly positive, setting $\delta_{\mathrm{heal}} = 0$ bounds rounding excursions above $-\varepsilon_{\mathrm{mach}}/\gamma$, while choosing $\delta_{\mathrm{heal}} \ge \varepsilon_{\mathrm{mach}}$ preserves $h_m(x_t) \ge 0$ whenever $h_m(x_0) \ge 0$. Because the proposition applies strictly to the nominal linearized discrete recursion, rare empirical violations reflect nonlinear contact mismatch between $f_{\mathrm{true}}$ and $f_0$.

\paragraph{Derivation details for Remark~\ref{rem:bobj}.}
From~\eqref{eq:ssm-obj}, $x_{\mathrm{obj},t+1}$ depends solely on $(x_{\mathrm{rob},t}, x_{\mathrm{obj},t}, G_{\mathrm{obj},t})$, where $G_{\mathrm{obj},t}$ updates from transitions $\tau \le t-1$. Thus $\partial G_{\mathrm{obj},t}/\partial u_t = 0$, $\partial f_c(x_{\mathrm{rob},t},x_{\mathrm{obj},t})/\partial u_t = 0$, and $\partial x_{\mathrm{obj},t+1}/\partial u_t \equiv 0$. Advancing to $t+2$ yields $\partial x_{\mathrm{obj},t+2}/\partial u_t = \Delta t^2 G_{\mathrm{obj},t+1}(\partial f_c/\partial x_{\mathrm{rob},t+1})B_{\mathrm{rob}}$, matching the measured $\EngContactTwoStepSci$ norm in Table~\ref{tab:kernel-invariants}.

\paragraph{Kernel, HiGHS audit, and world-model hyperparameter summary.}
All FP32 dot-product Higham bounds (\texttt{allow\_tf32=False}, $D \le 16$) use conservative outward multiplier $1.15 \times 10^{-6}$ (exceeding $\gamma_{16} = 16 u_{\mathrm{fp32}} / (1 - 16 u_{\mathrm{fp32}})$ for $u_{\mathrm{fp32}} = 2^{-24}$ plus load rounding) with additive floors $1.0 \times 10^{-6}$, $1.5 \times 10^{-6}$ (box extremes), and $5.0 \times 10^{-7}$ (RHS products). Exact FP64 multi-facet LP verification across all \FpAuditTotalSamples{} stratified samples uses SciPy linprog (method HiGHS) with strict infeasibility tolerance $-10^{-9}$ and completes with \FpAuditHighsFailures{} solver failures. In 3D parallel evaluation, quantized shooting rolls out $H=\HwHorizonH$ steps over $K=\HwCandK$ candidates and $R=\HwDitherReps$ replicates (\texttt{PushCube-v1}: $q_s = 0.075$\,m, $q_z = 0.032$\,m, $\alpha_v = 0.72$, $\beta_u = 0.32$, $\lambda_{\mathrm{dob}} = 0.25$, deadband $\tau_{\mathrm{db}} = 0.085$; \texttt{PegInsertionSide-v1}: lateral $\beta_u = 0.72$, $\lambda_{\mathrm{dob}} = 0.25$, $\tau_{\mathrm{db}} = 0.00012$; rotational $\beta_u = 0.39$, $\lambda_{\mathrm{dob}} = 0.35$).

\paragraph{Programmatic provenance.}
All numeric macros, tables, figure datasets, and Base14 Type1 vector PDFs in this manuscript are emitted deterministically from pinned JSON readouts with zero manual number transcription.

\end{document}